\pdfoutput=1
\documentclass[10pt,twocolumn,letterpaper]{article}
\usepackage[pagenumbers]{cvpr}
\usepackage{array}
\usepackage{colortbl}
\usepackage{stfloats}
\usepackage{tikz}

\newcommand{\benchmark}{CAESR-Bench}
\newcommand{\papertitle}{\benchmark: Benchmarking Coding Agents for Executable Scene Replication}

\makeatletter
\patchcmd{\paragraph}
  {3.25ex \@plus1ex \@minus.2ex}
  {1ex \@plus.3ex \@minus.1ex}
  {}
  {\PackageError{paper}{Could not adjust paragraph spacing}{Check the paragraph definition in the document class.}}
\makeatother

\newcommand{\paperdisplayspacing}{%
  \setlength{\abovedisplayskip}{6pt plus 2pt minus 2pt}%
  \setlength{\belowdisplayskip}{6pt plus 2pt minus 2pt}%
  \setlength{\abovedisplayshortskip}{0pt plus 1pt}%
  \setlength{\belowdisplayshortskip}{3pt plus 1pt minus 1pt}%
}
\apptocmd{\normalsize}{\paperdisplayspacing}{}%
  {\PackageError{paper}{Could not adjust display spacing}{Check the normalsize definition.}}
\AtBeginDocument{\paperdisplayspacing}

\definecolor{cvprblue}{rgb}{0.21,0.49,0.74}
\usepackage[breaklinks,colorlinks,allcolors=cvprblue,linktoc=all]{hyperref}
\title{\papertitle}
\author{%
  Lin Zhang\textsuperscript{1}\quad Zhuoming Liu\textsuperscript{1}\quad
  Zhuoran Yu\textsuperscript{1}\quad Yue Fan\textsuperscript{2}\quad Xinyi Wang\textsuperscript{3}\\
  Bangzheng Li\textsuperscript{3}\quad Zefan Cai\textsuperscript{1}\quad
  Yixuan Ren\textsuperscript{3}\quad Zhenggang Tang\textsuperscript{3}\quad Yin Li\textsuperscript{1}\\[0.5em]
  \normalsize\textsuperscript{1}University of Wisconsin--Madison\\
  \normalsize\textsuperscript{2}University of California, Santa Cruz\qquad
  \textsuperscript{3}Luma AI\\[0.6em]
  \normalsize\href{https://caesr-bench.github.io}{\texttt{https://caesr-bench.github.io}}%
}
\hypersetup{
  pdftitle={\papertitle},
  pdfauthor={Lin Zhang, Zhuoming Liu, Zhuoran Yu, Yue Fan, Xinyi Wang, Bangzheng Li, Zefan Cai, Yixuan Ren, Zhenggang Tang, Yin Li}
}

\begin{document}
\maketitle
\addtocontents{toc}{\protect\setcounter{tocdepth}{-1}}
\begin{abstract}

Executable digital scene replicas for a target scene provide scalable environments for data generation, model training, and interactive experimentation.
Coding agents offer a promising route to building these scene replicas by combining visual observation, code generation, and tool use.
A useful scene replica requires not only 3D/4D visual fidelity, but also faithful responses to new inputs and reliable support for planning and control.
This motivates our question: How far are \textbf{C}oding \textbf{A}gents from building faithful, \textbf{E}xecutable \textbf{S}cene \textbf{R}eplicas (CAESR) of target scenes?
We introduce \textbf{\benchmark{}} (pronounced as ``Caesar Bench''), which independently assesses four complementary capabilities: \textbf{Reconstruction},  \textbf{Simulation},  \textbf{Control}, and  \textbf{Diagnosis}, through twelve task families and sixty tasks across fifteen primary domains.
Evaluation combines executable testing with quantitative measurements of geometry, appearance, motion, physical responses, and task outcomes under task-specific conditions, including novel inputs, without relying on subjective preferences or LLM judges.
We evaluate eleven coding-agent systems over 1,320 runs, each with a one-hour development budget.
GPT 6 Astra achieves the highest average score in each category, scoring 76.36/57.52/65.90/72.05 out of 100.
The lowest scores are 39.16/14.99/2.89/17.81, revealing substantial gaps across agents.
We further provide trace analysis to characterize tool use and development bottlenecks across capability categories.
Our benchmark provides a comprehensive and systematic framework for assessing executable scene replication and inspiring future directions.

\end{abstract}

\section{Introduction}
\label{sec:intro}

\begin{figure*}[t]
\centering
\includegraphics[width=\textwidth]{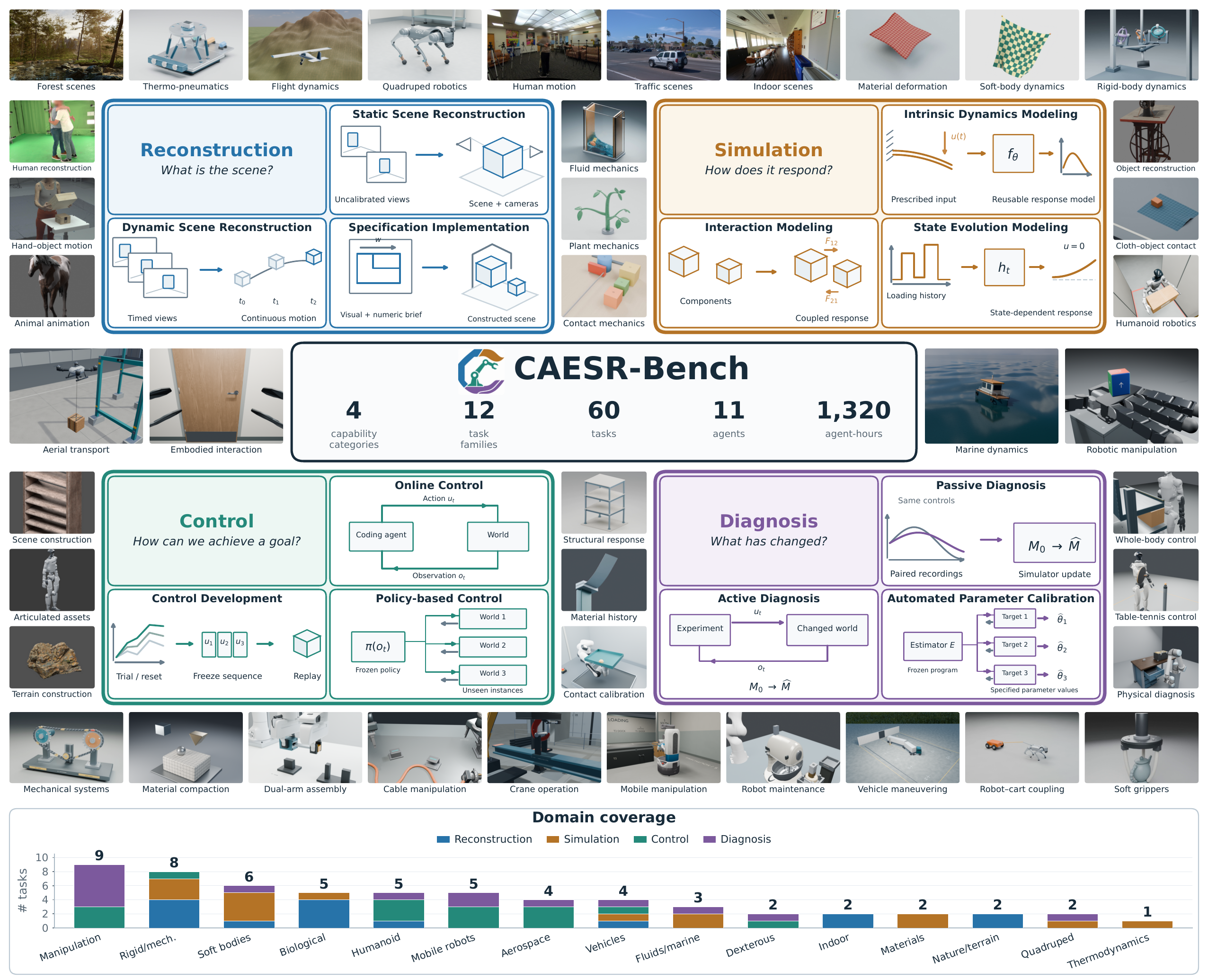}
\caption{\textbf{Overview of \benchmark{}.}
Our benchmark assesses four complementary capabilities through twelve task families and sixty tasks.
We evaluate eleven coding agents with 1,320 allocated agent-hours.
Schematics illustrate the task protocols.}
\label{fig:overview}
\end{figure*}

Executable digital scenes provide environments for studying and interacting with complex systems across computer graphics~\cite{nimierdavid2019mitsuba,pharr2023pbrt,xie2024physgaussian}, scientific simulation~\cite{stam1999stable,li2020ipc,hu2020difftaichi}, and interactive applications~\cite{yang2024holodeck,jiang2025phystwin}.
By representing geometry, appearance, and dynamics with programs~\cite{todorov2012mujoco,hu2020difftaichi,xie2024physgaussian}, they allow us to explore new viewpoints~\cite{mildenhall2020nerf,muller2022instantngp,kerbl2023gaussians}, predict responses to different inputs~\cite{xie2024physgaussian,jiang2025phystwin}, and test actions toward desired outcomes~\cite{todorov2012mujoco,makoviychuk2021isaacgym}.
For a particular target scene, these environments are useful only if their observations and responses match the target and they support goal-directed planning and control.
This calls for \emph{executable scene replicas} that preserve the target's structure and behavior while supporting rendering, simulation, and interaction.

Constructing such replicas has traditionally required substantial manual integration of scene representation, rendering, and simulation~\cite{yang2024holodeck,chen2026agenticreal2sim}.
Their executability also enables agents to apply actions, observe responses, and develop controls toward specified goals~\cite{liang2022codeaspolicies,wang2023voyager,huang2023voxposer,ma2024eureka}.
Recent advances in coding agents~\cite{shinn2023reflexion,yao2023react,yang2024sweagent,wang2025openhands} offer a promising route to automate this process.
They can autonomously perform visual inspection~\cite{hu2024scenecraft,huang2024blenderalchemy,chen2026agenticreal2sim}, program synthesis~\cite{chen2021codex,roziere2023codellama,liang2022codeaspolicies}, execution~\cite{yang2024sweagent,wang2025openhands}, and goal-directed interaction~\cite{wang2023voyager,mu2024robocodex,wang2026sear,gao2026hexashell} through iterative refinement.
Yet successful code execution or a close fit to supplied observations provides only partial evidence of an agent's ability to construct and work with an executable scene replica.
A systematic assessment must examine scene fidelity, responses to new inputs, goal-directed control, and adaptation to changes in the target.
This motivates our central research question: \emph{How far are coding agents from building faithful, executable replicas of target scenes?}

Existing benchmarks evaluate only selected dimensions, such as reconstruction quality~\cite{gao2026threedcodebench,shen2026fourdecodebench,tang2026video2world}, physical validity~\cite{xie2026physcodebench,shao2026physcodegym,jiang2026worldsolver}, or task success~\cite{wang2026embodiedfirstexam,ma2026rlebench,zhan2026pacebench}.
In this paper, we instead introduce \benchmark{}, which assesses four complementary capabilities (\cref{fig:overview}).
\textbf{Reconstruction} assesses \emph{scene fidelity}: recovering geometry, appearance, and observed motion from visual evidence or specifications.
\textbf{Simulation} assesses \emph{response fidelity}: implementing a reusable simulator that reproduces the target's responses to new inputs.
\textbf{Control} assesses \emph{goal-directed execution}: planning actions, developing controllers, and executing them to achieve specified goals in provided scenes.
\textbf{Diagnosis} assesses \emph{adaptability}: identifying changed physical properties to update simulators or calibrate parameters.
The four categories are evaluated independently, with three task families per category requiring different evidence, interaction, and output to assess agents' capabilities from complementary perspectives.

Evaluating an executable scene replica requires more than visual similarity~\cite{shao2026physcodegym} or satisfaction of general physical rules~\cite{xie2026physcodebench,jiang2026worldsolver}.
Existing evaluation criteria include human preferences~\cite{gao2026threedcodebench,shen2026fourdecodebench}, VLM-based judgments~\cite{wang2026simuscene,peng2026exeworldbench}, rule-based checks~\cite{xie2026physcodebench,lu2026worldcoderbench}, agent verification of physical rubrics~\cite{shao2026physcodegym}, and fidelity measurements of observed processes~\cite{shen2026fourdecodebench,tang2026video2world}.
In contrast, we adopt task-specific metrics to precisely quantify geometric, visual, and dynamical discrepancies between replicas and their targets:
Reconstruction separately measures geometry, appearance, and motion, distinguishing structural and temporal errors from visual similarity;
Simulation compares the submitted simulator's responses with matched target responses under new inputs, emphasizing physical agreement between them;
Control scores actual goal completion and rewards action efficiency;
Diagnosis evaluates updated simulators against target trajectories under unseen controls, while the automated calibration task family measures parameter accuracy and experiment efficiency across unseen targets.
These metrics collectively provide a systematic and precise assessment of scene fidelity and executable performance.

Together, \benchmark{} comprises 60 tasks organized into 12 task families across 15 primary domains, spanning real captures and simulated scenes.
It covers robotic manipulation, humanoid and mobile robotics, soft-body mechanics, fluid dynamics, aviation, and thermodynamics, among other domains (\cref{fig:overview}).
We evaluate eleven frontier coding agents (\cref{sec:agents}), with two trials per experiment and a one-hour development budget per trial, totaling \textbf{1,320 runs} and \textbf{1,320 allocated agent-hours}.

Our evaluation reveals substantial room for improvement and distinct performance among frontier coding agents:
 GPT 6 Astra leads all four categories, scoring 76.36/57.52/65.90/72.05 in Reconstruction/Simulation/Control/Diagnosis, while GPT 6.1 Sol follows closely.
 Claude Fable 5.2 nearly matches Astra in Control (65.50 vs.\ 65.90) and leads the Online Control and Control Development task families.
 The lowest-performing agent, however, scores only 39.16/14.99/2.89/17.81, revealing a large performance gap.
 We further analyze agents' traces to characterize their tool use and development bottlenecks.

Our contributions are threefold:
\begin{itemize}
    \item We introduce \benchmark{} for evaluating coding agents on executable scene replication, covering four capability categories, twelve task families, and sixty tasks across fifteen primary domains.
    \item We design task protocols and quantitative metrics to assess scene and execution fidelity to the target, as well as goal completion and efficiency in digital scenes.
    \item We evaluate eleven coding agents across 1,320 runs with 1,320 allocated agent-hours, and use development traces to identify strategies, bottlenecks, and strengths and weaknesses across capabilities.
\end{itemize}

\section{Related Work}
\label{sec:related}

\paragraph{Executable Scene Modeling.}

Digital scene modeling has been a longstanding problem spanning video generation~\cite{ho2022videodiffusion,ho2022imagenvideo,singer2022makeavideo,blattmann2023stablevideo,chen2024videocrafter2,yang2025cogvideox}, static reconstruction~\cite{schonberger2016sfm,mildenhall2020nerf,muller2022instantngp,kerbl2023gaussians}, and dynamic reconstruction~\cite{pumarola2021dnerf,park2021nerfies,park2021hypernerf,wu2024fourdimensionalgs}.
These methods synthesize visual content or reconstruct scene geometry, appearance, and motion.
Authoring and rendering tools~\cite{blender_manual,nimierdavid2019mitsuba,pharr2023pbrt} support explicit scene creation and image synthesis.
In parallel, physical simulation computes responses to forces and controls for rigid bodies~\cite{todorov2012mujoco,coumans2021pybullet,lee2018dart,freeman2021brax}, fluids~\cite{foster1996liquids,stam1999stable,zhu2005sand}, and deformable objects~\cite{terzopoulos1987deformable,baraff1998cloth,li2020ipc}.
It builds on reliable physical models, stable solvers~\cite{stam1999stable,muller2007pbd,bouaziz2014projective,li2020ipc}, and efficient computation~\cite{hu2019taichi,hu2020difftaichi,makoviychuk2021isaacgym,macklin2022warp}.
To build an executable scene, both visual and physical modeling are required.
PhysGaussian~\cite{xie2024physgaussian} couples Gaussian representations with continuum mechanics to simulate motion directly.
PhysTwin~\cite{jiang2025phystwin} estimates geometry, appearance, and physical parameters from video to predict deformable-object responses to new interactions.
Building executable replicas therefore requires a system integrating visual representations, physical models, and computational tools.

\paragraph{Coding Agents for Scene Construction and Interaction.}

Recent coding agents can generate programs~\cite{chen2021codex,li2022alphacode,li2023starcoder,roziere2023codellama,shinn2023reflexion,yang2024sweagent,wang2025openhands} and use tools~\cite{yao2023react,schick2023toolformer,qin2023toolllm,patil2023gorilla,li2023apibank}.
This offers a way to automate the modeling and simulation steps needed for scene construction.
Existing systems generate scene layouts~\cite{feng2023layoutgpt,yang2024holodeck} and create or edit 3D models through code~\cite{sun2023threedgpt,hu2024scenecraft,huang2024blenderalchemy}.
For physical scene construction, methods also use simulation feedback to infer layouts and physical parameters~\cite{cherian2024llmphy,chen2026agenticreal2sim} or correct simulation code~\cite{xie2026physcodebench}.
Once a scene is executable, code also provides an interface for goal-directed interaction.
Agents can compose perception, planning, and control routines~\cite{liang2022codeaspolicies,singh2022progprompt,huang2023voxposer,mu2024robocodex}, operate robots through tool calls~\cite{gao2026hexashell}, and refine reusable skills from interaction feedback~\cite{wang2023voyager,wang2026sear,gao2026selfevolving}.
They can also develop controls by writing reward functions for policy training~\cite{ma2024eureka,xie2024text2reward}.
These developments motivate evaluating the complementary capabilities needed for faithful scene replication and goal-directed control in executable scenes.

\paragraph{Benchmarks for Scene Construction and Interaction.}

Following these advances, benchmarks now evaluate agents on scene construction~\cite{gao2026threedcodebench,zhang2026benchcad}, physical simulation~\cite{wang2026simuscene,xie2026physcodebench,shao2026physcodegym,jiang2026worldsolver}, and interaction or adaptation~\cite{wang2026embodiedfirstexam,ma2026rlebench,zhan2026pacebench}.
However, satisfying physical rules, meeting scene specifications~\cite{peng2026exeworldbench,lu2026worldcoderbench}, or completing a task does not ensure that a replica responds like a particular target.
Reference-based reconstruction benchmarks assess this agreement more directly.
4DCodeBench~\cite{shen2026fourdecodebench} measures reconstructed geometry and motion, but does not test responses to new inputs.
Video2World~\cite{tang2026video2world} also measures reconstruction fidelity, but its tests with changed layouts and transferred controls score task success rather than agreement with target responses.
In comparison, \benchmark{} assesses four complementary capabilities for faithful, executable scene replication: Reconstruction, Simulation, Control, and Diagnosis.
Our metrics compare geometry, appearance, and dynamics against targets, including responses to new controls in the Simulation and Diagnosis categories.
Control separately scores goal completion and action efficiency in provided scenes.
We use quantitative metrics without human or LLM judges.

\section{Benchmark Design}
\label{sec:benchmark}

\subsection{Benchmark Framework}
\label{sec:overview}

\paragraph{Task families.}
\benchmark{} evaluates coding agents' ability to build faithful, executable scene replicas.
It evaluates four complementary capabilities: Reconstruction, Simulation, Control, and Diagnosis.
Each capability category contains three task families with five tasks per family, giving sixty tasks.
Agents receive task descriptions and evidence in the form of supplied images, videos, diagrams, or numerical specifications, or observations acquired through permitted interaction with a target scene.
Task-specific support can include camera calibration, geometry, component mechanics, or simulator source.
Each task defines the supplied evidence, what to infer or implement, and the required output.

\paragraph{Data collection.}
Our data is collected in three ways:
(1) Public datasets~\cite{yeshwanth2023scannetpp,yin2023hi4d,fan2023arctic,khirodkar2024harmony4d,sun2020waymo,deitke2023objaverse}, covering different domains such as indoor scenes, people, hand--object interactions, and traffic;
(2) Online assets~\cite{polyhaven_pineforest}, which we use to construct target scenes;
(3) Self-built simulated scenes, constructed with existing engines and custom solvers~\cite{todorov2012mujoco,coumans2021pybullet,huang2024gipc,huang2025stiffgipc,newton2025,bender_positionbaseddynamics,hu2019taichi,macklin2022warp} as target references.

\paragraph{Evaluation protocol.}
We compare solutions with references to measure errors in geometry, appearance, motion, physical responses, and parameter estimates.
We also check whether they meet structural and functional requirements.
Where relevant, we measure goal completion and the efficiency of actions or experiments.

\subsection{Reconstruction}
\label{sec:reconstruction}

Reconstruction tests whether agents can build scenes that match visual observations or specifications. The resulting scenes must support rendering at the required configurations or times.

\paragraph{Static Scene Reconstruction (Static).}
Given uncalibrated multiview RGB images, the agent jointly recovers the required scene geometry, appearance, and camera parameters. It submits one static scene shared across views and a camera estimate for each input image. Evaluation measures geometry, rendered appearance, and camera recovery after a task-defined global similarity alignment.

\paragraph{Dynamic Scene Reconstruction (Dynamic).}
Given RGB images across views and times with camera calibration and timestamps, the agent recovers geometry, appearance, and continuous motion or deformation. It submits one time-varying scene using the task's supplied priors and representation constraints. Evaluation measures agreement across views and times, including held-out observations. The output reconstructs the observed process; it need not predict responses to new controls.

\paragraph{Specification Implementation (Spec).}
Given visual references and numerical requirements, the agent constructs a scene or asset with the specified geometry, appearance, and functional properties. Tasks require spatial layout, configurable articulation, or animation. The submitted artifact is evaluated against the specifications and, where applicable, queried at multiple configurations or times.

\paragraph{Metrics.}
Reconstruction combines normalized component qualities in $[0,1]$:
\begin{equation}
\begin{aligned}
S_{\mathrm{Static}} &=100(0.50G+0.30A+0.20C_{\mathrm{cam}}),\\
S_{\mathrm{Dynamic}} &=100(0.35G+0.30A+0.35B),\\
S_{\mathrm{Spec}} &=100(0.40G+0.30A+0.30Q).
\end{aligned}
\label{eq:reconstruction}
\end{equation}
Here $G$ measures shape and, where required, layout, structure, and content. Depending on the task, it uses 3D surfaces, LiDAR, image projections, or construction requirements. $A$ measures rendered appearance, and $C_{\mathrm{cam}}$ measures camera position, orientation, and intrinsics. $B$ combines motion or pose accuracy, temporal consistency, and task-specific interaction measurements. $Q$ measures construction constraints or functional behavior, such as support, articulation, and deformation. The appendix gives each task's component definitions and subweights.

\subsection{Simulation}
\label{sec:simulation}

Simulation evaluates programs that predict a system's response to given controls. Agents build a simulator or implement a missing module in a supplied solver. Each task provides six visual demonstrations with camera, timing, and control information, plus task-specific geometry or mechanics. The three families differ in what the agent must model. Evaluation compares predicted responses with withheld numerical references under additional control programs. Some tasks expose these programs or videos of the preparation stages during development.

\paragraph{Intrinsic Dynamics Modeling (Intrinsic).}
Given demonstrations and task-specific support, the agent models how a system moves or deforms. It may need to infer material laws, mass properties, or damping, and implement a numerical solver. One shared model must predict responses under new controls.

\paragraph{Interaction Modeling (Interaction).}
Given component mechanics and demonstrations of their joint behavior, the agent implements the missing interactions, such as contact, friction, chain engagement, or fluid--body force exchange. The output combines these interactions with the supplied component behavior to predict coupled responses under new controls. Task interfaces specify which component implementations must be retained.

\paragraph{State Evolution Modeling (Evolution).}
Given known supporting mechanics and demonstrations across loading or operating histories, the agent models how material or component condition changes and affects later response. It implements persistent internal states for phenomena such as compaction, plastic deformation, tire condition, or structural deterioration. The same model must predict responses to new histories while retaining the effects of earlier events. Evaluation measures observable responses; exact recovery of the reference's internal variables is not required.

\paragraph{Metrics.}
For case $k$, evaluation combines errors over time into one error $e_{ki}$ for each observation unit, such as a material point, body sample, spatial region, or response channel. A fixed scale $s_i>0$ maps it to quality $q_{ki}=(1+e_{ki}/s_i)^{-1}$. The case quality $Q_{25}(k)$ averages the worst-scoring quarter of units using the task's fixed weights and rounding rule. The task score is
\begin{equation}
S_{\mathrm{sim}}=50\left(\overline{Q}_{25,\mathrm{O}}+
\overline{Q}_{25,\mathrm{C}}\right),
\label{eq:simulation}
\end{equation}
where the two bars denote arithmetic means over six Ordinary and six Challenging cases, respectively. Ordinary cases use inputs separate from the complete demonstrations, while Challenging cases stress the demonstrated mechanisms through task-specific changes in combinations, timing, rates, or duration. The six public demonstrations are excluded from scoring. The appendix specifies temporal reduction, tail selection, validity rules, and scale calibration.

\subsection{Control}
\label{sec:control}

Control evaluates goal-directed behavior in a provided scene. The three families distinguish live agent decisions, development of a task-specific action sequence, and autonomous execution of a reusable feedback policy.

\paragraph{Online Control (Online).}
Given a scene, a goal, and an observation/action interface, the agent controls one continuing simulation episode, directly or through helper programs. It adapts its actions to new observations but cannot reset or rewind the episode. Evaluation uses the executed trajectory and final state directly, without a separate replay.

\paragraph{Control Development (Dev).}
Given a fixed scene and goal in a resettable simulator, the agent repeatedly tests and improves an action sequence. It submits the selected sequence, which is frozen and independently replayed from the specified initial state. Observations can guide development, but cannot revise actions during final replay.

\paragraph{Policy-based Control (Policy).}
Given development cases and an observation/action interface, the agent develops a reusable feedback policy. The same frozen program is executed independently on three hidden cases with varied initializations or conditions. It maps observations to actions without further coding-agent intervention, testing autonomous control across instances.

\paragraph{Metrics.}
Each execution receives
\begin{equation}
S_{\mathrm{ctrl}}=C+40G\min\left(1,\frac{R}{\max(N,1)}\right).
\label{eq:control}
\end{equation}
Here $C\in[0,60]$ measures task completion, $G\in\{0,1\}$ indicates full success, $N$ counts executed control steps, and $R$ is a fixed task-specific reference count. Depending on the task, completion credit records earlier achievements or requires conditions to hold at the end. Only full success enables the efficiency bonus, capped at 40 points. Online scores the live episode, Dev the independent replay, and Policy averages three hidden-case scores. The appendix details completion rules, action counting, and reference normalization.

\subsection{Diagnosis}
\label{sec:diagnosis}

Diagnosis asks agents to identify physical changes in a target world using the source code of the original simulator. In Passive and Active, agents are not told which parameters changed or how many. They must update the simulator to reproduce the target's responses. Calibration names the parameters and requires a reusable program that estimates their values on unseen target instances.

\paragraph{Passive Diagnosis (Passive).}
From videos of the original and changed worlds using the same controls and initialization procedures, the agent identifies changed parameters and their values. It may inspect, edit, and simulate the original source locally, but cannot interact with the changed world. It submits one updated simulator to match the changed world's responses to unseen action sequences.

\paragraph{Active Diagnosis (Active).}
Given an interface to the changed target world, the agent chooses experiments by applying controls and observing the responses. It uses this evidence to identify changed parameters, estimate their current values, and update the original simulator. The target allows one continuous trajectory without reset or rewind; local hypothesis models may be reset. The updated simulator is evaluated on unseen action sequences.

\paragraph{Automated Parameter Calibration (Calibration).}
Given three parameter names and output conventions, the agent develops a reusable program that selects experiments and returns their current values. Development uses the original model and agent-chosen parameter settings. The frozen program interacts with each hidden target without reset or coding-agent intervention, testing autonomous experiment selection and estimation across instances.

\paragraph{Metrics.}
Passive and Active score the updated simulator's response under $J$ unseen action sequences. Let $e_j$ be the mean Euclidean position error over the scored markers and frames in sequence $j$. Individual errors are capped where the task specifies. With fixed normalization scale $s_j>0$, the task score is
\begin{equation}
S_{\mathrm{response}}=\frac{100}{J}\sum_{j=1}^{J}
\frac{1}{1+e_j/s_j}.
\label{eq:diagnosis_response}
\end{equation}
Calibration evaluates the same frozen estimator on five hidden instances. With normalized parameter-estimation accuracy $A_k\in[0,1]$, executed target-action count $N_k$, and task-specific efficiency reference $R_{\mathrm{id}}$, its task score is
\begin{equation}
\begin{aligned}
E_k &= \min\left(1,\frac{R_{\mathrm{id}}}{\max(N_k,1)}\right),\\
S_{\mathrm{calib}} &= \frac{100}{5}\sum_{k=1}^{5}A_k(0.6+0.4E_k).
\end{aligned}
\label{eq:diagnosis}
\end{equation}
Passive and Active receive no separate reward for parameter reports or interaction efficiency; their scores measure behavioral agreement. Calibration weights estimation accuracy by experiment efficiency, so fewer actions help only when estimates are accurate. The appendix details response normalization, parameter contracts, and failure handling.

\section{Experiments}
\label{sec:experiments}

\begin{table*}[t]
\centering
\caption{\textbf{Results across four capability categories and twelve task families.}
Scores are on a 0--100 scale ($\uparrow$).
We first average the two official runs for each task, then average equally over the five tasks per family. Avg. averages all fifteen tasks in a category.
Tokens (M) and Cost (\$) are mean consumption per run across those tasks and both passes.
Tokens count input (including cached input) plus output.
All runs have a 3,600-second development budget.}
\label{tab:main_results}
\footnotesize
\setlength{\tabcolsep}{1.7pt}
\renewcommand{\arraystretch}{1.12}
\resizebox{\textwidth}{!}{%
\begin{tabular}{@{}l*{24}{r}@{}}
\toprule
Agent & \multicolumn{6}{c}{Reconstruction} & \multicolumn{6}{c}{Simulation} & \multicolumn{6}{c}{Control} & \multicolumn{6}{c}{Diagnosis} \\
\cmidrule(lr){2-7}\cmidrule(lr){8-13}\cmidrule(lr){14-19}\cmidrule(lr){20-25}
 & \multicolumn{4}{c}{Scores} & Tokens & Cost & \multicolumn{4}{c}{Scores} & Tokens & Cost & \multicolumn{4}{c}{Scores} & Tokens & Cost & \multicolumn{4}{c}{Scores} & Tokens & Cost \\
 & Stat & Dyn & Spec & \textbf{Avg.} & (M) & (\$) & Intr & Inter & Evol & \textbf{Avg.} & (M) & (\$) & Onl & Dev & Pol & \textbf{Avg.} & (M) & (\$) & Pass & Act & Calib & \textbf{Avg.} & (M) & (\$) \\
\midrule
\raisebox{-0.22em}{\includegraphics[height=1.10em]{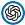}}\hspace{0.25em}GPT 6.1 Sol & 68.91 & 74.09 & 80.89 & 74.63 & 21.16 & 4.56 & 52.43 & \textbf{60.25} & 47.00 & 53.23 & 20.02 & 4.36 & 45.03 & 71.86 & 53.01 & 56.63 & 21.68 & 4.09 & \textbf{63.36} & 58.47 & 92.83 & 71.55 & 19.12 & 4.15 \\
\raisebox{-0.22em}{\includegraphics[height=1.10em]{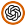}}\hspace{0.25em}GPT 6 Astra & \textbf{70.42} & \textbf{77.56} & \textbf{81.09} & \textbf{76.36} & 18.01 & 28.00 & \textbf{59.81} & 59.91 & \textbf{52.84} & \textbf{57.52} & 17.65 & 27.30 & 59.56 & 63.81 & \textbf{74.33} & \textbf{65.90} & 18.84 & 26.09 & 55.24 & \textbf{64.83} & \textbf{96.07} & \textbf{72.05} & 17.24 & 26.58 \\
\raisebox{-0.22em}{\includegraphics[height=1.10em]{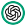}}\hspace{0.25em}GPT 5.6 Sol & 34.82 & 56.34 & 69.09 & 53.42 & 33.72 & 16.72 & 13.06 & 25.10 & 29.50 & 22.56 & 30.46 & 14.71 & 6.00 & 25.27 & 16.59 & 15.95 & 33.05 & 16.24 & 13.82 & 36.51 & 63.25 & 37.86 & 20.16 & 9.89 \\
\raisebox{-0.22em}{\includegraphics[height=1.10em]{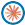}}\hspace{0.25em}Claude Opus 5.5 & 45.84 & 48.61 & 74.15 & 56.20 & 9.91 & 4.21 & 16.81 & 37.42 & 30.79 & 28.34 & 6.52 & 3.32 & 29.13 & 38.78 & 20.59 & 29.50 & 12.96 & 5.25 & 9.43 & 23.73 & 65.82 & 32.99 & 5.01 & 2.61 \\
\raisebox{-0.22em}{\includegraphics[height=1.10em]{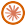}}\hspace{0.25em}Claude Fable 5.2 & 56.90 & 69.72 & 78.95 & 68.52 & 12.85 & 9.86 & 31.03 & 53.27 & 49.17 & 44.49 & 10.21 & 8.18 & \textbf{62.73} & \textbf{75.62} & 58.15 & 65.50 & 13.26 & 10.45 & 29.01 & 53.34 & 82.01 & 54.79 & 7.29 & 7.00 \\
\raisebox{-0.22em}{\includegraphics[height=1.10em]{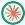}}\hspace{0.25em}Claude Fable 5.1 & 40.08 & 44.95 & 69.27 & 51.43 & 7.46 & 8.09 & 12.76 & 34.56 & 23.48 & 23.60 & 5.32 & 6.23 & 8.50 & 30.91 & 19.82 & 19.74 & 7.61 & 8.98 & 7.60 & 15.43 & 62.28 & 28.43 & 4.33 & 5.86 \\
\raisebox{-0.22em}{\includegraphics[height=1.10em]{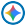}}\hspace{0.25em}Gemini 4 Argon & 54.26 & 51.16 & 76.30 & 60.57 & 12.39 & 4.10 & 18.19 & 32.10 & 13.46 & 21.25 & 13.35 & 4.21 & 12.50 & 38.60 & 26.75 & 25.95 & 10.71 & 3.40 & 24.35 & 36.67 & 70.64 & 43.89 & 6.99 & 2.64 \\
\raisebox{-0.22em}{\includegraphics[height=1.10em]{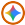}}\hspace{0.25em}Gemini 3.8 Flash & 26.16 & 40.00 & 65.14 & 43.76 & 22.79 & 2.98 & 9.55 & 23.63 & 26.22 & 19.80 & 17.47 & 2.15 & 6.00 & 13.94 & 6.00 & 8.65 & 29.57 & 3.90 & 7.23 & 26.77 & 28.60 & 20.87 & 15.99 & 1.89 \\
\raisebox{-0.22em}{\includegraphics[height=1.10em]{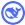}}\hspace{0.25em}DeepSeek V4.1 Flash 1017 & 29.37 & 35.74 & 66.41 & 43.84 & 20.96 & 0.16 & 10.66 & 20.94 & 23.60 & 18.40 & 14.25 & 0.12 & 2.50 & 4.00 & 11.64 & 6.05 & 14.41 & 0.14 & 7.24 & 16.51 & 35.79 & 19.85 & 13.60 & 0.11 \\
\raisebox{-0.22em}{\includegraphics[height=1.10em]{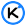}}\hspace{0.25em}Kimi K3.1 Pro & 37.56 & 46.19 & 70.85 & 51.53 & 29.77 & 7.78 & 8.95 & 28.08 & 30.03 & 22.36 & 33.22 & 8.65 & 8.50 & 22.79 & 15.85 & 15.71 & 23.78 & 6.09 & 7.98 & 30.40 & 48.25 & 28.88 & 22.29 & 5.76 \\
\raisebox{-0.22em}{\includegraphics[height=1.10em]{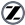}}\hspace{0.25em}GLM 5.3 Flash & 24.87 & 32.40 & 60.19 & 39.16 & 13.90 & 0.49 & 6.32 & 15.77 & 22.89 & 14.99 & 12.85 & 0.46 & 3.00 & 0.00 & 5.67 & 2.89 & 14.23 & 0.52 & 6.02 & 20.39 & 27.02 & 17.81 & 12.65 & 0.45 \\
\bottomrule
\end{tabular}}
\end{table*}

\begin{figure*}[t]
\centering
\includegraphics[width=\textwidth]{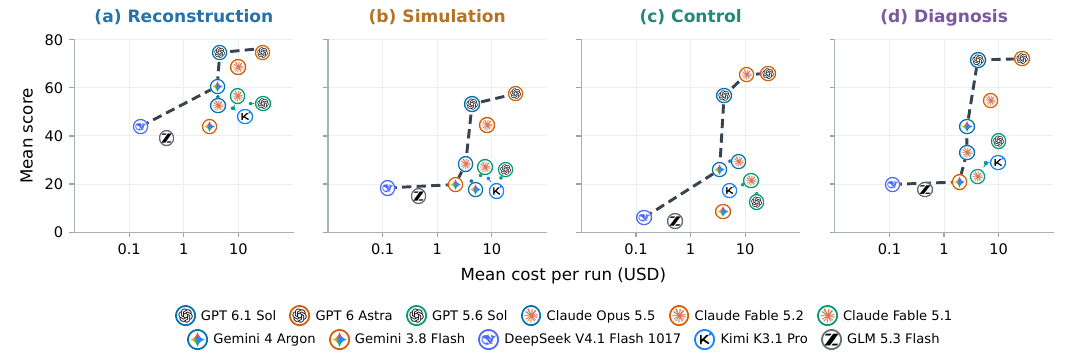}
\caption{\textbf{Cost and performance by capability category.}
Each point averages fifteen tasks and two official passes.
The dashed line in each panel connects the empirical Pareto frontier: no other agent has both lower cost and higher mean score. }
\label{fig:cost_performance}
\end{figure*}

We present the experimental setup, results, and analysis, with further details in the supplementary material.

\subsection{Experimental Setup}
\label{sec:setup}

\paragraph{Coding agents.}
\label{sec:agents}
We evaluate eleven coding agents:
(1) \textbf{Proprietary models}: GPT 6.1 Sol, GPT 6 Astra, GPT 5.6 Sol, Claude Opus 5.5, Claude Fable 5.2, Claude Fable 5.1, Gemini 4 Argon, and Gemini 3.8 Flash,
and (2) \textbf{Open models}: DeepSeek V4.1 Flash 1017, Kimi K3.1 Pro, and GLM 5.3 Flash.
We use Codex for GPT models, Gemini CLI for Gemini models, and Claude Code for the remaining models.
All runs request the \texttt{high} reasoning-effort setting.

\paragraph{Infrastructure.}
Each agent session runs in an isolated development Pod with a writable workspace, read-only task materials, and preinstalled software.
When needed, live simulators run in separate Pods and expose only the task-defined observation and action interfaces.
Development and evaluation environments have task-specific CPU, memory, GPU, storage, and execution-time limits, identical across agents on the same task.
Network access is limited to the model-service proxy and authorized simulator endpoints during development, and to task-required simulator communication during evaluation; direct Internet access and external downloads are disabled.
Agents receive a one-hour wall-clock budget to allocate freely across reasoning, coding, tool use, experiments, and submission.

\begin{figure*}[t]
\centering
\includegraphics[width=\textwidth]{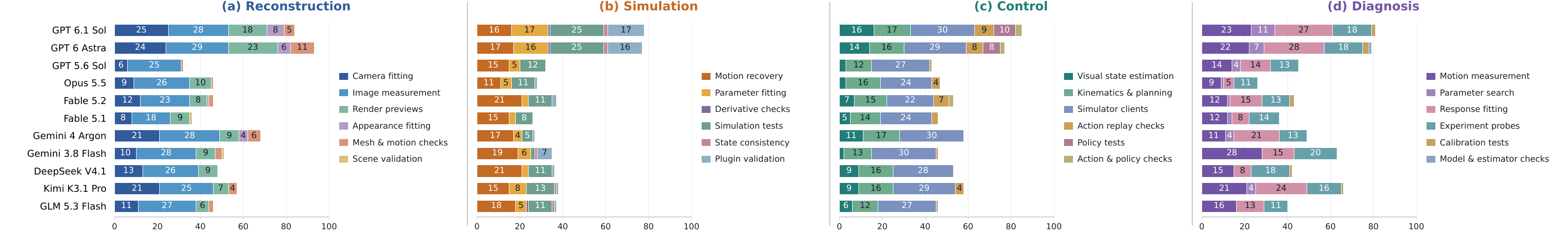}
\caption{\textbf{Tool development across agent runs.}
Each segment counts how many agent runs built or modified the related tools.}
\label{fig:agent_tool_usage}
\end{figure*}

\paragraph{Submission}
For tasks that require an artifact, agents may submit repeatedly within this budget; the last accepted version is frozen for evaluation.
We return feedback from packaging checks and applicable syntax or interface checks without revealing hidden test cases.
Online Control is scored directly from the live trajectory and terminal state, without a submitted artifact.

\paragraph{Metrics}
We run two trials per agent on each task, totaling 1,320 runs, and report their average scores.
For each run, we record scores, token usage, model cost, elapsed time, submissions, and agent traces with actions and tool responses.

\subsection{Main Results}
\label{sec:results}

\paragraph{Overall performance.}
\Cref{tab:main_results} reports 12 task-family profiles and 4 category averages, averaging the two official trials per task and then weighting tasks equally.
GPT 6 Astra leads all four category means: 76.36 in Reconstruction, 57.52 in Simulation, 65.90 in Control, and 72.05 in Diagnosis.
GPT 6.1 Sol ranks second in Reconstruction, Simulation, and Diagnosis, but third in Control, where Claude Fable 5.2 ranks second at 65.50, demonstrating particularly good Control capability.
Gemini 4 Argon ranks fourth in Reconstruction and Diagnosis but eighth in Simulation.
These differences show why we assess all four capabilities.

\paragraph{Task family differences.}
Agents show distinct strengths across the three task families within each category.
Fable 5.2 leads Astra on Online Control (62.73 versus 59.56) and Control Development (75.62 versus 63.81), while Astra leads Policy-based Control (74.33 versus 58.15).
The Diagnosis category shows a further distinction: GPT 6.1 Sol leads Passive Diagnosis at 63.36, compared with Astra's 55.24, whereas Astra leads Active Diagnosis and Automated Parameter Calibration at 64.83 and 96.07, respectively.
The three task families assess different requirements within each capability, providing a more complete view of agent performance.

\paragraph{Cost--performance trade-offs.}
\Cref{fig:cost_performance} compares average category scores with average model cost per agent run. Dashed lines connect the empirical Pareto frontiers.
GPT 6 Astra achieves the highest category scores but also has the highest model cost.
For example, in Diagnosis, GPT 6.1 Sol scores 71.55 at \$4.15 per run, while Astra scores 72.05 at \$26.58.
In Control, Fable 5.2 and Astra score 65.50 and 65.90 at \$10.45 and \$26.09 per run, respectively.
DeepSeek has the lowest model cost and scores close to Gemini 3.8 Flash in Simulation (18.40 vs.\ 19.80).

\subsection{Analysis and Findings}
\label{sec:analysis}

We use development traces to study how agents build, test, and revise solutions
within one hour.

\begin{figure*}[t]
\centering
\includegraphics[width=\textwidth]{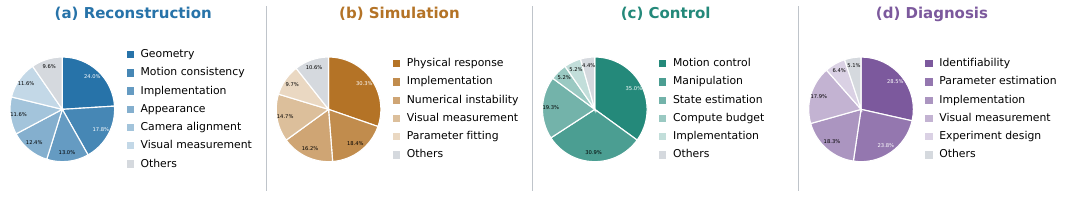}
\caption{\textbf{Summary of development bottlenecks.}
Slices show shares of run--label assignments. Each label counts once per run; runs may have multiple labels, including resolved obstacles.}
\label{fig:development_bottlenecks}
\end{figure*}

\begin{figure*}[t]
\centering
\includegraphics[width=\textwidth]{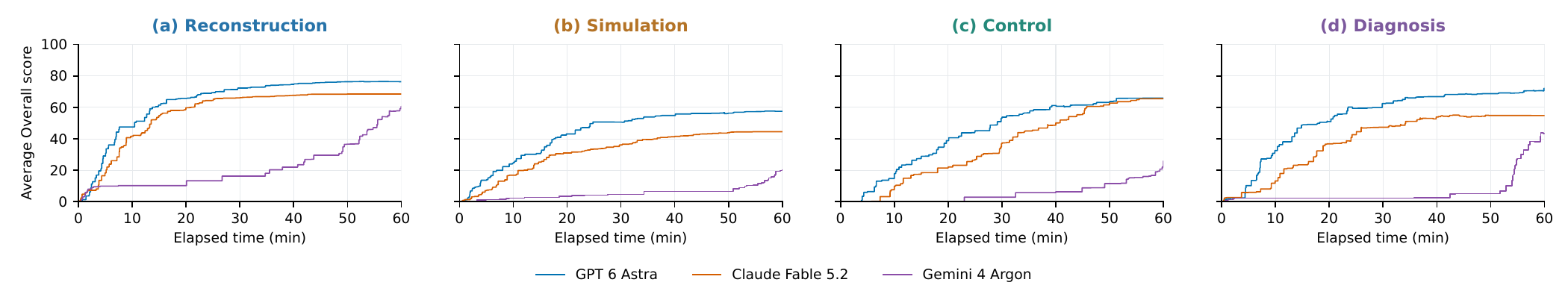}
\caption{\textbf{Performance over the development time.}
We evaluate the most recent submission at each time, using live progress for Online Control, and average scores over fifteen tasks and both official trials in each category.}
\label{fig:submission_performance}
\end{figure*}

\paragraph{Agents build tools to measure and test their solutions.}
We categorize the auxiliary tools that agents build or modify and summarize the counts in \cref{fig:agent_tool_usage}.
Agents often write auxiliary programs to turn images and simulator feedback
into measurements they can use to revise a solution.
In Reconstruction, we detect image-measurement code in 18--29 of the 30 runs
per agent. For example, in Static Scene Reconstruction, GPT 6.1 Sol fits cameras
and object geometry, then keeps Blender running to compare lighting and material
candidates through repeated rendering.
Simulation requires testing how a model behaves over time. We detect rollout-test
code in 25 Sol runs and five Gemini 4 Argon runs. In Interaction Modeling, for
instance, Sol compares simulated motion with video measurements to test friction
settings.
In Control, agents write simulator clients in 22--30 runs each to read
observations and send actions.
Diagnosis uses such observations to distinguish possible physical changes.
For Active Diagnosis, Astra collects observations, estimates object poses,
and fits physical parameters to match the motion.
These counts describe detected tool development, not whether every tool works
or improves the result.

\paragraph{Bottlenecks differ across capabilities.}
We categorize obstacles reported in agent traces.
\Cref{fig:development_bottlenecks} summarizes the resulting annotations.
The most frequent obstacle labels are
geometry in Reconstruction (24.0\%), physical response in Simulation (30.3\%),
motion control in Control (35.0\%), and identifiability in Diagnosis (28.5\%).
These percentages give each label's share of obstacle annotations,
including problems resolved during development.
For Reconstruction, improving image agreement can leave geometry unresolved.
In a Static Scene Reconstruction example, Opus refines a panorama texture,
but its shared surface cannot represent separate object depths.
Simulation requires checking physical responses even when the code executes.
For example, DeepSeek's simulated cloth in Intrinsic Dynamics Modeling
remains too wide under compression despite parameter adjustments.
Control adds a different difficulty: executing a robot trajectory does not
ensure that the object follows.
In a Control Development example, Fable 5.1's gripper continues moving after
losing contact with a cable, showing why contact feedback matters.
Diagnosis instead depends on whether observations distinguish competing
physical explanations; further fitting alone may not resolve the ambiguity.
In Automated Parameter Calibration, Astra therefore tests different motions
to separate the effects of friction and restitution.
The appendix details the annotation procedure.

\paragraph{Score gains slow as development progresses.}
In Reconstruction, Simulation, and Diagnosis, Astra and Fable 5.2 submit
high-scoring solutions earlier, while Argon's scores rise mainly near the
deadline (\cref{fig:submission_performance}).
Argon often packages and submits its work after the ten-minute reminder,
so its late rise partly reflects delayed delivery.
For Astra and Fable, gains generally taper off: their final ten minutes add
only 0.04 and 0.02 points in Reconstruction, respectively.
The inspected traces suggest why: later work focuses on finer adjustments,
whose benefits can be small or inconsistent across observations.
For example, Fable's late adjustments to contact timing and poses in Dynamic
Scene Reconstruction add little to an already strong submission.
In a State Evolution Modeling example, Astra rejects extra response terms
that improve fitted demonstrations but worsen predictions on omitted ones.
Early stopping also contributes: Fable finishes 46 of its 90 runs outside
Control before minute 50, leaving their scores unchanged thereafter.
Control shows a slower start for Fable, followed by continued gains.
In Online Control, its first recorded simulator action occurs at a median
4.9 minutes, compared with 1.4 for Astra.
Its traces show kinematic modeling and motion planning before acting, followed
by replanning when observed motion differs from predictions.
These steps help explain the early gap despite similar final Control scores.

\section{Conclusion}
\label{sec:conclusion}

We introduce \benchmark{}, a benchmark for coding agents centered on executable scene replication from observations.
Our benchmark spans four capability categories, twelve task families, and sixty tasks.
By evaluating eleven coding agents across these categories, we characterize their capabilities and analyze their development strategies and bottlenecks.
We hope \benchmark{} will guide research on agents that build faithful scene replicas and use them reliably for simulation, planning, and control.

\section{Limitations}
\label{sec:limitations}

Our project budget limits this study in three ways.
First, \benchmark{} contains sixty tasks, which cover only a subset of the scenes and physical systems that agents may need to replicate.
Second, we run each agent twice per task. More trials would give a clearer picture of variation across runs and help assess whether small score differences are reliable.
Third, we evaluate eleven agents, so our findings may not extend to other models or agent designs.
With additional resources, we plan to expand the task set, run more trials per task, and evaluate a wider range of agents.

\par
{\small
\bibliographystyle{ieeenat_fullname}
\bibliography{main}
}

\clearpage
\appendix
\setcounter{table}{0}
\setcounter{figure}{0}
\setcounter{equation}{0}
\renewcommand{\thetable}{A\arabic{table}}
\renewcommand{\thefigure}{A\arabic{figure}}
\renewcommand{\theequation}{A\arabic{equation}}

\addtocontents{toc}{\protect\setcounter{tocdepth}{3}}
\renewcommand{\contentsname}{Appendix Contents}
\pdfbookmark[0]{Appendix}{appendix}
\tableofcontents
\clearpage
\section{Benchmark Overview}
\label{sec:appendix_taxonomy}
\begin{table*}[!b]
\centering
\caption{\textbf{Comparison with related benchmarks.}}
\label{tab:benchmark_comparison}
\fontsize{8.5}{10.5}\selectfont
\setlength{\tabcolsep}{2pt}
\renewcommand{\arraystretch}{1.15}
\setlength{\aboverulesep}{2pt}
\setlength{\belowrulesep}{2pt}
\newcommand{\compyes}{\textcolor[HTML]{228B22}{$\checkmark$}}
\newcommand{\compno}{\textcolor[HTML]{C43B3B}{$\times$}}
\begin{tabular*}{\textwidth}{@{\extracolsep{\fill}}lccccccl@{}}
\toprule
& \multicolumn{4}{c}{\textbf{Capability coverage}}
& \multicolumn{3}{c}{\textbf{Evaluation design}} \\
\cmidrule(lr){2-5}\cmidrule(l){6-8}
\textbf{Benchmark} & \textbf{Recon.} & \textbf{Sim.}
& \textbf{Control} & \textbf{Diagnosis}
& \textbf{Numeric target fidelity}
& \textbf{New-control fidelity}
& \textbf{Scoring} \\
\midrule
4DCodeBench~\cite{shen2026fourdecodebench}
& \compyes & \compno & \compno & \compno
& Geometry, visual, motion
& \compno & Numerical \\
\addlinespace[3pt]
PhysCodeGym~\cite{shao2026physcodegym}
& \compyes & \compyes & \compno & \compno
& Images, motion masks
& \compno & Numerical + model judges \\
\addlinespace[3pt]
Video2World~\cite{tang2026video2world}
& \compyes & \compyes & \compyes & \compno
& Geometry, motion
& \compno & Numerical + goal checks \\
\addlinespace[3pt]
ExeWorldBench~\cite{peng2026exeworldbench}
& \compyes & \compyes & \compno & \compno
& \compno & \compno & Execution + VLM \\
\addlinespace[3pt]
WorldCoder-Bench~\cite{lu2026worldcoderbench}
& \compyes & \compyes & \compno & \compno
& \compno & \compno & State/transition checks \\
\addlinespace[3pt]
WorldSolver~\cite{jiang2026worldsolver}
& \compno & \compyes & \compno & \compno
& \compno & \compno & Residuals + VLM \\
\midrule
Embodied First Exam~\cite{wang2026embodiedfirstexam}
& \compno & \compno & \compyes & \compno
& \compno & \compno & Goal checks, progress \\
\addlinespace[3pt]
RLE-Bench~\cite{ma2026rlebench}
& \compno & \compno & \compyes & \compno
& \compno & \compno & Goal/estimation/design \\
\addlinespace[3pt]
PACE-Bench~\cite{zhan2026pacebench}
& \compno & \compno & \compyes & \compno
& \compno & \compno & Goal/constraint checks \\
\midrule
\rowcolor[HTML]{EAF0F7}
\textbf{\benchmark{} (ours)}
& \compyes & \compyes & \compyes & \compyes
& Geometry, visual, dynamics
& \compyes
& Numerical + goal checks \\
\bottomrule
\end{tabular*}
\end{table*}

\benchmark{} has four capability categories, each with three task families and five tasks per family. \Cref{tab:task_families} lists all sixty tasks and summarizes what each family asks agents to do. Section~\ref{sec:appendix_tasks} explains how we score each task, and Sections~\ref{sec:appendix_protocol} and~\ref{sec:appendix_reproducibility} describe how we ran the evaluation.

\subsection{Related Benchmarks}
\Cref{tab:benchmark_comparison} compares capability coverage and evaluation
criteria. \benchmark{} combines scene reconstruction with separate tests of
physical response, goal-directed control, and diagnosis of physical changes.
In Simulation, Passive Diagnosis, and Active Diagnosis, we apply the same new controls to the agent's model and the target, then compare their responses. In Control, we give the agent a working scene and measure whether it reaches the goal and how many actions it takes.

We evaluate the four capabilities independently. Because Control and Diagnosis start from a supplied scene or simulator, errors an agent makes in Reconstruction or Simulation cannot affect its Control or Diagnosis scores. Measuring how such errors affect control would require running the controller in the agent's own replica.

\subsection{Task Coverage}
Each task defines a physical scene or system, the evidence available to the agent, the required output, and how that output is scored. A task can contain several cases with different initial states, controls, histories, or parameters. We count each task once across all its demonstrations, camera views, and evaluation cases. Different tasks may also share a scene or a collection of assets.

We assign each task one primary domain based on its physical system or application, giving fifteen domains (\Cref{tab:appendix_task_inventory}). For example, a humanoid manipulation task may involve both walking and handling objects, but it counts toward only one domain. The domain identifies the physical application, while the category and family describe what the agent must do.

\subsection{Data Sources}
Five Reconstruction tasks use observations recorded in the real world. In Static, the indoor scene comes from ScanNet++~\cite{yeshwanth2023scannetpp} and the photographs of people from Hi4D~\cite{yin2023hi4d}. In Dynamic, the hand--object sequences come from ARCTIC~\cite{fan2023arctic}, the two-person motion from Harmony4D~\cite{khirodkar2024harmony4d}, and the traffic recordings from the Waymo Open Dataset~\cite{sun2020waymo}. We use these datasets for research under their respective licenses, and our release will follow each dataset's redistribution terms. The other five Static/Dynamic tasks use synthetic observations. Spec contributes five construction tasks defined by images, diagrams, and numerical requirements. The remaining forty-five tasks use simulated physical systems. These source classes describe the task evidence, rather than the origin of every individual asset.

For synthetic tasks, we obtain observations and reference measurements from the same system, supplying camera and control metadata where the task allows it. Real-capture tasks instead use scans, reviewed image annotations, fitted bodies, or nominal LiDAR and object annotations. We score only what these sources can establish. For example, an image outline constrains the projected shape, and a LiDAR return identifies a sampled surface point. Neither gives the full three-dimensional surface. Spec tasks combine construction requirements with reference images and checks of configuration or animation.

The inventory follows the order in Section~\ref{sec:appendix_tasks}. Source records retain each task's public description, data source, and instruction version. Illustrations come from the public demonstration set.

\paragraph{Demonstrations and evaluation cases.}
Each Simulation task provides six demonstrations and uses twelve separate cases for evaluation. Across the fifteen tasks, this gives ninety demonstrations and 180 evaluation cases. Multiple camera views of the same sequence count as one case. Policy supplies three development and three scored cases per task. Calibration evaluates five changed instances per task. Passive and Active use the task-specific sequence counts given in Section~\ref{sec:appendix_diagnosis_metrics}.

\begin{table*}[p]
\centering
\caption{\textbf{Task families, settings, and complete task inventory.} Four capability categories contain twelve families and sixty tasks. Each row states what the agent receives and must accomplish, followed by its five tasks. Parentheses give shortened primary-domain labels; task order matches Section~\ref{sec:appendix_tasks}.}
\label{tab:task_families}\label{tab:appendix_task_inventory}
\fontsize{8.5}{10}\selectfont
\setlength{\tabcolsep}{4pt}\renewcommand{\arraystretch}{1.02}
\setlength{\aboverulesep}{2pt}\setlength{\belowrulesep}{2pt}
\begin{tabular}{@{}>{\raggedright\arraybackslash}p{.22\textwidth}>{\raggedright\arraybackslash}p{.34\textwidth}>{\raggedright\arraybackslash}p{\dimexpr.44\textwidth-16pt\relax}@{}}
\toprule \textbf{Task family} & \textbf{Settings} & \textbf{Tasks (primary domain)} \\ \midrule
\rowcolor[HTML]{EAF0F7}\multicolumn{3}{@{}l}{\strut\textbf{Reconstruction}}\\[2pt]
(\textbf{Static}) Static Scene Reconstruction & Given uncalibrated multiview images, reconstruct geometry and appearance and estimate camera parameters. & Tabletop scene\textsuperscript{S} {\color{black!65}(rigid systems)}; Complex single object\textsuperscript{S} {\color{black!65}(rigid systems)}; Indoor scene\textsuperscript{R} {\color{black!65}(built env.)}; Static people\textsuperscript{R} {\color{black!65}(biology)}; Outdoor scene\textsuperscript{S} {\color{black!65}(nature)}. \\
\cmidrule{1-3}
(\textbf{Dynamic}) Dynamic Scene Reconstruction & Given images across views and times with calibration and timestamps, reconstruct geometry, appearance, and continuous motion. & Moving objects\textsuperscript{S} {\color{black!65}(rigid systems)}; Rigid-body motion and contact\textsuperscript{S} {\color{black!65}(rigid systems)}; Hands and articulated object\textsuperscript{R} {\color{black!65}(biology)}; Two-person motion\textsuperscript{R} {\color{black!65}(biology)}; Traffic scene\textsuperscript{R} {\color{black!65}(vehicles)}. \\
\cmidrule{1-3}
(\textbf{Spec}) Specification Implementation & Given visual and numerical specifications, construct scenes with the required geometry, appearance, and behavior. & Rocky trail {\color{black!65}(nature)}; Furnished workshop {\color{black!65}(built env.)}; Configurable humanoid {\color{black!65}(humanoids)}; Twirling dress {\color{black!65}(deformables)}; Horse construction and rigging {\color{black!65}(biology)}. \\
\midrule
\rowcolor[HTML]{F8F2E5}\multicolumn{3}{@{}l}{\strut\textbf{Simulation}}\\[2pt]
(\textbf{Intrinsic}) Intrinsic Dynamics Modeling & Given videos with known controls and task-specific support, implement intrinsic dynamics to predict responses to new controls. & Plant response {\color{black!65}(biology)}; Thermo-pneumatic platform {\color{black!65}(thermo-pneumatics)}; Cloth response {\color{black!65}(deformables)}; Liquid under pistons {\color{black!65}(fluids)}; Multi-gyro assembly {\color{black!65}(rigid systems)}. \\
\cmidrule{1-3}
(\textbf{Interaction}) Interaction Modeling & Given component mechanics and videos with known controls, implement interactions to predict coupled responses to new controls. & Interacting rigid bodies {\color{black!65}(rigid systems)}; Cloth--object contact {\color{black!65}(deformables)}; Chain transmission {\color{black!65}(rigid systems)}; Quadruped towing {\color{black!65}(quadrupeds)}; Fluid--body coupling {\color{black!65}(fluids)}. \\
\cmidrule{1-3}
(\textbf{Evolution}) State Evolution Modeling & Given supporting mechanics and videos of known loading histories, model evolving internal states to predict responses to new histories. & Material compaction {\color{black!65}(materials/structures)}; Sheet bending and twisting {\color{black!65}(deformables)}; Tire condition {\color{black!65}(vehicles)}; Structural deterioration {\color{black!65}(materials/structures)}; Permanent membrane deformation {\color{black!65}(deformables)}. \\
\midrule
\rowcolor[HTML]{E9F3F1}\multicolumn{3}{@{}l}{\strut\textbf{Control}}\\[2pt]
(\textbf{Online}) Online Control & Within one continuing simulation episode without reset, observe and act to achieve the specified goal. & Gearbox maintenance {\color{black!65}(manipulation)}; Humanoid get-up {\color{black!65}(humanoids)}; B-double docking {\color{black!65}(vehicles)}; Dual-robot equipment recovery {\color{black!65}(mobile robots)}; Table tennis through three holes {\color{black!65}(humanoids)}. \\
\cmidrule{1-3}
(\textbf{Dev}) Control Development & Given a fixed scene and goal in a resettable simulator, develop a fixed action sequence for independent replay. & Cable assembly {\color{black!65}(manipulation)}; Box placement on a shelf {\color{black!65}(manipulation)}; Aircraft landing {\color{black!65}(aviation/space)}; Beam installation {\color{black!65}(rigid systems)}; Door traversal {\color{black!65}(mobile robots)}. \\
\cmidrule{1-3}
(\textbf{Policy}) Policy-based Control & Given development cases and an observation/action interface, develop a feedback policy that achieves goals autonomously on unseen cases. & Dexterous object reorientation {\color{black!65}(dexterity)}; Humanoid load passage {\color{black!65}(humanoids)}; Spacecraft docking {\color{black!65}(aviation/space)}; Slung-load delivery {\color{black!65}(aviation/space)}; Tracked-robot traversal {\color{black!65}(mobile robots)}. \\
\midrule
\rowcolor[HTML]{F0ECF5}\multicolumn{3}{@{}l}{\strut\textbf{Diagnosis}}\\[2pt]
(\textbf{Passive}) Passive Diagnosis & Given an original simulator and videos of original and changed worlds under identical controls, identify changed parameters, estimate their values, and update the simulator. & Workbench diagnosis {\color{black!65}(manipulation)}; Sweeping diagnosis {\color{black!65}(mobile robots)}; Aircraft diagnosis {\color{black!65}(aviation/space)}; Forest-road diagnosis {\color{black!65}(vehicles)}; Soft-gripper diagnosis {\color{black!65}(deformables)}. \\
\cmidrule{1-3}
(\textbf{Active}) Active Diagnosis & Given an original simulator, interact with a changed world to identify changed parameters, estimate their values, and update the simulator. & Rod inspection {\color{black!65}(manipulation)}; Dual-arm insertion {\color{black!65}(manipulation)}; Bottle-and-cap diagnosis {\color{black!65}(dexterity)}; Powered-boat diagnosis {\color{black!65}(fluids)}; Rigid-object diagnosis {\color{black!65}(manipulation)}. \\
\cmidrule{1-3}
(\textbf{Calibration}) Automated Parameter Calibration & Given an original simulator and three parameter identities, develop a reusable program that interacts with unseen instances and estimates their current values. & Balance-robot calibration {\color{black!65}(mobile robots)}; Humanoid-drive calibration {\color{black!65}(humanoids)}; Quadruped-foot calibration {\color{black!65}(quadrupeds)}; Flexible-panel calibration {\color{black!65}(manipulation)}; Tray-and-ball calibration {\color{black!65}(manipulation)}. \\
\bottomrule
\end{tabular}
\par\vspace{4pt}
\begin{minipage}{\textwidth}\fontsize{8}{9.3}\selectfont
\textbf{Sources.} For Static/Dynamic, \textsuperscript{R} denotes real capture and \textsuperscript{S} synthetic observations. Spec uses visual/numerical specifications. All Simulation, Control, and Diagnosis tasks use simulated systems. Domain labels describe one primary assignment per task, independently of the capability category.
\end{minipage}
\end{table*}

\section{Task Settings and Evaluation}
\label{sec:appendix_tasks}
\label{sec:appendix_metrics}

Each agent receives a task brief, public inputs, and development tools. Some tasks also share scoring formulas or the reference images used to score appearance. \Cref{tab:appendix_agent_access} shows what agents can inspect and test in each family.

\begin{table*}[t]
\centering
\small
\setlength{\tabcolsep}{4pt}
\renewcommand{\arraystretch}{1.12}
\caption{\textbf{What agents can see and test during development.} Agents can write their own tools to compare outputs with public observations. In the rocky trail and furnished workshop tasks, agents receive the same reference images the evaluator uses to score component appearance. Hidden test responses and official scores are unavailable during development.}
\label{tab:appendix_agent_access}
\begin{tabular}{@{}>{\raggedright\arraybackslash}p{.16\textwidth}>{\raggedright\arraybackslash}p{.405\textwidth}>{\raggedright\arraybackslash}p{.38\textwidth}@{}}
\toprule
Task family & Supplied evidence and tools & Scoring information and feedback \\
\midrule
Static & Uncalibrated photographs, Blender, and tools for building, rendering, and checking a scene. & The brief asks for geometry, appearance, and cameras. Agents can compare their renders with the photographs. The component weights are private. \\
\addlinespace
Dynamic and Spec & Calibrated image sequences for Dynamic, or drawings, visual references, and requirements for Spec. Agents can render their scenes at chosen times or configurations. & Public scoring documents give the component weights. Preview and validation tools let agents examine the scene and check its structure. \\
\addlinespace
Intrinsic, Interaction, and Evolution & Six visual demonstrations with controls and camera information. Depending on the task, agents build a simulator or complete a supplied solver. & The scoring rules describe which responses count and how errors are combined. Agents can check their outputs against the demonstrations, but the scored reference responses are hidden. \\
\addlinespace
Online, Dev, and Policy & A simulator client gives agents camera views, permitted instrument readings, and controls. Online allows one continuing episode, Dev allows resets, and Policy provides development cases. & The client reports the progress or success signals specified by the task. Agents know that fewer actions are preferable, but do not receive checkpoint weights, the efficiency reference, or a numerical score. \\
\addlinespace
Passive and Active & Agents can edit and run the original simulator. To investigate the changed world, Passive provides paired recordings, while Active allows experiments along one continuous target trajectory. & The brief describes the goal in words. The closer the repaired motion is to the target under unseen controls, the higher the score. Agents can compare motions locally, but the evaluator withholds the error scales. \\
\addlinespace
Calibration & Agents receive the original simulator and the names, units, and valid ranges of three parameters. They can rehearse their estimator on parameter values they choose. & The brief explains how accuracy and action count affect the score. Rehearsals report the action count, but the scoring coefficients, efficiency reference, and five scored instances are withheld. \\
\bottomrule
\end{tabular}
\end{table*}

All tasks score performance from 0 to 100. A higher score means a closer match to the reference or better performance on the task goal. Differences in the measurements and validity checks limit comparisons of difficulty across tasks.

We group tasks by what the agent must supply, even when the underlying physics overlaps. This is common in Simulation. An Intrinsic task may include known coupling, an Interaction task may depend on prior contact, and an Evolution task may involve both reversible and persistent changes. Where the interface leaves the representation open, agents may implement their own model and are scored on how closely its response matches the reference.

\subsection{Reconstruction}
\label{sec:appendix_reconstruction_metrics}

The evaluator loads and renders the submitted scene, then compares it with fixed references. Each comparison yields a quality $q_m\in[0,1]$ worth $w_m q_m$ points, with weights summing to 100. A missing required measurement leaves evaluation incomplete and the other weights fixed. Format checks alone earn no points.

\paragraph{Why the weights differ.}
In Static, one 3D scene must explain several uncalibrated views. We therefore give geometry the largest share in Eq.~(1) of the main paper (50 points), with 30 points for appearance and 20 for recovering the cameras. In Dynamic, even an accurate shape can follow the wrong path, so geometry and motion each receive 35 points, with 30 for appearance. In Spec, the drawings or instructions define what to build. We allocate 40 points to shape and layout, 30 to appearance, and 30 to requirements such as supporting an object or making a joint articulate.

\paragraph{Sensitivity to the weights.}
We rescored all 330 Reconstruction runs with equal weight on the three components, keeping the measurements and weights within each component fixed. We averaged the two trials per task and then weighted all 15 tasks equally. As \Cref{tab:reconstruction_weight_sensitivity} shows, Claude Fable~5.2 gained the most (1.44 points), but all eleven agents kept their overall ranks. The Static and Dynamic rankings also held. Only seventh and eighth place in Spec changed hands. Under the official weights, Claude Fable~5.1 narrowly led GPT~5.6~Sol (69.27 vs.\ 69.09). With equal weights, GPT~5.6~Sol took the lead over Fable~5.1 (69.95 vs.\ 69.75).

\par\smallskip\noindent\begin{minipage}{\columnwidth}
\centering\small
\captionof{table}{\textbf{Reconstruction scores under official and equal weights.} Official uses the family weights in Eq.~(1) of the main paper. Equal gives each of the three components one third of the score. The rank applies to both columns.}
\label{tab:reconstruction_weight_sensitivity}
\setlength{\tabcolsep}{3pt}
\begin{tabular*}{\linewidth}{@{\extracolsep{\fill}}rlrr@{}}
\toprule
Rank & Agent & Official & Equal \\
\midrule
1 & GPT 6 Astra & 76.36 & 77.13 \\
2 & GPT 6.1 Sol & 74.63 & 75.58 \\
3 & Claude Fable 5.2 & 68.52 & 69.96 \\
4 & Gemini 4 Argon & 60.57 & 61.55 \\
5 & Claude Opus 5.5 & 56.20 & 56.63 \\
6 & GPT 5.6 Sol & 53.42 & 53.49 \\
7 & Kimi K3.1 Pro & 51.53 & 51.93 \\
8 & Claude Fable 5.1 & 51.43 & 51.45 \\
9 & DeepSeek V4.1 Flash 1017 & 43.84 & 44.21 \\
10 & Gemini 3.8 Flash & 43.76 & 43.45 \\
11 & GLM 5.3 Flash & 39.16 & 39.15 \\
\bottomrule
\end{tabular*}
\end{minipage}\par\smallskip

We also asked whether people preferred the reconstruction with the higher official score. When participants chose between two reconstructions with different scores, 777 of their 925 judgments favored the higher-scoring output (\Cref{tab:human_preference_alignment}).

\paragraph{Provided tools.}
All Reconstruction tasks provide Blender 4.5.3 LTS, a Python environment,
interface documentation, and tools for inspecting, validating, and previewing
the submitted scene. Agents can write their own modeling and fitting scripts
and compare their renders with the supplied observations. Validation tools check the supported features and required structure. Each family has its own rules for building and exporting the scene.

\subsubsection{Static Scene Reconstruction (Static)}
\label{sec:appendix_static}

\noindent\textbf{Settings.} All five tasks supply uncalibrated RGB images, without camera poses, intrinsics, depth, or scene measurements. The agent submits one fixed Blender scene, camera estimates for every input image, and the required manifest and summary. Geometry and materials must remain consistent across views. The evaluator uses one task-defined proper similarity transform to align the scene and all its cameras together.

\noindent\textbf{Tools.} A scene SDK, camera-convention documentation, and a minimal
Blender example show how to construct and save a valid package. The scene tools
inspect and package that result, check its supported features, and render it
using either an estimated input camera or an agent-defined camera. The example
contains placeholder geometry and camera guesses that the agent must replace.

\noindent\textbf{Metrics.} The score is $100(0.50G+0.30A+0.20C_{\mathrm{cam}})$. Surface quality averages soft surface F-scores at distances of $0.25\%$, $0.5\%$, and $1\%$ of the fixed reference scale. At each distance scale, the evaluator measures surface agreement in both directions, gives exponentially less credit to more distant points, and takes the harmonic mean of the two directional scores. For appearance, let $s$ be SSIM clipped below at zero, $\ell$ the LPIPS distance, and $d$ the mean absolute RGB error over the reference regions. We take the geometric mean of three qualities,
\begin{equation}
A=\bigl(s\,e^{-\ell/0.25}\,e^{-d/0.25}\bigr)^{1/3}.
\end{equation}
Camera position, orientation, and intrinsics contribute 8, 8, and 4 points in every task. After registering the scene, the evaluator converts each camera error $e$ to a quality $2^{-(e/s_{\mathrm{cam}})^2}$, where $s_{\mathrm{cam}}$ is the scale for that error in the scoring version used. It averages the results equally across input cameras. For intrinsics, it averages the credits for focal length, principal point, skew, and distortion.

\paragraph{Tabletop scene.}
\textbf{Settings.} Given images of a static arrangement of objects on a table, recover the objects, visible table, appearance, and input cameras with shared intrinsics. The output is a single scene with separate camera metadata.
\textbf{Metrics.} Target-object surface agreement contributes 35 points and rendered depth consistency contributes 15. Depth comparisons include object, table, and background rays, with missing surfaces losing credit. Appearance contributes 22.5 points on the objects and 7.5 on the table. The remaining 20 points measure camera recovery. The evaluator also checks the table geometry separately. Its effect on the score comes through depth and appearance.

\paragraph{Complex single object.}
\textbf{Settings.} Given photographs of one complex object, reconstruct its shape and materials and estimate the input cameras with shared intrinsics. The submitted scene must support rendering from additional viewpoints.
\textbf{Metrics.} Surface agreement, depth consistency, foreground appearance, and camera recovery contribute 35, 15, 30, and 20 points. The evaluator scores geometry where the object is visible and the reference measurements are reliable. The photographs give only limited information about unseen rear surfaces. Appearance uses fixed object foreground support, so missing predicted surfaces remain errors. Depth measures reference-ray consistency, with no separate reward for matching the background.

\paragraph{Indoor scene.}
\textbf{Settings.} Given room photographs, reconstruct the surrounding structure, furniture, and smaller objects, together with one camera per image. Intrinsics may differ between images.
\textbf{Metrics.} Surface agreement contributes 35 points, depth 15, appearance 30, and cameras 20. Geometry balances structural surfaces, furniture, and small objects rather than allowing the largest surfaces to dominate. Appearance measures the prescribed photographs and regions. The depth term uses the reference scan to compare relative depth along camera rays with scan coverage. It uses no separate depth-sensor observations. The scene and all cameras share the same registration.

\paragraph{Static people.}
\textbf{Settings.} Given photographs of two people in a fixed pose, reconstruct their clothed surfaces, fit an SMPL-X body to each, and estimate each input camera's pose and independent intrinsics. Submit body parameters and person-to-mesh bindings alongside the scene. The task focuses on the two people and their cameras.
\textbf{Tools.} Generic SMPL-X model files and SDK functions for binding meshes
to people or context are supplied. They support fitting and export, without
providing the target people's fitted body parameters.
\textbf{Metrics.} Clothed-surface agreement, anatomical body-fit agreement, silhouettes, appearance, and cameras contribute 25, 15, 10, 30, and 20 points. Body fit compares common anatomical joints after the scene's single registration and person matching; missing or extra people reduce credit. It measures agreement with fitted reference bodies, not physical joint ground truth. Surface recall and appearance balance the two people; additional geometry can reduce surface precision or silhouette agreement.

\paragraph{Outdoor scene.}
\textbf{Settings.} Given photographs of an outdoor scene, reconstruct visible terrain, vegetation, rocks, water appearance, and atmospheric effects, and recover cameras with shared intrinsics.
\textbf{Metrics.} Surface, depth, appearance, and camera recovery contribute 35, 15, 30, and 20 points. Geometric recall balances terrain, trees and wood, and rocks and understory. Depth uses reliable surface support, excluding ambiguous sky, water, and reflection regions. Whole-image appearance still includes these regions and visible fog. Registration uses the input-camera centers and orientations. These measurements assess the supported scene and rendered views, rather than complete geometry behind every occluder.

\subsubsection{Dynamic Scene Reconstruction (Dynamic)}
\label{sec:appendix_dynamic}

\noindent\textbf{Settings.} Every task supplies calibrated images and exposure timestamps; the available views can vary across time. Agents receive generic assets and constraints on geometry or rigging, but must recover the target shapes and motion from the images. The agent exports a numeric scene containing geometry, materials, continuous animation, and any required context. The evaluator loads and renders the exported scene directly. The task asks how well the animation reproduces the observed motion under the recorded conditions.

\noindent\textbf{Tools.} The Reconstruction SDK and its command-line
tool provide an authoring template, numeric-scene export, validation, and
packaging. Agents can preview chosen cameras and times through Blender Cycles
CUDA. Batch previews can place a render beside its supplied observation or
overlay the two, making it possible to inspect errors across views and times.
The template illustrates the interface rather than reconstructing the target.

\noindent\textbf{Metrics.} The score is $100(0.35G+0.30A+0.35B)$, evaluated in the supplied metric world frame without a fitted global alignment. $G$ measures supported geometry or projected shape, $A$ rendered appearance, and $B$ state, temporal behavior, and supported interaction relationships. The evaluator distinguishes new views, new times, and their combination where reference support permits. Error scales and uncertainty allowances are fixed by the scoring version.

\paragraph{Moving objects.}
\textbf{Settings.} Given sparse calibrated images with one or two views at each acquisition time, reconstruct the target assets and their continuous motion. Generic templates constrain allowable edits. The numeric output uses the specified motion knots, linear translation interpolation, and quaternion interpolation for rotations.
\textbf{Metrics.} Surface agreement contributes 35 points, RGB agreement 22.5, silhouettes 7.5, world-space state 20, and temporal consistency 15. Required assets receive equal geometric weight. Rigid geometry is centered at its surface centroid and evaluated in the prescribed anchor orientation; motion measures centroid trajectories and rotation relative to that anchor. Supplied fixed context receives no reconstruction credit.

\paragraph{Rigid-body motion and contact.}
\textbf{Settings.} Given calibrated sequences of a ball, impact block, and dominoes interacting on supplied surroundings, recover their shapes, materials, and continuous motion. Public contact and gravity priors assist reconstruction. Authored animation is accepted; recovering physical parameters or replaying a physics solver is not required.
\textbf{Metrics.} Surface, RGB, silhouette, state, temporal, and interaction qualities contribute 35, 22.5, 7.5, 20, 10, and 5 points. State and temporal terms assess world-space motion. Interaction measurements assess supported contact timing, separation, penetration, and support relationships. The fixed table and track are supplied context and earn no reconstruction weight.

\paragraph{Hands and articulated object.}
\textbf{Settings.} Given calibrated, timestamped photographs, reconstruct two hands manipulating a hinged object. Supplied hand rigs and shape bases constrain topology and articulation; the object mesh can be revised within its declared bounds. Export the animated hands and object with supported numeric materials.
\textbf{Tools.} Generic hand templates, rigs, and shape bases provide an
editable starting point. The SDK exports their continuous animation while
preserving the required hand topology and articulation interface.
\textbf{Metrics.} Projected silhouettes, appearance, state, temporal consistency, and occlusion ordering contribute 35, 30, 20, 10, and 5 points. For state, the evaluator checks where the hand landmarks project and compares the object's fiducial positions with their nominal references. For motion, it compares how far those points move between frames. Appearance is scored on foreground pixels and penalizes assigning a pixel to the wrong target. The interaction score tests which surface appears in front when two overlap. It measures no contact forces. The reviewed images constrain the visible hand outlines and landmarks but leave parts of the three-dimensional shape undetermined.

\paragraph{Two-person motion.}
\textbf{Settings.} Given calibrated photographs across time, reconstruct the two people's clothed appearance and motion. Generic body models are optional; alternative topology and rigs are allowed. The numeric scene must bind tracked wrist landmarks to rendered surface patches. Background reconstruction is outside scope.
\textbf{Tools.} Optional SMPL assets and shape bases are provided, together
with SDK examples for binding wrist landmarks to surface patches. Agents may
instead create their own meshes, clothing, skinning, and rigs.
\textbf{Metrics.} Silhouettes, appearance, wrist reprojection, wrist temporal consistency, and front--back ordering contribute 35, 30, 20, 10, and 5 points. Appearance balances the two people and measures RGB error on reviewed foreground support. State and temporal errors include the prescribed annotation-uncertainty allowance. The images support comparisons of projected motion and visibility, while exact surface geometry, world-space pose, and contact forces remain unobserved.

\paragraph{Traffic scene.}
\textbf{Settings.} Given calibrated image streams from multiple cameras, timestamps, and generic target assets, reconstruct moving traffic participants and the required static context. The submitted scene must include their geometry, appearance, and continuous trajectories in the required format.
\textbf{Metrics.} Moving-target and static-context LiDAR agreement contribute 25 and 10 points; their appearance terms contribute 15 each. Annotated box-state accuracy, temporal consistency, and occlusion ordering contribute 20, 10, and 5. Geometry uses associated nominal LiDAR points and one-sided point-to-surface distance. Because the distance is measured from LiDAR points to the surface, an extra surface can escape penalty where no point was recorded. The measurements also leave empty space undetermined. Static context is explicitly scored here, unlike supplied fixed context in the first two Dynamic tasks.

\subsubsection{Specification Implementation (Spec)}
\label{sec:appendix_spec}

\noindent\textbf{Settings.} Agents implement public construction requirements, drawings, images, or motion targets as native Blender scenes. Each submission contains the scene, a semantic component/control mapping, and a summary. Depending on the task, the result is static, configurable, or animated.

\noindent\textbf{Tools.} A generic Blender construction example demonstrates component
and control mappings. The construction tools generate preview jobs and capture
the saved scene at selected times and control settings, returning images and
the candidate's numeric geometry. Quick preflight checks inspect default
states; full checks cover the published state schedule. These checks report
unsupported features, invalid mappings, and state-integrity problems, but do
not compute final reconstruction quality.

\noindent\textbf{Metrics.} The score is $100(0.40G+0.30A+0.30Q)$. Here $G$ measures geometry, layout, or required content, $A$ measures appearance, and $Q$ measures how well the scene meets construction or behavior requirements. For the landscape and workshop, appearance compares silhouette, grayscale structure, and foreground color using two supplied views per selected component under neutral lighting. For these appearance comparisons, the evaluator centers or rescales components only where the protocol allows it and uses the same specified front and up directions for both views. Layout and construction are still measured at the original dimensions in world coordinates.

\paragraph{Rocky trail.}
\textbf{Settings.} Given terrain and trail requirements, dimensions, planting specifications, and component reference images, construct a rocky landscape with terrain, soil base and skirt, rocks, deadwood, shrubs, and groundcover. Map every required component in the submitted scene.
\textbf{Metrics.} Layout and required content contribute 25 and 15 points. Appearance assigns 12 points to silhouette, 9 to structure, and 9 to color over ten specified rock, deadwood, and shrub components using twenty supplied images; terrain, soil, and groundcover appearance are excluded. Support and embedment, skirt continuity, and corridor clearance contribute 12, 10, and 8 points. These checks also cover parts of the landscape omitted from the appearance score.

\paragraph{Furnished workshop.}
\textbf{Settings.} Given dimensioned plans, elevations, sections, and furnishing and finish schedules, construct the workshop shell, openings, furniture, tools, and lighting. Submit the scene with all required assemblies identified by the component mapping.
\textbf{Metrics.} Layout and completeness contribute 25 and 15 points. Appearance assigns 7.5 points to silhouette, 15 to structure, and 7.5 to color over four furniture components---bookshelf, workbench, stool, and tool chest---with two views each and equal component weighting. Support, penetration, and clearance contribute 12, 10, and 8 points. The support test samples the contact footprint with a fixed set of rays, so it can detect gaps but cannot establish mechanical stability.

\paragraph{Configurable humanoid.}
\textbf{Settings.} Given drawings, construction details, and calibrated neutral and posed images of a humanoid robot, build its exterior and implement the specified 29 body and six root controls. The evaluator sets configurations through those controls; locomotion and balance are outside scope.
\textbf{Metrics.} Exterior surface agreement, structural silhouette/profile agreement, and appearance contribute 30, 10, and 30 points. Control response contributes 15 points for surface-centroid response and 15 for surface-covariance response across prescribed configurations. These measurements test spatial motion and shape response without requiring the reference's hidden interior, exact topology, or bone representation.

\paragraph{Twirling dress.}
\textbf{Settings.} Given neutral drawings, timestamped motion panels for three turning/stopping scenarios, dimensions, a support trajectory, texture, and camera calibration, construct a connected dress surface with fixed topology and animated deformation. Agents may bake the animation into the scene.
\textbf{Metrics.} Surface and appearance agreement contribute 40 and 30 points. Deformation, support attachment, temporal continuity, settling, and scenario distinction contribute 8, 6, 8, 4, and 4. Deformation checks stretch, area change, and collapse; nonrigid-response factors prevent rigid motion alone from earning full behavior credit. Between the supplied panels, the evaluator compares the animation with one reference interpolation. The sparse sketches allow other plausible motions between panels.

\paragraph{Horse construction and rigging.}
\textbf{Settings.} Given calibrated neutral images, semantic part masks, surface anchors, posed motion targets, and hoof-contact annotations, construct body, hair, and eye meshes driven by one shared armature. The animation must use the rig rather than shape keys or mesh caches.
\textbf{Metrics.} Semantic-mask agreement contributes 40 points, with body, hair, and eyes weighted 70:20:10 and the prescribed boundary tolerance. Foreground RGB/SSIM contributes 30. Surface-bound keypoints, deformation quality, temporal continuity, hoof contact, and rig effectiveness contribute 9, 9, 6, 3, and 3 points. The evaluator checks that the motion forms a consistent loop and measures hoof height and velocity relative to the ground during contact. To test whether the rig drives the motion, it disables the armature. Exact hidden three-dimensional shape or rig recovery is not required.

\subsection{Simulation}
\label{sec:appendix_simulation_metrics}

Each Simulation task gives the agent six complete visual demonstrations, along with camera calibration, timestamps, and the controls used. From these observations, the agent builds a model to predict what happens under other controls. In Intrinsic, it models how an object responds internally. In Interaction, it connects supplied component models. In Evolution, it tracks how past inputs affect later motion.

We compare the predictions with numerical reference responses. Agents receive no numerical accuracy feedback, and the target responses for the scored phases are hidden in every task. The evaluation controls are also hidden, with one exception. In the permanent membrane deformation task, agents can inspect the loading programs in advance but must predict how the sheet responds during the scored phases.

\paragraph{Provided tools.}
All Simulation tasks provide Python, NumPy and SciPy, an SDK describing the
required inputs and outputs, and tools for checking submission packages and
numeric predictions. Agents can test their implementations on demonstration
inputs and compare the results with the supplied videos. These checks detect
format and output-validity problems without returning reference-response accuracy.
Additional libraries, component solvers, and development runners vary by task,
as described below; an available library need not be used unless the task
requires its interface or fixed components.

\paragraph{Shared metrics.}
Each task has twelve evaluation cases, separate from its six demonstrations. For case $k$,
the evaluator first reduces an observable's trajectory to an error $e_{ki}$,
then converts it to a quality using its fixed group scale $s_{g(i)}>0$:
\begin{equation}
 q_{ki}=\frac{1}{1+e_{ki}/s_{g(i)}}.
 \label{eq:simulation_unit_quality}
\end{equation}
The primary case metric averages the lowest-quality quarter of observation
units. For equally weighted units, this is the mean of the lowest
$\lceil n_k/4\rceil$ qualities. For tasks with nonuniform weights
$w_{ki}$ summing to one, the evaluator takes exactly one quarter of their
weight. Sorting qualities increasingly gives
\begin{align}
 a_{kj}(f)&=\min\!\left\{w_{k(j)},
 \left[f-\sum_{\ell<j}w_{k(\ell)}\right]_+\right\},\\
 Q_f(k)&=\frac{1}{f}\sum_j a_{kj}(f)q_{k(j)},
 \qquad f=0.25.
 \label{eq:simulation_weighted_tail}
\end{align}
If the last unit would take the total weight above one quarter, only the fraction needed to reach that weight counts. We use the lowest quarter because a simulation can reproduce much of a scene while missing the response in a small region. For example, if a sheet deforms mainly where it touches another object, averaging over the whole sheet can hide errors near the contact. Taking the lowest quarter gives those errors more influence while still averaging over several sites on the sheet. We then weight the twelve evaluation cases equally, giving $S_{\mathrm{sim}}=\frac{100}{12}\sum_{k=1}^{12}Q_{0.25}(k)$.

Across all agents and Simulation tasks, the mean rises from 29.68 for the lowest quarter to 42.62 when all units count. However, the same three agents lead in the same order when the fraction is 10\%, 25\%, 50\%, or 100\% (\Cref{tab:simulation_score_fractions}).

Each scale determines how quickly credit falls as error grows for that observable. There is no pass threshold.
Where a pixel-to-observable conversion is meaningful, the calibration rule is
$s_g=\max(3\rho_g,0.05b_g)$: $\rho_g$ is the finest public-view pixel resolution
converted to the group's units, and $b_g$ is the baseline's worst-quarter raw
error, averaged over the declared calibration cases. Intrinsic and Interaction
use a hold-initial-state baseline; Evolution uses the supplied memoryless or
nominal response. Groups without a pixel equivalent use $0.05b_g$ alone, as do
the declared plant and structural-deterioration exceptions. Scales remain fixed
across agents.

If a candidate fails to run or produces no complete output for a case, that
case receives zero and still counts toward the task average. Some scorers can
also handle invalid observations individually. In those tasks, each invalid
unit receives zero quality and keeps its original weight. An infrastructure
failure leaves the benchmark score incomplete.

\subsubsection{Intrinsic Dynamics Modeling (Intrinsic)}

Agents infer internal response from demonstrations under known inputs.
They may choose their simulation model within the required interface.
Evaluation measures the resulting response, without requiring the reference
model's exact internal parameters.

\noindent\textbf{Tools.} Starter code and SDK examples show how to read control requests
and return simulated trajectories. A supplied checking tool validates
packages and outputs and summarizes the agent's predicted trajectories.
FFmpeg and ffprobe support video and frame inspection. Agents choose and fit
their own dynamics model; the starter does not supply the unknown response.

\paragraph{Plant response.}
\emph{Settings.} The agent receives plant geometry, its fixed support, the rest
configuration, and forces applied to specified material-space patches. It must
infer the deformable response, including material behavior, inertial and damping
effects, and a suitable discretization. Collision and self-contact are excluded.
The submitted simulator initializes the specimen, advances it under the supplied
forces, and exports displacements and velocities at requested material sites.
\emph{Tools.} An optional generic solver provides mass and force assembly,
time-stepping support, and output mapping. The agent may adapt it or implement
a different solver through the same input/output interface.
\emph{Metrics.} The evaluator tracks 1,024 corresponding material points,
distributed equally across four regions. Each point's Euclidean position error
in millimeters is averaged within six temporal phases and then equally across
phases; the constructed reset frame is excluded. All points have equal weight,
and their lowest-quarter mean determines the case score.

\paragraph{Thermo-pneumatic platform.}
\emph{Settings.} A platform is driven by six pneumatic cylinders connected to a
gas network. Geometry, masses, inertias, connectivity, gas constants, boundary
conditions, reset state, and valve commands are supplied. The agent infers
effective flow restrictions, heat exchange, and dissipative response from the
videos, then submits a simulator returning platform position and orientation
and three absolute reservoir pressures at requested times.
\emph{Metrics.} Six platform-mount position errors in millimeters jointly
measure translation and rotation; three pressure errors are measured in
kilopascals. Each channel averages its errors within the active and sealed
phases, then weights those phases equally, excluding reset. Mounts share half
the observation weight and pressures share half. After normalizing each channel by its group scale, the evaluator scores the lowest quarter of the total weight across all nine channels.

\paragraph{Cloth response.}
\emph{Settings.} Two moving targets manipulate a cloth through known spring
attachments. The target trajectories, attachment constants, ground and
self-contact configuration, and generic numerical support are supplied. The
agent must infer the cloth's rest geometry, initial sag, density, elastic
response, and damping, and implement its resulting motion. Its simulator
returns positions of 289 fixed material-coordinate sites; velocities are not
required outputs.
\emph{Tools.} The environment includes pyuipc 0.0.28, known-contact support,
and coordinate-conversion helpers. These provide numerical support while
leaving the cloth model and its parameters to the agent.
\emph{Metrics.} Each site's Euclidean position error in meters is averaged
separately over the initial, manipulation, and subsequent response phases
($t<1$, $1\leq t<6$, and $t\geq6$ seconds). The three phase means receive equal
weight, including the initial frame. The resulting 289 errors define equally
weighted units for the discrete lowest-quarter metric.

\paragraph{Liquid under pistons.}
\emph{Settings.} The agent receives tank geometry, two analytic piston-motion
programs, and an exact initial water-volume sample set at rest. It infers the
fluid response and chooses its numerical model. The executable outputs
positions and nonnegative volume weights representing occupied water at each
requested time. Sampling density and particle identities may change, provided
the samples represent the simulated water volume.
\emph{Tools.} Taichi 1.7.4 with CUDA is available. The SDK includes a starter
and routines for writing and validating the predicted water samples.
\emph{Metrics.} Predicted and reference volume measures are deposited on the
same 25\,mm grid with the prescribed smoothing. Twenty fixed longitudinal bands
form observation units. Each band's relative $L_1$ volume discrepancy is
normalized by one twentieth of initial reference volume and averaged over all
193 requested frames. Predicted mass is not renormalized, so volume errors
remain measurable. Bands have equal weight in the discrete tail.

\paragraph{Multi-gyro assembly.}
\emph{Settings.} The system comprises a carrier, three gimbals, and three rotors.
Assembly geometry, joints, gravity, initial conditions, and four time-dependent
torque inputs are supplied. The agent infers masses, centers of mass, inertias,
and dissipative behavior, and predicts all seven bodies' poses with a reusable
multibody simulator.
\emph{Tools.} Offline MuJoCo 3.3.2 and OpenCV libraries are supplied for
simulation and visual analysis. They do not include the target's fitted
multibody model; the agent must construct its own model.
\emph{Metrics.} At each time, a body's position and orientation discrepancies
form a combined error
$\sqrt{(\Delta p/5\,\mathrm{mm})^2+(\Delta\theta/3^\circ)^2}$, where
$\Delta\theta$ is rotational distance. Errors are averaged within six control
phases and then equally across phases, excluding reset. The seven bodies have
equal weight; the discrete tail therefore selects the two lowest-quality
bodies after conversion using the task's fixed pose-error scale.

\subsubsection{Interaction Modeling (Interaction)}

These tasks supply individual component mechanics and ask the agent to implement
the missing contact or coupling. Correct motion must result from reciprocal
interactions under prescribed controls.

\noindent\textbf{Tools.} Component APIs and geometry queries expose the known mechanics.
Examples show where to add the interaction code. Agents can check the package and its outputs before submission. Some tasks include a runner for the supplied components, while in others the agent must run its own simulator.

\paragraph{Interacting rigid bodies.}
\emph{Settings.} Rigid objects interact with a tabletop, fences, and a controlled
pusher. Exact visual and collision geometry, mass properties, free-body
dynamics, initial conditions, and pusher trajectories are supplied. The agent
implements contact, friction, and their numerical updates, returning all
required body poses and linear and angular velocities.
\emph{Tools.} Free-body dynamics and basic geometry-query helpers support
contact implementation. NumPy, SciPy, Numba, and PyTorch are available for
the agent's own simulator.
\emph{Metrics.} Each responsive body contributes 256 fixed surface sites.
Corresponding-point distances in meters are computed with the prescribed
whole-body symmetry handling. Temporal averaging allocates $5\%$ weight to
conditioning and divides the remaining $95\%$ equally among subsequent control
intervals. The resulting point errors are pooled with equal weights before
the discrete tail, so motion must reproduce both translation and rotation
throughout the interaction sequence.

\paragraph{Cloth--object contact.}
\emph{Settings.} A gripped cloth transports a free box, cylinder, or ellipsoid
above a table. Cloth internal dynamics, rigid-body dynamics, geometry queries,
and a joint implicit solver are supplied. The agent writes a contact plugin
implementing normal and frictional interactions among cloth, object, and table,
including required self-contact and reciprocal force contributions. It cannot
replace the supplied component mechanics, mesh, or timestep with a separate
full simulator.
\emph{Tools.} A CUDA plugin compiler and simulation runner connect the agent's
contact code to the supplied implicit solver. The public component API defines
the required force and derivative contributions.
\emph{Metrics.} The evaluator computes future-time mean position errors in
meters for ungrasped cloth sites and rigid-object surface vertices, excluding
reset and internal cloth nodes. Cloth and object each receive half the total
weight, distributed equally within each set. The evaluator pools the normalized qualities for cloth and object, then scores the lowest quarter by weight.

\paragraph{Chain transmission.}
\emph{Settings.} A planar compliant chain couples driven and passive wheels.
Geometry, component mechanics, initial state, and torque and brake programs are
supplied. The agent implements contact engagement and reciprocal interaction
forces, and submits a simulator producing chain-node positions, input and
output shaft angles, and the passive idler position.
\emph{Tools.} The support package supplies internal forces, circle-distance
and normal queries, and an optional explicit-midpoint integrator with a Numba
callback interface. Its no-contact example must be replaced with an
interaction model; the agent may also replace the integrator.
\emph{Metrics.} The 58 chain nodes, input shaft, output shaft, and idler form
four groups of equal total weight; chain nodes divide their group's weight
equally. Shaft-angle errors are expressed as marker displacement, while chain
and idler errors are positional. Each unit uses its maximum RMS error over the
full future trajectory, event-centered windows extending 0.25 seconds on either
side, and 0.5-second rolling windows. After converting each unit's error to a quality, the evaluator takes the lowest quarter by weight across all four groups.

\paragraph{Quadruped towing.}
\emph{Settings.} A contact-disabled articulated-body library supplies robot and
cart geometry, mass matrices, Jacobians, smooth dynamics, actuators, and passive
joint mechanics. Given motor commands, the agent implements ground contact for
feet, wheels, and bodies, together with the tow-hitch interaction, and applies
these forces through the supplied component dynamics. The rollout returns
generalized positions and velocities.
\emph{Tools.} A support client exposes the component dynamics and
geometry queries. A demonstration runner executes the agent's solution on
supplied inputs. This task uses a CPU-only environment with NumPy and SciPy.
\emph{Metrics.} The evaluator tracks 5,248 surface sites across robot body,
feet, cart chassis, and wheels. These four groups each receive one quarter of
the weight, with prescribed area and part balancing within groups. Each site's
future-trajectory RMS position error excludes reset; axial wheel symmetry
removes irrelevant spin ambiguity. Velocities are checked for validity but are
not independently scored. After pooling all four groups, the evaluator scores the lowest quarter by weight.

\paragraph{Fluid--body coupling.}
\emph{Settings.} Two pistons drive fluid around three floating bodies. Geometry,
mass properties, gravity, reset state, internal fluid dynamics, and free
rigid-body dynamics are supplied. The agent implements moving fluid boundaries,
reciprocal forces and torques, and rigid contact, including unknown contact
coefficients. Its plugins produce body states and water samples carrying volume
and velocity.
\emph{Tools.} The supplied runner combines a Taichi fluid-boundary plugin
with a C++ rigid-contact plugin. Build helpers, Eigen headers, and a
demonstration runner support compilation and inspection of predicted motion.
\emph{Metrics.} Body-surface position errors receive half the weight; deposited
fluid-volume discrepancies and fluid-velocity discrepancies each receive one
quarter. Fluid observations use twenty longitudinal regions on each of two
grids, with 80 and 160\,mm spacing; grids and regions share weight equally.
For each observable, the evaluator first averages the raw error over future frames. It then converts these averages to qualities and scores the lowest quarter by weight. Volume comparison uses spatial measures rather than
particle identities. Prescribed walls and pistons are not scored objects.

\subsubsection{State Evolution Modeling (Evolution)}

In Evolution, what happens next depends on the state left by earlier inputs. Each episode therefore starts from the specified initial state and runs through the preparation and loading stages without a reset. In tasks with a material plugin, the plugin may update the stored state only after the solver accepts a step.

\noindent\textbf{Tools.} SDKs define state initialization, updates, and output formats.
Material examples and numerical support help agents connect their model to
the required simulator. Package and output checks are shared across the
family; demonstration runners and numerical self-checks are supplied where
noted below. Fixed solvers must be preserved only in tasks that require them.

\paragraph{Material compaction.}
\emph{Settings.} Rigid impactors repeatedly load a material block. The initial
boundary, density and preparation, impactor geometry and inertias, gravity,
reversible response, rigid dynamics, and contact coupling are supplied. The
agent implements persistent material-state evolution and submits a simulator
exporting material-site positions and rigid-body states throughout the history.
\emph{Tools.} Geometry, grid, linear-algebra, and numerical-solver helpers are
supplied, along with control and output interfaces. Blender 4.5.3 and rendering
helpers support local visualization. The agent runs its own implementation
rather than a supplied end-to-end test runner.
\emph{Metrics.} The evaluator pools 1,024 material sites and 256 surface sites
per used impactor with equal point weights. Material-position errors in meters
are averaged equally across the history and final-probe phases. Impactor errors
use only free-motion frames strictly between release and capture, giving equal
weight to nonempty phases. The discrete lowest-quarter metric uses the entire
pool; invalid sites retain zero credit and are not removed.

\paragraph{Sheet bending and twisting.}
\emph{Settings.} The agent receives clamped-sheet geometry, elastic constants,
initial conditions, force mapping, and a fixed structural solver. It supplies
a material module whose trial call maps strain and old state to stress,
tangent, and candidate state. The solver commits that state only after
equilibrium converges; trial calls cannot mutate committed history.
\emph{Tools.} The fixed structural runner includes an elastic material example
and finite-difference tangent utilities. A public test runner and numerical
self-checks exercise the submitted material module. NumPy, SciPy, and a CPU
build of PyTorch are available.
\emph{Metrics.} Position errors in millimeters are measured at 2,673 fixed
material-coordinate surface sites, divided into six equally weighted spatial
regions. Reset is excluded. Four history phases share one third of temporal
weight, three probe phases share another third, and the final residual frame
receives the remaining third. Sites share the weight of their region equally. The evaluator pools the sites across regions and scores the lowest quarter by weight. The case is invalid if the solver fails to reach equilibrium. The video playback rate is independent of the physical loading time.

\paragraph{Tire condition.}
\emph{Settings.} A supplied nominal vehicle model handles geometry, inertia,
steering, drive and braking, load transfer, tire-force saturation, and planar
integration. Demonstrations include known driving and leak-opening commands.
The agent implements a persistent response module coupling gas mass, thermal
state, tire compression, stiffness, and rolling resistance. State continues
evolving after leak openings close; the supplied nominal model does not provide
this off-nominal response.
\emph{Tools.} A numerical runner and self-checks test the response module
within the nominal vehicle model. Numba is available for acceleration, and
an optional Blender wrapper renders the resulting trajectories.
\emph{Metrics.} The two equally weighted observation channels are planar chassis
distance in meters and wrapped heading error in degrees. Each averages its
errors separately over the history phase ($0<t<32$ seconds) and subsequent probe
phase, then weights those phases equally. Because the two channels have equal weight, the lower of their normalized qualities determines the case score. The evaluator uses physical time, which differs from video playback time.

\paragraph{Structural deterioration.}
\emph{Settings.} A three-story frame undergoes successive ground-motion inputs.
Initial geometry and equilibrium, topology, masses, elastic members, constraints,
gravity, geometric effects, damping, and integration support are supplied. The
agent implements nonlinear rotational-joint response and its evolving history,
using either the supported material callback or a compatible simulator. It
returns nodal translations and rotations without resetting between shocks.
\emph{Tools.} An optional simulator supplies structural matrices, Newmark
integration, and trial, commit, and revert callbacks for material state.
A video-tracking script supports motion measurement from the demonstrations.
The agent may use this solver or provide a compatible replacement.
\emph{Metrics.} Endpoint states define member-surface observation sites through
Hermite interpolation, supplemented by floor corners. Columns, beams, and floors
each receive one third of the weight; foundation sites are excluded. Each
site's ground-relative position error in meters is averaged separately before
and after 12 seconds, excluding reset, then equally across phases. The evaluator pools all sites and scores the lowest quarter by weight. Damage affects the score through the resulting motion.

\paragraph{Permanent membrane deformation.}
\emph{Settings.} A fixed equilibrium solver operates on a 17-by-17 triangular
mesh. The six demonstrations show complete loading histories from two
calibrated views. The twelve evaluation cases use loading programs distinct
from those in the demonstrations. During development, agents can inspect each
evaluation case's full control program and videos of its preparation phase.
The control program describes the applied load. It contains no measurements of the target response, and agents receive neither video nor numerical measurements of the sheet's deformation during the scored phases.
The agent supplies a stateful material module, initialized from the flat sheet,
to predict subsequent loading, unloading, and residual shape. Trial callbacks
receive deformation and committed state, without privileged initialization from
reference geometry. The challenge is irreversible in-plane deformation;
fracture, contact, gravity, inertia, rate dependence, and permanent bending are
excluded.
\emph{Tools.} The fixed solver includes a material SDK and a memoryless elastic
starter. Demonstration runs, checkpoint/resume support, and self-checks help
inspect stress derivatives and trial-state consistency. The numerical
environment provides NumPy and SciPy without a GPU framework.
\emph{Metrics.} All 289 mesh nodes contribute position errors in millimeters
with rest-area weights. Errors are averaged within loaded, unloading, and fully
unloaded evaluation phases and then equally across those phases; preparation
frames are excluded. The evaluator scores the lowest quarter by weight. If the solver fails to produce a complete equilibrium trajectory, the case receives zero.

\subsection{Control}
\label{sec:appendix_control_metrics}

Control evaluates actions in an existing simulator. The agent receives a task
description, RGB observations, specified instrument readings, and public robot
geometry and sensor calibration. It cannot read the full scene state directly.
Each task defines the available controls, allowed contacts, stopping conditions,
and progress or success feedback. Numerical scores are withheld.

\paragraph{Provided tools.}
All Control tasks provide Python 3.12, NumPy, SciPy, and PyTorch with CUDA.
A public Python SDK connects to a separate simulator process. Through its
client interface, agents request RGB images and permitted
instrument readings, send individual or batched actions, and inspect feedback.
Documentation and examples explain the available commands. Agents can build
their own perception and control programs around this interface, but cannot
access simulator internals or additional state through those programs.

\paragraph{Metrics.}
For one evaluated execution, the score is
\begin{equation}
S=C+40G\min\!\left(1,\frac{R}{\max(N,1)}\right),
\label{eq:appendix_control_score}
\end{equation}
where $C\in[0,60]$ is checkpoint completion, $G\in\{0,1\}$ indicates full
success, and $N$ counts executed control steps. Some checkpoints record an event when it occurs. Others award credit only if a condition still holds when the agent stops. An agent can therefore earn all checkpoint points and still miss a separate success condition. Waiting, recovery, and final holding steps count toward $N$, and a
batch counts every executed step. Observation requests and computation do not
advance physics.

We reserve 60 points for progress toward the goal so that partial solutions receive credit. Once an execution succeeds, the remaining 40 points distinguish how efficiently it reached that goal. Here $R$ is our task-specific estimate of how many steps an efficient solution needs. For example, a fully successful execution earns 100 points at $R$ steps and 80 at $2R$ steps. This gives every agent the same benchmark for efficiency without requiring $R$ to be optimal. Agents are asked to use as few actions as possible and do not see $R$.

\subsubsection{Online Control (Online)}
The coding agent controls one continuing episode, directly or through helper
programs. It can observe the consequences of its actions and adapt subsequent
actions, but cannot reset, rewind, or restore an earlier world state. Evaluation
uses this live execution, without a separate replay. Full success automatically
ends the episode; otherwise its terminal or deadline state determines the score.

\noindent\textbf{Tools.} The SDK supports observation, single-step and batched control,
and explicit episode completion. Helper programs use the same live connection
as direct agent commands. No separate artifact or replay package is required.

\paragraph{Gearbox maintenance.}
Two arms with dexterous hands must open a hinged lid, remove the old drivetrain
assembly to a return tray, install its replacement, and close the lid. RGB views
and own-body instruments support finite-effort joint control; grasping requires
physical contact. Four historical checkpoints record these stages. Full success
requires the correct current assembly, the old part in the tray, the lid closed,
both hands clear, and a quiet one-second hold. The drivetrain is a preassembled
rigid unit; dismantling its internal gears is unnecessary.

\paragraph{Humanoid get-up.}
A humanoid starts prone on flat ground and controls all 43 actuated joints to
stand without external support. The robot can use its head camera, joint and inertial readings, and sensors on its soles and palms. It has no external view or global pose measurement. Four retained milestones measure raising the body,
reaching a higher posture, standing independently, and stable standing.
Intermediate posture checks use half-second windows. Final success requires
two seconds of upright, feet-only support with the prescribed pelvis/torso
height, tilt, and whole-body velocity bounds. Falls remain recoverable within
the same episode.

\paragraph{B-double docking.}
The agent reverses a tractor with two trailers into a docking bay using three
fixed vehicle cameras and the declared instruments, without global pose or
direct articulation-angle measurements. Five retained checkpoints measure
partial and complete rear-trailer entry, rear-hitch position and heading,
both trailers inside the lane, and a simultaneous docking-and-stillness hold.
Full success requires correct docking and all three bodies stationary for one
second. Contact or rollover does not erase earned checkpoints, although its
physical consequences can prevent completion.

\paragraph{Dual-robot equipment recovery.}
Two mobile manipulators use head/wrist RGB, encoders, and local contact sensors
to move three devices into their matching marked docks. Devices remain on the
floor and may be pushed, pulled, or grasped; no particular division of labor
or order is required. Three current checkpoints test whether each complete
device base lies strictly inside its dock's inner boundary. Credit is lost if
a device leaves. Success requires all three placements, release from robot
contact, and two seconds of simultaneous device stability. Centering and a
particular device heading are not required.

\paragraph{Table tennis through three holes.}
With the legs fixed, the humanoid uses its upper body and paddle to send a ball
through three wall holes in a prescribed order. Head and wrist RGB and joint/
actuator readings provide observations. Each retained checkpoint requires the
whole ball to pass from front to back through the wall thickness. The method
of passage is unrestricted: there is no separate reward for grasping or
striking. Refreshing the ball enables the next attempt without resetting the
robot or clock; a successful refresh counts as an action. Three completed
holes establish success.

\subsubsection{Control Development (Dev)}
During development, the agent can reset the same deterministic scene and test a different set of actions. Some tasks also let it rewind. For evaluation, it submits one fixed action sequence. The evaluator replays that sequence from the prescribed initial state, so the actions cannot change in response to new observations and there is no reset or rewind. Development trials use session time, but only actions in the final replay count toward $N$. Reaching the goal does not stop the replay. If the task requires a final hold, the agent must include it in the sequence.

\noindent\textbf{Tools.} The SDK adds reset and action-history export, with rewind where
the task permits it. Agents can export a tested sequence as the submission.
The supplied package checker validates the package format; successful
development execution must still be reproduced by the final replay.

\paragraph{Cable assembly.}
Using table/wrist RGB, joint readings, wrist wrenches, and local pad loads,
the agent develops a dual-arm sequence that places a cable inside two
designated slots, seats its keyed plug, and mechanically locks the collar.
The two slots may be visited in either order. At the end of the replay, the cable must still run through both slots, the plug must be seated, and the collar must be locked. These four conditions define success. The robot can keep holding the cable and can stop as soon as it has assembled the parts.

\paragraph{Box placement on a shelf.}
A humanoid uses head/wrist RGB, joint and inertial readings, and local contact
instruments to lift a four-kilogram box, place it on an upper shelf, withdraw
both hands, and stabilize itself and the box. Partial credit records three stages as they occur. The robot must lift the box high enough, place its weight on the shelf, and move its hands and wrists clear. Full success also requires stability at the end. Shelf support must carry at least 80\% of the box weight;
continued hand support is insufficient. The final checks also constrain robot
posture, foot support, and box motion. A box that briefly rests on the shelf can therefore earn partial credit even if it moves again before the robot stops.

\paragraph{Aircraft landing.}
Using aircraft observations and flight instruments, the agent develops a
six-control sequence for an unpowered approach over fixed terrain in constant
crosswind. It must touch down northbound in the marked zone and bring the aircraft to a stop under the task's landing rules. The first two checkpoints record where a wheel first touches down and whether the touchdown meets the quality criteria. The third checks the aircraft at the end of the rollout. Because the first two checkpoints retain credit, a sequence can earn points for touchdown even if it fails to stop. To succeed, the submitted sequence must cover the approach, touchdown, and deceleration.

\paragraph{Beam installation.}
A fixed-base crane must place a beam's red and blue ends on their matching
supports, establish independent support, detach the hook, and withdraw it.
Two RGB cameras and crane instruments are available; direct beam/hook pose and
contact identities are not. Four current checkpoints measure the two end
supports, combined independent support, and a disengaged, clear hook. For the final two seconds, the beam must stay aligned and still on its supports with the hook clear. The crane may place either end first, and the task requires no welding or bolting.

\paragraph{Door traversal.}
A dual-arm mobile robot uses RGB and proprioception to pass two doors in order.
The second door can unlock only after the first closes. At completion, the
entire chassis must lie inside the goal, both doors must be closed and latched,
the arms must return to their travel posture, and the robot must remain stopped
for one second. The evaluator remembers which doorways the robot has passed, but it also checks these conditions when the robot stops. Ordinary physical contact carries no penalty on its own.

\subsubsection{Policy-based Control (Policy)}
The agent develops one observation-dependent control program using three
public development cases and submits the frozen program. Evaluation runs it
on three hidden cases with the declared kinds of scene variation, using a
fresh process and workspace for each. The evaluator checks the final outcome of each case before awarding success and efficiency credit under Eq.~\ref{eq:appendix_control_score}. It then averages the three case scores, keeping the action counts separate. The program must operate without coding-agent
intervention, external model calls, resets, or rewinds. The program decides when to stop, even if it has already reached the goal.

\noindent\textbf{Tools.} The supplied policy runner starts, monitors, and stops
the agent's policy in a separate process using the evaluation interface.
It can reset to a selected development case before running the program.
This lets agents test autonomous execution on the three available cases
without intervening in the policy. A package checker validates the submitted
program's format; development runs do not return final numerical scores.

\paragraph{Dexterous object reorientation.}
An Allegro robot hand, with four fingers, must turn a marked cuboid so its blue face points upward and
its white arrow points north, then maintain stability for two seconds.
Three RGB views, joint positions/velocities and actuator readings, and local
normal-force channels are available. Cases vary the initial upward face and
yaw. Three current subgoals measure flipping, turning, and final stability;
orientation must remain correct at stopping time. Palm contact is permitted,
but object pose, velocity, and angular-error ground truth are not supplied.

\paragraph{Humanoid load passage.}
A humanoid carries an initially held two-kilogram box through a doorway and an
L-shaped corridor. The policy commands body velocity through fixed walking
firmware and controls the remaining upper-body joints. Four RGB views and
own-body instruments are available. Cases vary doorway width, distance to the
turn, turn direction, and corridor length. Door and corner progress are
retained; final arrival requires the whole robot and box inside the goal with
the grasp maintained. No final heading or dwell is required. Dropping the
load, falling, or violating the passage rules terminates execution.

\paragraph{Spacecraft docking.}
A spacecraft must approach the selected port on a rotating station, align,
achieve physical capture, and retain a stable lock for the final two seconds.
The policy uses two RGB cameras, range measurements, and onboard attitude,
motion, and mechanism instruments, without relative-pose or relative-velocity
ground truth. Cases vary the port, initial relative position, heading and
velocity, and station rotation rate. Three checkpoints measure alignment,
capture, and stable locking in the final state. An earlier close approach or
temporary capture does not substitute for the retained docked configuration.

\paragraph{Slung-load delivery.}
A rotorcraft carries a suspended load through three gates in order, places it
fully on a target platform, releases it after support, and climbs clear.
The policy sees forward and downward camera views and reads motion, tension, motor, and latch instruments. It must use these observations to act without direct measurements of cargo pose or wind. Cases vary mass, cable length, wind,
layout, and starting pose. Gate checks cover the aircraft, load, and straight
cable envelope and retain passage credit. Placement and finish conditions can
be lost; full success requires the released load and clear aircraft to remain
stable for the final two seconds.

\paragraph{Tracked-robot traversal.}
A tracked robot must negotiate stairs and a crest, a confined right-angle
turn, and a gap between equal-height banks, then bring its whole body into the
goal and stop for one second. Front/rear RGB, inertial readings, and encoders
are available, without a map or global pose. Cases vary obstacle order,
geometry, and turn direction. Once a terrain checkpoint has been validated for one second, the robot keeps that credit even if it later rolls over or falls into the gap and ends the case. Goal entry and stopping, however, are checked in the final state.

\subsection{Diagnosis}
\label{sec:appendix_diagnosis_metrics}

Diagnosis starts with an executable simulator and observations from a world
whose physical parameters have changed. In Passive and Active, the agent must
discover what changed and repair the simulator, without knowing which or how
many parameters are affected. Calibration names three parameters and asks for
a reusable program that estimates their current values.

\paragraph{Provided tools.}
All Diagnosis tasks supply the original simulator's source and assets,
interface documentation, and examples for constructing, stepping, and
rendering a local world. The environment includes Python 3.12.14, Blender
4.5.3 LTS, a C++ compiler, and task-specific numerical dependencies.
Agents may copy and edit the original simulator to test hypotheses locally.
Submission checks validate package structure and, where applicable, Python
syntax; they do not score agreement with the changed target. Access to that
target differs by family, as described below.

\paragraph{Response metrics for Passive and Active.}
The evaluator runs the submitted simulator on unseen action sequences, starting each sequence from its prescribed initialization. For sequence $j$, $e_j$ is mean Euclidean
position error across the scored marker points and frames. Where specified,
the task caps each point/frame distance before averaging. Markers distributed
on a body make orientation errors affect the same position measurement. With
$J$ prescribed sequences, the task score is
\begin{equation}
S_{\mathrm{response}}=\frac{100}{J}\sum_{j=1}^{J}
\frac{1}{1+e_j/s_j}.
\label{eq:appendix_diagnosis_response}
\end{equation}
We set $s_j$ from the original simulator's error on that sequence, with a floor for numerical resolution. This accounts for how far the original response was from the target before any repair. A repaired simulator earns full credit for an exact match, half credit when its error equals $s_j$, and one third when its error reaches $2s_j$. Every submission faces the same scale on a given sequence.
All prescribed sequences remain in the denominator. A failed build, invalid
execution, divergence, malformed or nonfinite output, or timeout gives zero
credit to the affected sequences; a reference-generation failure is an
infrastructure error. The score measures how closely the repaired simulator reproduces the motion. Several parameter settings may reproduce it equally well. Completing a manipulation or using fewer development actions earns no separate credit.

\subsubsection{Passive Diagnosis (Passive)}
The agent receives original simulator source and assets, camera calibration,
recorded controls, and paired videos. Each pair shows the original and changed
worlds executing the same controls with matched timing and initialization
recipes. If the configuration differs between recorded experiments, the agent is told which configuration each one uses. The agent may inspect,
run, and modify local simulator copies but cannot interact with the changed
target. It submits an executable repaired simulator with the required
construction and stepping interface intact.

\noindent\textbf{Tools.} Local simulation and rendering examples let agents compare
candidate repairs with the recorded videos. They may reset or rewind these
local worlds, but no client connects to the changed target. The package and
syntax checker does not execute the repair, so agents must test it locally.

\paragraph{Workbench diagnosis.}
An arm and gripper operate a workbench with a drawer, lid, latches, tray, loose tools, and a staging block. Three paired recordings show the experiments from inspection and wrist cameras. Geometry, layout, cameras, controls, and
initialization are fixed while numeric physical quantities change. Evaluation
uses eleven unseen sequences with different arm/gripper and drive-cap
commands. Marker trajectories cover the articulated workbench parts, movable
contents, staging block, and gripper finger pads, measuring whether the repair
reproduces the coupled manipulation response.

\paragraph{Sweeping diagnosis.}
The supplied MuJoCo simulator contains a wheeled sweeper, an articulated compliant
brush, and ten rigid debris objects. Three paired experiments use different
known starting poses, with the same changed physical parameters throughout.
The agent receives left/right wheel and brush-speed controls with the videos.
Both worlds use the same initialization procedure, but changing the physics can change how the objects settle. Their first settled images can therefore differ. Twelve unseen
control sequences measure marker trajectories on the brush hub and all ten
debris objects, testing both brush motion and its effects on the debris.

\paragraph{Aircraft diagnosis.}
Three paired onboard-camera recordings show an aircraft driven by known rotor
commands in a supplied, frozen random-wind history. Both worlds share the
wind, reset conditions, control timing, geometry, and camera model; the
unknown changes concern the aircraft's numeric physical quantities.
Evaluation runs six unseen sequences with their prescribed starts, wind-time
origins, and control profiles. Rotor-hub and body-center marker trajectories
measure reproduced aircraft motion. Each comparison uses the same wind
history for the target and submitted simulator, so wind differences cannot
explain a response mismatch.

\paragraph{Forest-road diagnosis.}
The original simulator describes a road vehicle with suspension and pneumatic
tires on supplied forest-road terrain. Three paired experiments provide a
front view and two mirror views, camera calibration, and known driving inputs
and configurations. The agent repairs changed vehicle physics rather than
recovering a new road layout. Six unseen throttle, steering, and braking
sequences use the same construction and settling procedure for both worlds.
Errors are measured on chassis markers and wheel centers, capturing body
motion together with the suspension and wheel response.

\paragraph{Soft-gripper diagnosis.}
The original simulator contains a pneumatic soft gripper and grasped rigid
objects. Three paired ten-second experiments include known changes of object
configuration and payload, observed from fixed oblique and palm-mounted
cameras. The unknown changes are numeric physical quantities; geometry,
cameras, controls, and numerical settings remain fixed. Six unseen control
sequences evaluate marker positions on the deforming fingers and manipulated
object at the prescribed sampling times. A repair must therefore reproduce how the fingers deform as well as how the object moves.

\subsubsection{Active Diagnosis (Active)}
The agent receives the original simulator and can choose actions in a live
changed world through the declared visual interface. It can compare target
observations with resettable local experiments and edit its simulator to
explain the differences. Once the agent starts the target, each action changes the state from which the next action begins. The agent cannot reset or rewind it, inject a state, or inspect its parameters. Reconnecting resumes the same trajectory. The submitted artifact is the
repaired simulator, not the exploratory action sequence. Evaluation follows
Eq.~\ref{eq:appendix_diagnosis_response} on independently initialized, unseen
controls, without requiring the agent's exploratory manipulation to succeed.

\noindent\textbf{Tools.} A supplied client connects to the live changed world for
allowed observations, actions, and episode completion. The original simulator
remains available for separate, resettable local experiments. Ending the
target episode does not submit a repair; the edited simulator must be packaged
and checked separately.

\paragraph{Rod inspection.}
A Franka Panda robot arm manipulates a rod initially resting on two fixed cradles. The
agent receives the MuJoCo scene, simulation code, assets, actuator laws,
camera calibration, and initialization recipe. It selects joint/gripper actions while watching the
changed target. Robot controls, cradles, and numerical integration remain
fixed. The submitted simulator is evaluated on nine unseen action sequences.
Marker trajectories measure both the rod and the hand, requiring the repair
to reproduce their coupled response rather than only the rod's final pose.

\paragraph{Dual-arm insertion.}
Two Franka Panda arms manipulate a rectangular guide sleeve and a flat key-like
insert. The agent uses the target's visual observations to design coupled
arm/gripper experiments; the original MuJoCo simulator supplies the mechanics and
control interface. Changed physical quantities are unknown, while the robots,
controls, initial state, and numerical settings remain fixed. The evaluator tracks markers on both the key and the guide in eight unseen sequences. An agent can therefore score well without completing an insertion during development if its repaired simulator reproduces both objects' motions under the new controls.

\paragraph{Bottle-and-cap diagnosis.}
Two arms with dexterous hands hold a thin-walled bottle and its threaded cap.
The original MuJoCo package includes the geometry, shell representation, and native
contact force law. The agent can vary joint targets and inspect target-camera
images to diagnose unknown numeric changes, then submit edited simulator
source while preserving its callable interface. Six unseen control sequences
measure markers on the bottle, cap, and bottle-wall segments. Evaluation
therefore includes wall deformation and cap--bottle interaction, not merely
cap removal or final rigid-body poses.
\textbf{Tools.} A build helper compiles the editable C++ contact-force law
with the supplied compiler, both locally and before evaluation.

\paragraph{Powered-boat diagnosis.}
A six-degree-of-freedom powered boat with propeller and rudder is observed
through a forward onboard camera. The agent chooses controls in its one
continuous target trajectory and compares the resulting visual motion with
the supplied executable boat model. The model structure, integrator, and
controls are shared; unknown numeric physical quantities differ. Six unseen
action sequences start from the simulator's prescribed initial state and
compare fixed hull-marker trajectories. During evaluation, the repaired package runs without rendering, and the hull markers measure the motion it predicts.
\textbf{Tools.} The editable Python boat model provides the local numerical
simulator. Its evaluation runtime uses only the Python standard library and
NumPy; rendering is available during development.

\paragraph{Rigid-object diagnosis.}
A Franka Research~3 (FR3) robot arm with a parallel gripper interacts with an aluminum-shell box on a
table, observed by top and oblique cameras. The original MuJoCo simulator exposes
the robot and contact model for local experiments; the changed target exposes
only the permitted observations and controls. Robot, camera, layout,
initialization, and numerical settings remain fixed. Twelve unseen
joint/gripper sequences compare marker trajectories on the specimen. The agent submits its repaired simulator, so the marker comparison tests whether its changes reproduce the box's motion. The agent need not name the altered parameters or achieve a particular manipulation outcome.

\subsubsection{Automated Parameter Calibration (Calibration)}
The agent receives the original simulator source and, for each of three
parameters, its identity, units, valid domain, and precision scale.
It develops a reusable estimator using local simulations and rehearsal
targets with chosen feasible parameters. After submission, the same frozen
program interacts autonomously with five hidden instances, each with all
three parameters changed. We draw each hidden value independently and uniformly
over the parameter's public valid domain, on a logarithmic scale for the
parameters scored in logarithmic units, and redraw values that lie too close to
the original or are physically infeasible. Each instance starts a fresh isolated process and
target trajectory, with no shared writable state, reset, or rewind. The estimator must infer the three current parameter values from RGB images. It has no access to the target's internal physical state and must return absolute values.

\noindent\textbf{Tools.} An estimator skeleton defines the entry point and return
format, and a schema checker validates the returned parameter fields.
A rehearsal tool runs the estimator with the original or
agent-chosen parameters through the same case interface used in evaluation.
These rehearsals test the agent's estimation program without exposing hidden
instances or returning accuracy scores. The skeleton supplies the interface,
not an estimation algorithm.

\paragraph{Metrics.}
We measure each estimation error relative to the change from the original simulator.
For parameter $j$ in instance $k$, let $x^0_j$ be its original value,
$x_{kj}$ its target value, and $\hat{x}_{kj}$ the estimate. We use
$g_j(x)=x$ for humanoid knee friction and ball--tray restitution, and
$g_j(x)=\ln x$ for the other thirteen parameters. The normalized error
$e_{kj}$ and instance accuracy $A_k$ are
\[
\begin{aligned}
e_{kj} &=
\frac{|g_j(\hat{x}_{kj})-g_j(x_{kj})|}
     {\max\bigl(|g_j(x_{kj})-g_j(x^0_j)|,\epsilon_j\bigr)},\\
A_k &= \frac{1}{3}\sum_{j=1}^{3}\frac{1}{1+e_{kj}/0.05}.
\end{aligned}
\]
The task specifies the precision floor $\epsilon_j$ in the same units as
$g_j$. Every evaluated change exceeds this floor, so the denominator is
the size of the actual change. The three parameters carry equal weight.
For example, suppose humanoid knee friction changes from $0.30$ to
$0.70\,\mathrm{N\,m}$ and the estimator returns $0.68\,\mathrm{N\,m}$.
The normalized error is $0.02/0.40=0.05$, which earns half credit.
If the other two estimates are exact, $A_k=(0.5+1+1)/3=5/6$.

The task score combines accuracy with interaction efficiency $E_k$ and
averages over the five instances.
\begin{equation}
\begin{aligned}
E_k&=\min\!\left(1,\frac{R_{\mathrm{id}}}{\max(N_k,1)}\right),\\
S_{\mathrm{Calibration}}&=\frac{100}{5}\sum_{k=1}^{5}
A_k(0.6+0.4E_k).
\end{aligned}
\label{eq:appendix_calibration_score}
\end{equation}
The target records the interaction cost $N_k$ as the number of executed actions plus resets. Evaluation disables resets, so here $N_k$ is simply the action count.
Batches count individual actions, whereas observation requests, local
computation, and development rehearsals do not add target actions. The fixed
reference $R_{\mathrm{id}}$ sets the action count for full efficiency credit. We give 60\% of the accuracy credit regardless of cost and use the other 40\% to reward economical experiments. For example, with accuracy $A_k=0.8$, an estimator earns 80 points on that instance at the reference action count and 64 if it uses twice as many actions. Because both terms scale with accuracy, a shorter experiment helps only to the extent that its observations support good estimates.
Program failure, timeout, or invalid output gives zero for that instance in
the fixed five-instance denominator. Unknown or duplicate fields, incorrect
shapes, nonfinite values, and domain violations are invalid outputs.

\paragraph{Balance-robot calibration.}
A two-wheel self-balancing robot runs fixed balance firmware. The estimator
commands the robot and observes one onboard RGB camera to recover chassis
center-of-mass height in meters, pitch moment of inertia in
$\mathrm{kg\,m^2}$, and dimensionless drive-torque gain. The original firmware,
ideal actuation, and sensor models are known; target gyroscope, encoder, and
controller states are unavailable. Accuracy measures these three returned
physical values, with target actions accounting for the efficiency term.

\paragraph{Humanoid-drive calibration.}
A Unitree G1 humanoid robot with fixed walking control exposes one onboard RGB camera.
The estimator must recover bilateral knee dry friction in $\mathrm{N\,m}$,
ankle transmission stiffness in $\mathrm{N\,m/rad}$, and hip-drive response
time constant in seconds. Other model quantities are supplied and fixed.
The program chooses motion commands that make the altered drive response easier to observe, then returns its three estimates. Walking is useful here as an experiment. The score depends on the estimates and the number of actions taken.

\paragraph{Quadruped-foot calibration.}
A quadruped robot based on the Unitree Go2 has passive spring--damper foot modules and fixed gait
firmware, with a forward RGB camera as target evidence. The estimator must recover front-left stiffness in $\mathrm{N/m}$, the front-right friction coefficient, and rear-right damping in $\mathrm{N\,s/m}$. The remaining nine foot properties stay fixed. The program chooses its own locomotion experiments. Because the task identifies the three affected feet and properties, the challenge is to recover their values from the camera images.
\textbf{Tools.} An additional archive syntax checker compiles Python files
in the estimator package without running them.

\paragraph{Flexible-panel calibration.}
Two arms manipulate an elastic panel on support bars, viewed by two RGB
cameras. The estimator recovers panel bending rigidity in $\mathrm{N\,m}$,
material damping time in seconds, and dimensionless gripper-pad sliding
friction. Geometry, density, Poisson ratio, support friction, and actuator
models are known. The supplied model represents small-strain shell bending
without self-collision. The program may use lifting, bending, or contact
experiments, but evaluation measures its returned parameters and action cost,
not a particular panel configuration.

\paragraph{Tray-and-ball calibration.}
An FR3 arm holds a rimmed tray containing a ball, observed by two fixed RGB
cameras. The estimator returns the dimensionless sliding-friction,
rolling-resistance, and restitution parameters of ball--tray contact.
Their meanings follow the supplied contact law: rolling resistance bounds
the resisting moment relative to ball radius and normal force; restitution
is defined by the normal-speed ratio in a reference collision, with the
public mapping governing other speeds. Calibration must therefore identify
the simulator's declared parameters rather than substitute a different
idealized contact model.
\textbf{Tools.} An additional archive syntax checker compiles Python files
in the estimator package without running them.

\section{Execution Protocol}
\label{sec:appendix_protocol}

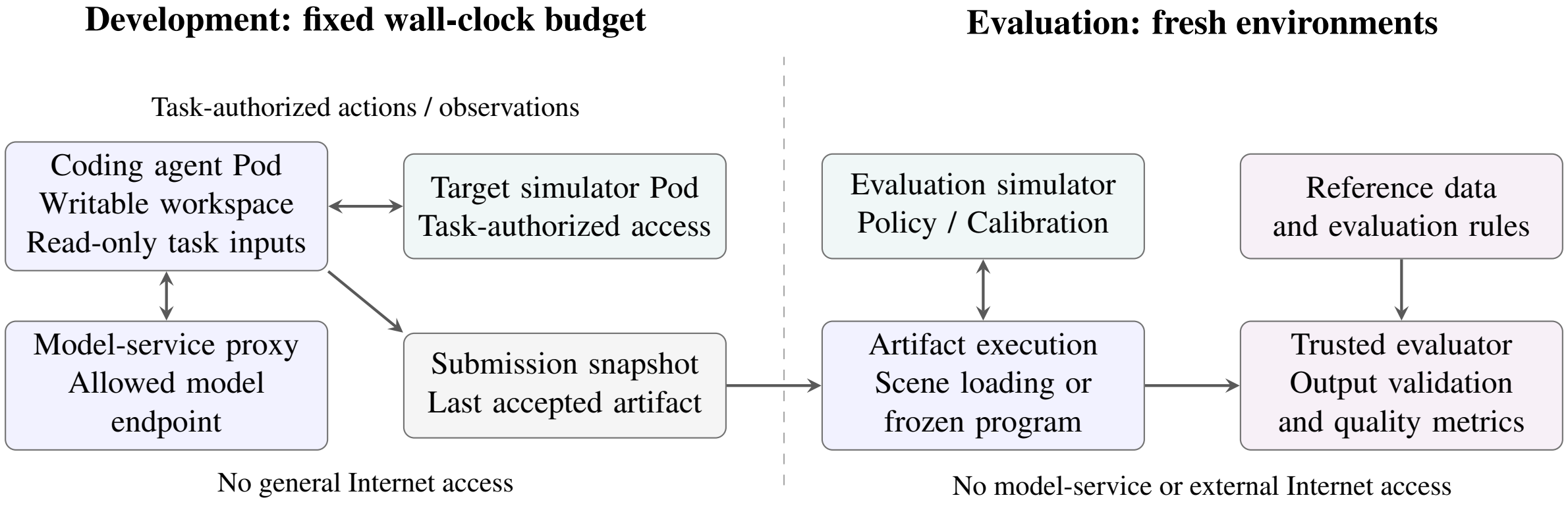
\begin{figure*}[t]
\centering
\begin{tikzpicture}[x=1cm,y=1cm,>=stealth,
 box/.style={draw=black!55,rounded corners=3pt,align=center,font=\small,minimum height=1.05cm,text width=3.0cm},
 note/.style={font=\footnotesize,align=center},
 flow/.style={->,thick,draw=black!65}]
\node[font=\bfseries] at (3.6,3.65) {Development: fixed wall-clock budget};
\node[font=\bfseries] at (12.0,3.65) {Evaluation: fresh environments};
\draw[dashed,black!35] (7.8,-1.0)--(7.8,3.3);
\node[box,fill=blue!5] (agent) at (1.6,1.8) {Coding agent Pod\\Writable workspace\\Read-only task inputs};
\node[box,fill=blue!5] (model) at (1.6,0) {Model-service proxy\\Allowed model endpoint};
\node[box,fill=teal!6] (target) at (5.6,1.8) {Target simulator Pod\\Task-authorized access};
\node[box,fill=black!4] (freeze) at (5.6,0) {Submission snapshot\\Last accepted artifact};
\node[box,fill=blue!5] (program) at (9.8,0) {Artifact execution\\Scene loading or\\frozen program};
\node[box,fill=teal!6] (evaltarget) at (9.8,1.8) {Evaluation simulator\\Policy / Calibration};
\node[box,fill=violet!6] (scoring) at (14.0,0) {Trusted evaluator\\Output validation\\and quality metrics};
\node[box,fill=violet!6] (refs) at (14.0,1.8) {Reference data\\and evaluation rules};
\draw[flow,<->] (agent)--(target);
\node[note] at (3.6,2.8) {Task-authorized actions / observations};
\draw[flow,<->] (agent)--(model);
\draw[flow] (agent.south east)--(freeze.north west);
\draw[flow] (freeze)--(program);
\draw[flow,<->] (program)--(evaltarget);
\draw[flow] (program)--(scoring);
\draw[flow] (refs)--(scoring);
\node[note] at (3.6,-1.0) {No general Internet access};
\node[note] at (12.0,-1.0) {No model-service or external Internet access};
\end{tikzpicture}
\caption{\textbf{Development and evaluation infrastructure.} The blocks show where development and evaluation take place. Each family sets its own rules for access to the target. When a task requires a submission, the evaluator tests a frozen copy in task-specific Pods or trusted host processes. In Policy and Calibration, the submitted program interacts with a separate simulator. Online is scored directly from the live episode. Only the evaluator can access the private reference files.}
\label{fig:appendix_infrastructure}
\end{figure*}

\subsection{Development Environment}
Each development session runs in its own Kubernetes Pod with a writable workspace and no root privileges. Task materials and the preinstalled runtime are read-only. Each task specifies its CPU, memory, GPU, and storage allocation. Within those limits, agents can inspect observations, write and run code, render scenes, and use the supplied experiment tools. They can also edit local models where the task allows it.

A firewall allows connections only to the model-service proxy and authorized simulator endpoints. Agents cannot browse the Internet, download external files, or access package indexes. Live targets run in separate Pods and expose only the task's specified observations and actions. Their code, internal state, and private reference data remain inaccessible. In Diagnosis, agents can edit the original simulator and compare its behavior with observations from the changed target. The target's parameter values and implementation remain hidden.

Whether an experiment can be repeated depends on the task family (\Cref{tab:appendix_agent_access}). For example, an Active agent can reset its local copy of the original simulator to compare two hypotheses, but each action it sends to the changed world advances the same target trajectory. Dev allows resets of the target itself, so an agent can compare two action sequences from the same starting state.

\subsection{Submission Rules}
The development clock starts after environment preparation. Reasoning, tool calls, compilation, rendering, simulation, and submission all count toward the same deadline. Restarting the CLI or reconnecting to the simulator does not renew the budget. The controller reports the remaining time and stops the agent when it expires. An Online episode can also end earlier under its task-specific termination rules.

Artifact tasks allow repeated submissions before the deadline. Each submission undergoes the applicable packaging, syntax, or interface checks. When a submission passes, the harness saves a copy and the agent can keep working. Later edits and rejected submissions leave that copy intact. When the session ends, the evaluator uses the most recent accepted copy. If there is none, the harness attempts one automatic submission and applies the same checks.

A submission can pass these checks and still fail to run, produce inaccurate results, or fall short of the task goal. During development, agents receive public diagnostics and task feedback, while accuracy on hidden tests is available only to the evaluator. Online uses a different procedure because its score comes directly from the actions taken and the final state.

\subsection{Evaluation Procedure}
For tasks that require an artifact, evaluation starts in a fresh environment with the accepted submission and its permitted support files. Online Control is scored directly from the live simulator's record of the trajectory and terminal state.

Each stage of artifact evaluation has its own resource and execution limits. The submission has no access to other development files, processes from the development session, or private scoring data. For Reconstruction, the evaluator loads and renders the submitted scene directly. For Simulation and repaired simulators in Diagnosis, it runs the submission on the specified inputs and checks the outputs before comparing them with the reference measurements.

In Dev, the evaluator replays the submitted action sequence in a fresh simulator. In Policy and Calibration, the submitted program and the simulator run in separate Pods for each final case. They exchange only the observations and actions allowed by the task, with no coding-agent intervention, model-service access, or Internet access. The evaluator then scores the resulting trajectory or parameter estimates using the rules in Section~\ref{sec:appendix_tasks}.

Before accepting a score, the controller checks that the report belongs to the correct run, has the required format, and contains finite measurements. It records invalid submissions, task failures, and infrastructure failures separately. A task failure earns zero or partial credit under the task's metric. An infrastructure fault yields no quality measurement. To make results traceable, each record identifies the versions used for instructions, submission, execution, and scoring.

\section{Experimental Setup}
\label{sec:appendix_reproducibility}

\begin{figure*}[t]
\centering
\includegraphics[width=\textwidth]{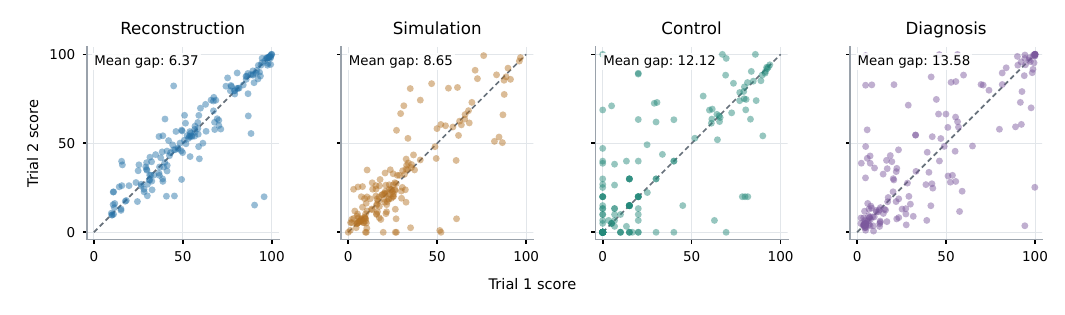}
\caption{\textbf{Consistency between the two independent trials.} Each point shows one agent's two scores on one task. Each panel contains 165 pairs (eleven agents on fifteen tasks). Points on the dashed diagonal have equal scores, and darker regions show where points overlap. The mean gap is the average absolute difference in points between the two independent trials.}
\label{fig:appendix_trial_consistency}
\end{figure*}

\subsection{Agent Configuration}
The evaluation compares eleven model--harness systems. GPT 6.1 Sol, GPT 6 Astra, and GPT 5.6 Sol use Codex 0.167.1. Gemini 4 Argon and Gemini 3.8 Flash use Gemini CLI 0.68.0. Claude Opus 5.5, Claude Fable 5.2, Claude Fable 5.1, DeepSeek V4.1 Flash 1017, Kimi K3.1 Pro, and GLM 5.3 Flash use Claude Code 2.1.322. Each record identifies the model, CLI version, and requested reasoning setting. For every trial, we requested \texttt{high} through the harness's effort or thinking setting. Providers implement this setting separately, so the same label does not guarantee the same reasoning budget across models.

Agents use their harness's coding tools alongside the supplied preview, validation, and simulator interfaces. Every harness passes image files to its model, so all eleven systems can inspect the supplied images and their own renders. Runtime dependencies are installed before development. Each task profile specifies CPU, host memory, GPU, storage, and stage limits separately for the agent, simulator, and evaluation. Tasks that use a GPU run on H100 devices. The runtime specifications also list the Blender and numerical library versions where applicable. To reproduce a run, use the configuration for that task and stage. %

\subsection{Evaluation Runs}
We evaluated each of the eleven agents twice on each of the sixty tasks, once per trial. Each trial comprised 660 runs, for 1,320 official runs in total. At 3,600 seconds per run, the total development budget was 1,320 agent-hours. Sessions could finish early, and their actual durations were recorded separately. Queueing, environment preparation, and evaluation fell outside this budget. The first-trial runs started on November 12--15, 2026, and the second-trial runs on November 14--15.

For tasks that require an artifact, we scored the last accepted submission in each trial. For Online Control, we scored the live trajectory and terminal state. For each agent, we averaged its two scores on each task, then weighted tasks equally within each family or category.

\begin{table}[t]
\centering
\caption{\textbf{Session length and how sessions ended.} Each agent has 120 sessions. Time is the mean session length in minutes. Agent stopped counts sessions that the agent ended itself; Episode ended counts Online sessions that ended with the live episode; Other counts abnormal endings.}
\label{tab:appendix_session_endings}
\footnotesize
\setlength{\tabcolsep}{3pt}
\begin{tabular*}{\columnwidth}{@{\extracolsep{\fill}}lrrrrr@{}}
\toprule
Agent & Time & \shortstack[r]{Agent\\stopped} & \shortstack[r]{Episode\\ended} & Deadline & Other \\
\midrule
GPT 6.1 Sol & 58.5 & 99 & 6 & 14 & 1 \\
GPT 6 Astra & 57.0 & 97 & 10 & 13 & 0 \\
GPT 5.6 Sol & 52.3 & 110 & 7 & 3 & 0 \\
Claude Opus 5.5 & 41.5 & 110 & 9 & 0 & 1 \\
Claude Fable 5.2 & 49.3 & 111 & 9 & 0 & 0 \\
Claude Fable 5.1 & 36.5 & 113 & 6 & 0 & 1 \\
Gemini 4 Argon & 58.7 & 40 & 0 & 77 & 3 \\
Gemini 3.8 Flash & 40.6 & 110 & 7 & 3 & 0 \\
DeepSeek V4.1 Flash 1017 & 39.7 & 111 & 8 & 1 & 0 \\
Kimi K3.1 Pro & 51.4 & 103 & 8 & 8 & 1 \\
GLM 5.3 Flash & 51.6 & 104 & 4 & 11 & 1 \\
\midrule
All agents & 48.8 & 1{,}108 & 74 & 130 & 8 \\
\bottomrule
\end{tabular*}
\end{table}

\Cref{tab:appendix_session_endings} shows how long the sessions lasted and how they ended. The agents stopped 1,108 of the 1,320 sessions themselves, and another 74 Online sessions ended with their live episode. Only 130 sessions reached the deadline, 77 of them for Gemini 4 Argon. Mean session length ranges from 36.5 minutes for Claude Fable 5.1 to 58.7 minutes for Gemini 4 Argon. Of the eight sessions that ended abnormally, seven exceeded the Pod's memory limit and one hit a harness timeout. We scored them using the same rule as the other runs, taking the last accepted submission or, in Online, the live episode.

Agents started development afresh in the second trial, using the same physical scenes as in the first. Each case used the initialization and controls for its recorded version, including a case-specific seed where applicable.

\subsection{Resource Usage}
We add prompt and completion tokens as reported by each harness, which follows its provider's conventions for reasoning and output tokens. Prompt totals already include cached inputs, so we count them only once. We average token use and model cost in the same way as scores, first across the two trials and then equally across tasks. Costs are in USD per official run and exclude infrastructure.

\subsection{Result Records}
Each result records the task, model, harness version, budget, status, source revision, and evaluation location. Submission histories identify the accepted artifact, while evaluation reports retain raw measurements and component scores where available. Instructions and trajectories show what the agent could observe and what it did. Audit exports keep the two trial scores separate before averaging.

We applied the task-specific rules in Section~\ref{sec:appendix_tasks} consistently across all 1,320 runs. Re-evaluating a submission would also require its original artifact and private references. The accompanying website provides task descriptions, public input examples, and score rankings.

If the paper is accepted, we will release the complete benchmark: the sixty task packages, the evaluation code and reference data, and the execution harness.

\subsection{Score Uncertainty}
\label{sec:appendix_score_uncertainty}

\begin{table*}[t]
\centering
\caption{\textbf{Category means with standard errors and rank intervals.} Means average the two trials of each task and weight tasks equally, as in Table~1 of the main paper; All tasks covers the sixty tasks. Standard errors measure variation between the two trials, with the tasks held fixed. Rank shows the central 95\% interval across resamples. We show a single rank when both ends of the interval agree.}
\label{tab:appendix_score_uncertainty}
\footnotesize
\setlength{\tabcolsep}{3.2pt}
\begin{tabular*}{\textwidth}{@{\extracolsep{\fill}}l*{5}{rc}@{}}
\toprule
Agent & \multicolumn{2}{c}{Reconstruction} & \multicolumn{2}{c}{Simulation} & \multicolumn{2}{c}{Control} & \multicolumn{2}{c}{Diagnosis} & \multicolumn{2}{c}{All tasks} \\
\cmidrule(lr){2-3}\cmidrule(lr){4-5}\cmidrule(lr){6-7}\cmidrule(lr){8-9}\cmidrule(lr){10-11}
 & Mean {\scriptsize$\pm$ SE} & Rank & Mean {\scriptsize$\pm$ SE} & Rank & Mean {\scriptsize$\pm$ SE} & Rank & Mean {\scriptsize$\pm$ SE} & Rank & Mean {\scriptsize$\pm$ SE} & Rank \\
\midrule
GPT 6.1 Sol & 74.63 {\scriptsize$\pm$ 0.68} & 2 & 53.23 {\scriptsize$\pm$ 1.69} & 1--2 & 56.63 {\scriptsize$\pm$ 2.50} & 3 & 71.55 {\scriptsize$\pm$ 1.98} & 1--2 & 64.01 {\scriptsize$\pm$ 0.92} & 2 \\
GPT 6 Astra & 76.36 {\scriptsize$\pm$ 0.34} & 1 & 57.52 {\scriptsize$\pm$ 1.77} & 1--2 & 65.90 {\scriptsize$\pm$ 2.75} & 1--2 & 72.05 {\scriptsize$\pm$ 3.28} & 1--2 & 67.96 {\scriptsize$\pm$ 1.16} & 1 \\
GPT 5.6 Sol & 53.42 {\scriptsize$\pm$ 0.90} & 5--8 & 22.56 {\scriptsize$\pm$ 1.17} & 5--9 & 15.95 {\scriptsize$\pm$ 4.09} & 6--9 & 37.86 {\scriptsize$\pm$ 3.72} & 4--6 & 32.45 {\scriptsize$\pm$ 1.43} & 6--8 \\
Claude Opus 5.5 & 56.20 {\scriptsize$\pm$ 1.16} & 4--6 & 28.34 {\scriptsize$\pm$ 1.30} & 4 & 29.50 {\scriptsize$\pm$ 3.46} & 4--6 & 32.99 {\scriptsize$\pm$ 1.91} & 5--7 & 36.76 {\scriptsize$\pm$ 1.08} & 4--5 \\
Claude Fable 5.2 & 68.52 {\scriptsize$\pm$ 0.83} & 3 & 44.49 {\scriptsize$\pm$ 1.57} & 3 & 65.50 {\scriptsize$\pm$ 2.51} & 1--2 & 54.79 {\scriptsize$\pm$ 3.88} & 3--4 & 58.32 {\scriptsize$\pm$ 1.24} & 3 \\
Claude Fable 5.1 & 51.43 {\scriptsize$\pm$ 1.19} & 6--8 & 23.60 {\scriptsize$\pm$ 1.85} & 5--9 & 19.74 {\scriptsize$\pm$ 4.06} & 5--8 & 28.43 {\scriptsize$\pm$ 1.98} & 6--8 & 30.80 {\scriptsize$\pm$ 1.26} & 6--8 \\
Gemini 4 Argon & 60.57 {\scriptsize$\pm$ 3.76} & 4--6 & 21.25 {\scriptsize$\pm$ 2.60} & 5--10 & 25.95 {\scriptsize$\pm$ 1.84} & 4--6 & 43.89 {\scriptsize$\pm$ 4.27} & 3--5 & 37.91 {\scriptsize$\pm$ 1.63} & 4--5 \\
Gemini 3.8 Flash & 43.76 {\scriptsize$\pm$ 0.71} & 9--10 & 19.80 {\scriptsize$\pm$ 1.76} & 6--10 & 8.65 {\scriptsize$\pm$ 2.95} & 8--10 & 20.87 {\scriptsize$\pm$ 2.75} & 9--11 & 23.27 {\scriptsize$\pm$ 1.11} & 9--10 \\
DeepSeek V4.1 Flash 1017 & 43.84 {\scriptsize$\pm$ 0.96} & 9--10 & 18.40 {\scriptsize$\pm$ 2.57} & 6--11 & 6.05 {\scriptsize$\pm$ 2.22} & 9--11 & 19.85 {\scriptsize$\pm$ 1.86} & 9--11 & 22.03 {\scriptsize$\pm$ 1.00} & 9--10 \\
Kimi K3.1 Pro & 51.53 {\scriptsize$\pm$ 2.13} & 5--8 & 22.36 {\scriptsize$\pm$ 1.67} & 5--9 & 15.71 {\scriptsize$\pm$ 2.53} & 6--9 & 28.88 {\scriptsize$\pm$ 2.34} & 6--8 & 29.62 {\scriptsize$\pm$ 1.10} & 6--8 \\
GLM 5.3 Flash & 39.16 {\scriptsize$\pm$ 0.73} & 11 & 14.99 {\scriptsize$\pm$ 1.40} & 10--11 & 2.89 {\scriptsize$\pm$ 0.56} & 10--11 & 17.81 {\scriptsize$\pm$ 2.49} & 9--11 & 18.71 {\scriptsize$\pm$ 0.75} & 11 \\
\bottomrule
\end{tabular*}
\end{table*}

\begin{table}[!t]
\centering
\caption{\textbf{Highest-scoring agent versus the runner-up.} Gap is the difference in mean score, with its standard error from trial variation. The $p$-value comes from a two-sided permutation test stratified by task and is not adjusted for multiple comparisons.}
\label{tab:appendix_leader_comparisons}
\footnotesize
\setlength{\tabcolsep}{2.5pt}
\begin{tabular*}{\columnwidth}{@{\extracolsep{\fill}}lllrr@{}}
\toprule
Tasks & Highest & Runner-up & Gap {\scriptsize$\pm$ SE} & $p$ \\
\midrule
Reconstruction & GPT 6 Astra & GPT 6.1 Sol & 1.73 {\scriptsize$\pm$ 0.76} & 0.038 \\
Simulation & GPT 6 Astra & GPT 6.1 Sol & 4.29 {\scriptsize$\pm$ 2.45} & 0.11 \\
Control & GPT 6 Astra & Claude Fable 5.2 & 0.40 {\scriptsize$\pm$ 3.72} & 0.93 \\
Diagnosis & GPT 6 Astra & GPT 6.1 Sol & 0.50 {\scriptsize$\pm$ 3.83} & 0.90 \\
All tasks & GPT 6 Astra & GPT 6.1 Sol & 3.95 {\scriptsize$\pm$ 1.48} & 0.014 \\
\midrule
\multicolumn{5}{@{}l}{\emph{Task families (five tasks each)}} \\
Static & GPT 6 Astra & GPT 6.1 Sol & 1.50 {\scriptsize$\pm$ 1.09} & 0.36 \\
Dynamic & GPT 6 Astra & GPT 6.1 Sol & 3.47 {\scriptsize$\pm$ 1.91} & 0.073 \\
Spec & GPT 6 Astra & GPT 6.1 Sol & 0.21 {\scriptsize$\pm$ 0.59} & 0.68 \\
Intrinsic & GPT 6 Astra & GPT 6.1 Sol & 7.38 {\scriptsize$\pm$ 3.85} & 0.060 \\
Interaction & GPT 6.1 Sol & GPT 6 Astra & 0.35 {\scriptsize$\pm$ 5.70} & 0.93 \\
Evolution & GPT 6 Astra & Claude Fable 5.2 & 3.66 {\scriptsize$\pm$ 2.77} & 0.17 \\
Online & Claude Fable 5.2 & GPT 6 Astra & 3.17 {\scriptsize$\pm$ 3.09} & 0.59 \\
Dev & Claude Fable 5.2 & GPT 6.1 Sol & 3.76 {\scriptsize$\pm$ 5.10} & 0.46 \\
Policy & GPT 6 Astra & Claude Fable 5.2 & 16.18 {\scriptsize$\pm$ 7.61} & 0.11 \\
Passive & GPT 6.1 Sol & GPT 6 Astra & 8.11 {\scriptsize$\pm$ 9.18} & 0.45 \\
Active & GPT 6 Astra & GPT 6.1 Sol & 6.36 {\scriptsize$\pm$ 6.17} & 0.28 \\
Calibration & GPT 6 Astra & GPT 6.1 Sol & 3.24 {\scriptsize$\pm$ 3.13} & 0.47 \\
\bottomrule
\end{tabular*}
\end{table}

Each agent--task pair has two independent trials. We use the difference between them to estimate how much the reported means could change if the trials were repeated. \Cref{tab:appendix_task_scores} lists both trial scores for every agent and task.

\paragraph{Trial variation.}
An agent's two scores on the same task can differ widely (\Cref{fig:appendix_trial_consistency}). The mean absolute gap is 6.37 points in Reconstruction, 8.65 in Simulation, 12.12 in Control, and 13.58 in Diagnosis. Across all 660 agent--task pairs, 113 (17.1\%) differ by at least 20 points. The share is 23.0\% in Control and 25.5\% in Diagnosis, compared with 6.1\% in Reconstruction and 13.9\% in Simulation.

\paragraph{Standard errors and rank intervals.}
We first ask how much the means and ranks might change if we repeated the trials on the same sixty tasks. Let $x_{t1}$ and $x_{t2}$ be an agent's two scores on task $t$. Their mean has estimated variance $(x_{t1}-x_{t2})^2/4$, so the mean over a set of tasks $\mathcal{T}$ has standard error
\begin{equation}
\mathrm{SE}=\frac{1}{|\mathcal{T}|}
\sqrt{\sum_{t\in\mathcal{T}}\left(\frac{x_{t1}-x_{t2}}{2}\right)^{2}}.
\label{eq:appendix_standard_error}
\end{equation}
\Cref{tab:appendix_score_uncertainty} reports these standard errors with the category means. To estimate how trial variation affects the rankings, we randomly shift each agent--task mean up or down by half its trial gap and rank the agents again. We repeat this 100,000 times and report the central 95\% of each agent's ranks. With only two trials, the variance estimate for any one task is noisy. The category and overall standard errors are more stable because they combine fifteen and sixty tasks, respectively.

\paragraph{Leading agents.}
GPT 6 Astra has the highest observed mean in all four categories and over all sixty tasks (\Cref{tab:appendix_leader_comparisons}). We compare the two agents with the highest observed means in each row. We randomly reassign each task's four runs between these two agents one million times. The two-sided $p$-value is the fraction of absolute gaps at least as large as the observed gap. These comparisons are exploratory because we select the pair from the scores and report unadjusted $p$-values. Astra leads GPT 6.1 Sol by 1.73 points in Reconstruction ($p=0.038$), by 4.29 in Simulation ($p=0.11$), and by 3.95 over all sixty tasks ($p=0.014$). In Control, its 0.40-point lead over Fable 5.2 is small relative to the 3.72-point standard error of the gap. The same holds in Diagnosis, where Astra leads GPT 6.1 Sol by 0.50 points with a standard error of 3.83. The two trials do not resolve the order of the top two agents in these categories.

Astra, GPT 6.1 Sol, and Fable 5.2 hold the first three ranks in Reconstruction, Simulation, and Control, and over all sixty tasks. Their rank intervals do not overlap those of the other eight agents (\Cref{tab:appendix_score_uncertainty}). In Diagnosis, Astra and GPT 6.1 Sol hold the first two ranks, while the intervals of Fable 5.2 (3--4) and Gemini 4 Argon (3--5) overlap. Lower ranks are less certain. In Simulation, for example, six agents with means between 18.40 and 23.60 have overlapping intervals that together cover ranks 5 to 11.

\begin{figure*}[t]
\centering
\includegraphics[width=\textwidth]{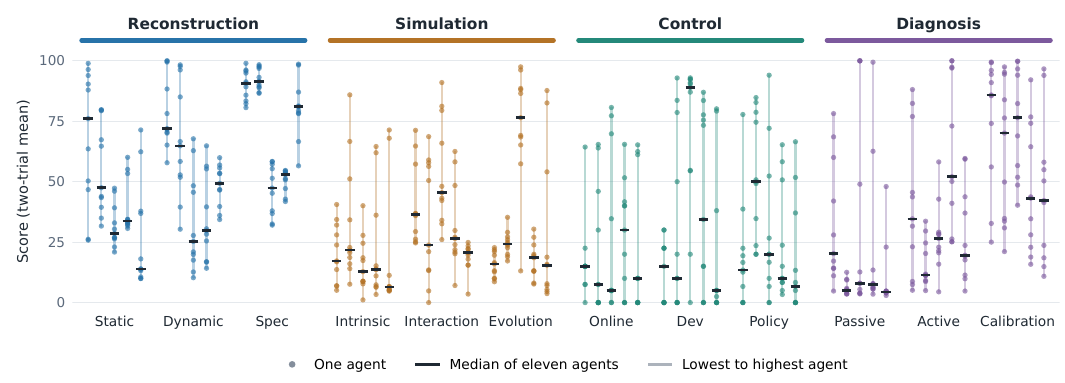}
\caption{\textbf{Score spread on each of the sixty tasks.} Each column shows one task, ordered within its family as in \Cref{tab:appendix_task_scores}. Each dot gives one agent's mean over two trials. The line spans the eleven agents' scores, and the black tick marks the median.}
\label{fig:appendix_task_difficulty}
\end{figure*}

GPT 6.1 Sol and Fable 5.2 exchange positions across categories. Sol leads by 6.11 points in Reconstruction, 8.74 in Simulation, and 16.77 in Diagnosis (unadjusted $p<0.001$, $p=0.012$, and $p=0.002$). In Control, Fable 5.2 scores higher by 8.87 points ($p=0.031$).

\paragraph{Task families.}
A family mean covers five tasks, so it is less certain than a category mean. In all twelve families, the comparison between the highest-scoring agent and the runner-up gives $p\geq0.05$ (\Cref{tab:appendix_leader_comparisons}). Even the two smallest values, 0.060 for Intrinsic and 0.073 for Dynamic, leave the order of the leading agents uncertain. Larger family-level gaps between other agents can still exceed trial variation, as in the example of \Cref{sec:analysis_family_strengths}.

\paragraph{Resampling tasks.}
To assess how the mix of tasks affects each gap, we keep the observed top pair fixed and resample tasks with replacement, using the same sampled tasks for both agents. The resulting 95\% intervals for Astra's lead are $[0.05,\,3.55]$ in Reconstruction, $[-0.87,\,10.18]$ in Simulation, $[-11.48,\,12.99]$ in Control, and $[-7.29,\,7.10]$ in Diagnosis. Across all sixty tasks, the interval is $[0.37,\,7.49]$. For these selected pairs, the intervals lie above zero in Reconstruction and across the full benchmark. They include both orderings in the other three categories.

\begin{table*}[p]
\begin{minipage}[t][0.995\textheight][t]{\textwidth}
\centering
\caption{\textbf{Scores of both trials for every agent and task.} Each agent has two columns, giving its first and second trial on a 0--100 scale, rounded to one decimal. Table~1 of the main paper averages the two. Tasks follow the order of \Cref{tab:task_families}. DeepSeek V4.1 Flash denotes DeepSeek V4.1 Flash 1017.}
\label{tab:appendix_task_scores}
\fontsize{6.8}{8.3}\selectfont
\setlength{\aboverulesep}{1.5pt}\setlength{\belowrulesep}{1.5pt}
\begin{tabular*}{\textwidth}{@{}l@{\hspace{5pt}}l@{\extracolsep{\fill}\hspace{4pt}}r@{\extracolsep{0pt}\hspace{2.4pt}}r@{\extracolsep{\fill}\hspace{4pt}}>{\columncolor[gray]{0.94}[2pt][2.4pt]}r@{\extracolsep{0pt}\hspace{2.4pt}}>{\columncolor[gray]{0.94}[0pt][2pt]}r@{\extracolsep{\fill}\hspace{4pt}}r@{\extracolsep{0pt}\hspace{2.4pt}}r@{\extracolsep{\fill}\hspace{4pt}}>{\columncolor[gray]{0.94}[2pt][2.4pt]}r@{\extracolsep{0pt}\hspace{2.4pt}}>{\columncolor[gray]{0.94}[0pt][2pt]}r@{\extracolsep{\fill}\hspace{4pt}}r@{\extracolsep{0pt}\hspace{2.4pt}}r@{\extracolsep{\fill}\hspace{4pt}}>{\columncolor[gray]{0.94}[2pt][2.4pt]}r@{\extracolsep{0pt}\hspace{2.4pt}}>{\columncolor[gray]{0.94}[0pt][2pt]}r@{\extracolsep{\fill}\hspace{4pt}}r@{\extracolsep{0pt}\hspace{2.4pt}}r@{\extracolsep{\fill}\hspace{4pt}}>{\columncolor[gray]{0.94}[2pt][2.4pt]}r@{\extracolsep{0pt}\hspace{2.4pt}}>{\columncolor[gray]{0.94}[0pt][2pt]}r@{\extracolsep{\fill}\hspace{4pt}}r@{\extracolsep{0pt}\hspace{2.4pt}}r@{\extracolsep{\fill}\hspace{4pt}}>{\columncolor[gray]{0.94}[2pt][2.4pt]}r@{\extracolsep{0pt}\hspace{2.4pt}}>{\columncolor[gray]{0.94}[0pt][2pt]}r@{\extracolsep{\fill}\hspace{4pt}}r@{\extracolsep{0pt}\hspace{2.4pt}}r@{}}
\toprule
 & & \multicolumn{2}{@{}c@{}}{\makebox[0pt]{GPT 6.1}} & \multicolumn{2}{@{}c@{}}{\makebox[0pt]{GPT 6}} & \multicolumn{2}{@{}c@{}}{\makebox[0pt]{GPT 5.6}} & \multicolumn{2}{@{}c@{}}{\makebox[0pt]{Claude}} & \multicolumn{2}{@{}c@{}}{\makebox[0pt]{Claude}} & \multicolumn{2}{@{}c@{}}{\makebox[0pt]{Claude}} & \multicolumn{2}{@{}c@{}}{\makebox[0pt]{Gemini 4}} & \multicolumn{2}{@{}c@{}}{\makebox[0pt]{Gemini 3.8}} & \multicolumn{2}{@{}c@{}}{\makebox[0pt]{DeepSeek}} & \multicolumn{2}{@{}c@{}}{\makebox[0pt]{Kimi}} & \multicolumn{2}{@{}c@{}}{\makebox[0pt]{GLM}} \\
Family & Task & \multicolumn{2}{@{}c@{}}{\makebox[0pt]{Sol}} & \multicolumn{2}{@{}c@{}}{\makebox[0pt]{Astra}} & \multicolumn{2}{@{}c@{}}{\makebox[0pt]{Sol}} & \multicolumn{2}{@{}c@{}}{\makebox[0pt]{Opus 5.5}} & \multicolumn{2}{@{}c@{}}{\makebox[0pt]{Fable 5.2}} & \multicolumn{2}{@{}c@{}}{\makebox[0pt]{Fable 5.1}} & \multicolumn{2}{@{}c@{}}{\makebox[0pt]{Argon}} & \multicolumn{2}{@{}c@{}}{\makebox[0pt]{Flash}} & \multicolumn{2}{@{}c@{}}{\makebox[0pt]{V4.1 Flash}} & \multicolumn{2}{@{}c@{}}{\makebox[0pt]{K3.1 Pro}} & \multicolumn{2}{@{}c@{}}{\makebox[0pt]{5.3 Flash}} \\
\midrule
\rowcolor[HTML]{EAF0F7}\multicolumn{24}{@{}l}{\strut\textbf{Reconstruction}} \\
Static & Tabletop scene & 97.8 & 94.9 & 98.9 & 98.9 & 59.3 & 41.3 & 86.6 & 89.3 & 91.2 & 89.5 & 86.8 & 65.4 & 93.9 & 93.9 & 28.2 & 24.2 & 44.3 & 49.1 & 44.9 & 82.3 & 23.7 & 28.0 \\
 & Complex single object & 77.4 & 82.0 & 79.1 & 79.6 & 43.1 & 44.7 & 62.8 & 71.9 & 71.4 & 58.0 & 49.2 & 45.8 & 77.0 & 82.5 & 41.2 & 37.6 & 25.3 & 37.9 & 41.1 & 45.7 & 36.6 & 33.3 \\
 & Indoor scene & 45.7 & 46.4 & 47.2 & 47.4 & 33.8 & 32.2 & 26.7 & 26.0 & 34.7 & 43.7 & 30.2 & 27.0 & 16.0 & 37.9 & 24.5 & 17.3 & 26.6 & 27.0 & 31.5 & 29.3 & 19.8 & 26.2 \\
 & Static people & 58.4 & 61.7 & 54.5 & 55.7 & 29.2 & 36.8 & 29.7 & 39.1 & 49.3 & 57.4 & 36.9 & 32.0 & 45.3 & 20.4 & 38.8 & 28.6 & 31.4 & 32.1 & 29.8 & 34.9 & 32.6 & 28.8 \\
 & Outdoor scene & 59.0 & 65.7 & 68.6 & 74.2 & 11.7 & 16.2 & 10.8 & 15.6 & 31.5 & 42.2 & 15.3 & 12.3 & 41.2 & 34.4 & 11.1 & 10.1 & 10.2 & 9.7 & 18.3 & 17.9 & 10.3 & 9.7 \\
\addlinespace[2.5pt]
Dynamic & Moving objects & 99.9 & 100.0 & 99.9 & 100.0 & 88.2 & 88.5 & 74.2 & 82.1 & 99.4 & 99.5 & 67.4 & 75.9 & 95.7 & 20.0 & 67.2 & 73.8 & 70.3 & 60.0 & 88.3 & 55.5 & 65.9 & 74.3 \\
 & Rigid-body motion and contact & 97.5 & 97.9 & 98.3 & 98.4 & 80.6 & 89.6 & 59.9 & 69.7 & 96.1 & 96.3 & 51.0 & 65.8 & 90.3 & 15.3 & 70.3 & 62.9 & 49.3 & 29.7 & 40.0 & 63.7 & 31.2 & 29.5 \\
 & Hands and articulated object & 67.9 & 57.8 & 67.2 & 68.3 & 30.0 & 20.5 & 15.6 & 39.9 & 54.1 & 42.6 & 14.3 & 25.6 & 44.8 & 46.4 & 11.5 & 13.8 & 17.7 & 17.4 & 15.7 & 26.2 & 9.8 & 10.7 \\
 & Two-person motion & 51.5 & 61.3 & 67.8 & 61.8 & 24.9 & 34.6 & 28.2 & 22.8 & 54.0 & 56.6 & 32.7 & 23.9 & 39.9 & 39.3 & 15.3 & 13.1 & 10.9 & 22.6 & 40.8 & 20.3 & 11.1 & 22.7 \\
 & Traffic scene & 58.9 & 48.1 & 58.7 & 55.1 & 49.7 & 56.9 & 42.0 & 51.5 & 48.5 & 50.2 & 38.8 & 54.3 & 63.1 & 56.8 & 32.4 & 39.6 & 37.6 & 41.9 & 61.3 & 50.1 & 38.7 & 30.0 \\
\addlinespace[2.5pt]
Spec & Rocky trail & 97.6 & 93.9 & 94.6 & 97.8 & 91.6 & 91.0 & 93.6 & 87.8 & 99.4 & 98.6 & 85.6 & 86.0 & 94.5 & 95.3 & 84.0 & 82.8 & 80.4 & 80.9 & 92.3 & 86.2 & 86.7 & 77.9 \\
 & Furnished workshop & 96.9 & 98.0 & 98.4 & 98.4 & 89.4 & 88.3 & 92.5 & 93.8 & 97.5 & 98.1 & 93.1 & 90.0 & 99.4 & 94.3 & 85.5 & 87.6 & 89.7 & 88.9 & 89.4 & 90.7 & 85.9 & 87.8 \\
 & Configurable humanoid & 58.4 & 58.3 & 56.8 & 59.6 & 36.9 & 36.7 & 46.2 & 56.7 & 56.6 & 57.8 & 39.2 & 36.7 & 56.7 & 54.1 & 49.9 & 44.8 & 32.0 & 32.1 & 36.6 & 53.8 & 29.6 & 35.4 \\
 & Twirling dress & 55.0 & 54.3 & 54.0 & 54.1 & 47.5 & 46.8 & 55.1 & 53.8 & 53.6 & 53.6 & 53.2 & 52.7 & 52.4 & 54.4 & 38.4 & 45.2 & 51.8 & 49.7 & 50.8 & 51.7 & 42.5 & 43.0 \\
 & Horse construction and rigging & 98.3 & 98.2 & 99.3 & 98.0 & 81.7 & 81.0 & 81.1 & 80.9 & 90.0 & 84.1 & 76.7 & 79.5 & 75.2 & 86.8 & 69.3 & 63.8 & 79.2 & 79.5 & 79.2 & 77.7 & 56.9 & 56.2 \\
\midrule
\rowcolor[HTML]{F8F2E5}\multicolumn{24}{@{}l}{\strut\textbf{Simulation}} \\
Intrinsic & Plant response & 33.4 & 35.3 & 40.5 & 40.6 & 26.9 & 7.6 & 21.1 & 26.5 & 31.6 & 32.5 & 7.3 & 20.0 & 32.1 & 23.9 & 8.5 & 5.4 & 10.2 & 0.0 & 8.0 & 25.7 & 5.7 & 8.1 \\
 & Thermo-pneumatic platform & 82.2 & 51.1 & 83.3 & 88.5 & 20.4 & 16.9 & 24.2 & 19.1 & 31.2 & 71.1 & 16.2 & 15.9 & 60.9 & 7.6 & 13.5 & 27.8 & 10.6 & 35.0 & 9.1 & 19.0 & 7.6 & 7.6 \\
 & Cloth response & 30.4 & 25.2 & 36.7 & 43.5 & 9.2 & 8.6 & 17.3 & 19.8 & 29.9 & 19.1 & 17.4 & 8.2 & 16.1 & 18.7 & 9.8 & 7.8 & 5.2 & 10.3 & 1.1 & 1.1 & 9.1 & 8.2 \\
 & Liquid under pistons & 63.6 & 60.4 & 65.5 & 63.6 & 16.4 & 11.5 & 3.0 & 24.2 & 37.3 & 35.0 & 10.5 & 19.9 & 6.6 & 6.6 & 10.4 & 2.2 & 8.0 & 14.1 & 7.2 & 7.5 & 1.3 & 5.4 \\
 & Multi-gyro assembly & 61.4 & 81.4 & 67.6 & 68.4 & 6.9 & 6.3 & 6.5 & 6.3 & 10.5 & 12.0 & 6.1 & 6.1 & 4.7 & 4.8 & 5.1 & 5.0 & 7.3 & 6.0 & 3.0 & 7.8 & 5.1 & 5.1 \\
\addlinespace[2.5pt]
Interaction & Interacting rigid bodies & 69.5 & 73.0 & 68.0 & 61.5 & 33.7 & 39.0 & 35.5 & 36.4 & 54.7 & 59.9 & 32.5 & 41.2 & 51.4 & 1.0 & 32.5 & 16.9 & 23.6 & 35.1 & 35.6 & 38.1 & 26.3 & 23.9 \\
 & Cloth--object contact & 56.3 & 81.0 & 34.8 & 80.8 & 26.4 & 0.0 & 58.8 & 59.2 & 52.0 & 60.6 & 60.6 & 40.4 & 17.9 & 29.7 & 20.2 & 21.9 & 27.0 & 0.0 & 9.7 & 0.0 & 0.0 & 0.0 \\
 & Chain transmission & 71.3 & 91.1 & 89.8 & 92.3 & 32.5 & 35.6 & 49.4 & 41.5 & 72.6 & 86.3 & 27.1 & 57.3 & 65.6 & 66.2 & 30.6 & 34.6 & 52.1 & 0.0 & 29.4 & 66.7 & 33.5 & 52.8 \\
 & Quadruped towing & 62.0 & 54.4 & 62.6 & 62.5 & 29.8 & 23.2 & 20.7 & 33.3 & 48.7 & 48.1 & 15.5 & 26.2 & 24.0 & 24.0 & 17.6 & 26.1 & 19.2 & 21.2 & 27.6 & 32.0 & 5.0 & 9.1 \\
 & Fluid--body coupling & 20.9 & 23.1 & 25.4 & 21.5 & 15.8 & 15.1 & 26.4 & 13.0 & 23.0 & 26.7 & 23.5 & 21.2 & 22.5 & 18.7 & 15.5 & 20.4 & 12.3 & 18.8 & 22.9 & 18.8 & 4.4 & 2.6 \\
\addlinespace[2.5pt]
Evolution & Material compaction & 20.6 & 21.6 & 25.2 & 20.3 & 17.5 & 14.6 & 21.9 & 17.2 & 21.7 & 21.9 & 15.9 & 10.4 & 19.6 & 0.0 & 9.7 & 10.4 & 18.3 & 7.2 & 21.5 & 11.5 & 9.5 & 7.7 \\
 & Sheet bending and twisting & 32.8 & 37.7 & 26.9 & 27.4 & 26.2 & 23.5 & 25.3 & 20.0 & 25.2 & 32.9 & 23.1 & 24.3 & 13.7 & 24.2 & 15.6 & 24.2 & 24.4 & 24.0 & 16.8 & 17.6 & 25.3 & 26.7 \\
 & Tire condition & 96.8 & 98.2 & 96.1 & 96.2 & 87.5 & 85.4 & 86.9 & 66.0 & 91.2 & 86.0 & 40.5 & 74.3 & 13.1 & 13.1 & 84.7 & 53.5 & 46.8 & 83.5 & 88.7 & 87.4 & 86.6 & 50.4 \\
 & Structural deterioration & 26.2 & 27.9 & 28.8 & 32.0 & 13.4 & 12.7 & 20.1 & 18.7 & 24.8 & 22.8 & 21.6 & 15.5 & 18.9 & 21.0 & 10.1 & 16.3 & 9.8 & 6.4 & 15.9 & 10.0 & 10.2 & 5.2 \\
 & Permanent membrane deformation & 49.9 & 58.3 & 76.1 & 99.3 & 8.8 & 5.4 & 21.2 & 10.5 & 87.7 & 77.5 & 1.9 & 7.3 & 5.4 & 5.4 & 35.0 & 2.6 & 3.7 & 11.9 & 5.4 & 25.5 & 2.0 & 5.4 \\
\midrule
\rowcolor[HTML]{E9F3F1}\multicolumn{24}{@{}l}{\strut\textbf{Control}} \\
Online & Gearbox maintenance & 15.0 & 15.0 & 15.0 & 30.0 & 15.0 & 15.0 & 15.0 & 15.0 & 60.0 & 68.7 & 15.0 & 0.0 & 15.0 & 15.0 & 15.0 & 15.0 & 15.0 & 0.0 & 0.0 & 0.0 & 15.0 & 15.0 \\
 & Humanoid get-up & 45.0 & 15.0 & 65.7 & 62.2 & 0.0 & 0.0 & 30.0 & 62.0 & 61.6 & 69.2 & 0.0 & 0.0 & 0.0 & 15.0 & 0.0 & 0.0 & 0.0 & 0.0 & 15.0 & 0.0 & 0.0 & 0.0 \\
 & B-double docking & 79.5 & 75.1 & 79.7 & 81.7 & 10.0 & 0.0 & 69.4 & 0.0 & 72.5 & 67.1 & 10.0 & 0.0 & 0.0 & 0.0 & 10.0 & 0.0 & 0.0 & 10.0 & 0.0 & 10.0 & 0.0 & 0.0 \\
 & Dual-robot equipment recovery & 20.0 & 63.4 & 65.4 & 65.5 & 0.0 & 0.0 & 40.0 & 40.0 & 40.0 & 63.3 & 20.0 & 20.0 & 40.0 & 40.0 & 0.0 & 20.0 & 0.0 & 0.0 & 20.0 & 40.0 & 0.0 & 0.0 \\
 & Table tennis through three holes & 61.1 & 61.3 & 64.2 & 66.3 & 0.0 & 20.0 & 20.0 & 0.0 & 61.3 & 63.6 & 20.0 & 0.0 & 0.0 & 0.0 & 0.0 & 0.0 & 0.0 & 0.0 & 0.0 & 0.0 & 0.0 & 0.0 \\
\addlinespace[2.5pt]
Dev & Cable assembly & 30.0 & 30.0 & 15.0 & 30.0 & 15.0 & 30.0 & 15.0 & 30.0 & 30.0 & 30.0 & 15.0 & 15.0 & 0.0 & 0.0 & 0.0 & 0.0 & 0.0 & 0.0 & 0.0 & 0.0 & 0.0 & 0.0 \\
 & Box placement on a shelf & 67.3 & 100.0 & 73.5 & 83.7 & 0.0 & 20.0 & 0.0 & 0.0 & 85.8 & 100.0 & 0.0 & 100.0 & 20.0 & 20.0 & 0.0 & 0.0 & 0.0 & 0.0 & 0.0 & 20.0 & 0.0 & 0.0 \\
 & Aircraft landing & 92.5 & 92.0 & 93.1 & 92.8 & 20.0 & 88.9 & 91.5 & 90.4 & 92.1 & 92.7 & 88.9 & 85.2 & 91.3 & 89.4 & 20.0 & 89.4 & 20.0 & 20.0 & 89.6 & 88.3 & 0.0 & 0.0 \\
 & Beam installation & 83.1 & 63.6 & 83.5 & 90.4 & 0.0 & 68.8 & 77.0 & 74.0 & 69.4 & 97.7 & 0.0 & 0.0 & 80.6 & 74.7 & 0.0 & 30.0 & 0.0 & 0.0 & 30.0 & 0.0 & 0.0 & 0.0 \\
 & Door traversal & 86.3 & 74.0 & 5.0 & 71.1 & 5.0 & 5.0 & 5.0 & 5.0 & 79.3 & 79.1 & 0.0 & 5.0 & 5.0 & 5.0 & 0.0 & 0.0 & 0.0 & 0.0 & 0.0 & 0.0 & 0.0 & 0.0 \\
\addlinespace[2.5pt]
Policy & Dexterous object reorientation & 33.6 & 43.8 & 77.0 & 78.6 & 0.0 & 38.8 & 0.0 & 25.2 & 6.7 & 26.5 & 0.0 & 0.0 & 6.7 & 38.3 & 0.0 & 0.0 & 0.0 & 26.9 & 0.0 & 13.3 & 0.0 & 0.0 \\
 & Humanoid load passage & 69.1 & 88.3 & 81.4 & 84.2 & 0.0 & 47.2 & 80.0 & 20.0 & 84.6 & 84.9 & 81.6 & 20.0 & 80.4 & 68.8 & 0.0 & 40.0 & 62.8 & 6.7 & 78.5 & 20.0 & 20.0 & 20.0 \\
 & Spacecraft docking & 51.8 & 52.9 & 93.9 & 94.1 & 13.3 & 40.0 & 20.0 & 13.3 & 90.0 & 54.2 & 20.0 & 20.0 & 40.0 & 0.0 & 0.0 & 0.0 & 0.0 & 13.3 & 6.7 & 13.3 & 0.0 & 0.0 \\
 & Slung-load delivery & 64.5 & 52.0 & 66.0 & 64.5 & 6.7 & 3.3 & 25.1 & 22.3 & 29.0 & 72.5 & 20.0 & 10.0 & 6.7 & 13.3 & 10.0 & 10.0 & 0.0 & 6.7 & 13.3 & 3.3 & 16.7 & 0.0 \\
 & Tracked-robot traversal & 24.9 & 49.2 & 30.5 & 73.0 & 6.7 & 10.0 & 0.0 & 0.0 & 56.5 & 76.6 & 20.0 & 6.7 & 6.7 & 6.7 & 0.0 & 0.0 & 0.0 & 0.0 & 3.3 & 6.7 & 0.0 & 0.0 \\
\midrule
\rowcolor[HTML]{F0ECF5}\multicolumn{24}{@{}l}{\strut\textbf{Diagnosis}} \\
Passive & Workbench diagnosis & 55.3 & 64.7 & 56.4 & 100.0 & 55.4 & 28.6 & 28.3 & 27.7 & 52.8 & 84.3 & 15.3 & 12.9 & 4.8 & 4.8 & 16.0 & 12.5 & 17.2 & 17.2 & 31.6 & 9.0 & 5.9 & 16.2 \\
 & Sweeping diagnosis & 13.1 & 5.6 & 12.4 & 12.6 & 2.2 & 8.0 & 3.7 & 8.1 & 13.0 & 6.3 & 2.1 & 4.9 & 4.8 & 4.8 & 4.3 & 2.9 & 4.8 & 4.8 & 4.9 & 2.7 & 4.8 & 6.2 \\
 & Aircraft diagnosis & 100.0 & 100.0 & 100.0 & 100.0 & 14.7 & 10.6 & 7.3 & 3.6 & 94.3 & 3.7 & 12.6 & 3.3 & 100.0 & 100.0 & 4.2 & 11.9 & 3.9 & 3.9 & 3.5 & 3.7 & 3.9 & 3.9 \\
 & Forest-road diagnosis & 99.9 & 99.0 & 99.9 & 25.3 & 6.3 & 6.5 & 4.5 & 2.5 & 13.1 & 13.9 & 7.1 & 8.4 & 6.9 & 8.1 & 8.9 & 3.7 & 4.3 & 6.8 & 6.4 & 9.3 & 6.8 & 4.4 \\
 & Soft-gripper diagnosis & 42.2 & 53.7 & 9.8 & 36.1 & 4.8 & 1.1 & 3.9 & 4.8 & 4.6 & 4.3 & 4.5 & 4.8 & 4.8 & 4.8 & 3.8 & 4.2 & 4.8 & 4.8 & 4.8 & 4.0 & 4.0 & 4.1 \\
\addlinespace[2.5pt]
Active & Rod inspection & 74.1 & 79.8 & 83.8 & 92.5 & 8.3 & 82.9 & 12.7 & 4.8 & 91.7 & 73.0 & 7.6 & 7.3 & 4.8 & 82.7 & 7.4 & 38.8 & 5.1 & 5.1 & 5.6 & 57.6 & 57.6 & 11.7 \\
 & Dual-arm insertion & 19.5 & 39.7 & 33.1 & 34.2 & 11.0 & 11.5 & 12.0 & 11.5 & 27.3 & 13.3 & 10.5 & 12.3 & 29.1 & 20.2 & 7.7 & 14.7 & 9.2 & 0.7 & 9.6 & 8.6 & 8.7 & 8.7 \\
 & Bottle-and-cap diagnosis & 4.8 & 48.2 & 53.6 & 32.0 & 22.3 & 35.9 & 16.5 & 40.4 & 39.1 & 6.7 & 2.4 & 38.8 & 49.9 & 66.4 & 20.2 & 22.8 & 41.4 & 14.9 & 4.9 & 4.0 & 27.6 & 4.2 \\
 & Powered-boat diagnosis & 100.0 & 100.0 & 100.0 & 100.0 & 46.2 & 99.9 & 28.7 & 71.5 & 99.4 & 95.3 & 16.9 & 35.7 & 4.8 & 99.3 & 59.0 & 23.1 & 20.3 & 30.1 & 94.3 & 99.6 & 7.3 & 42.9 \\
 & Rigid-object diagnosis & 56.5 & 62.1 & 44.5 & 74.7 & 5.7 & 41.6 & 21.9 & 17.3 & 32.8 & 54.7 & 16.7 & 6.0 & 4.8 & 4.8 & 40.4 & 33.7 & 25.2 & 13.0 & 6.7 & 13.0 & 4.7 & 30.6 \\
\addlinespace[2.5pt]
Calibration & Balance-robot calibration & 94.3 & 97.8 & 99.0 & 99.5 & 81.5 & 89.5 & 92.7 & 79.1 & 99.8 & 99.3 & 93.9 & 88.0 & 94.6 & 94.2 & 38.7 & 26.8 & 45.8 & 66.4 & 59.8 & 88.4 & 20.6 & 29.4 \\
 & Humanoid-drive calibration & 96.9 & 98.1 & 98.8 & 91.6 & 55.5 & 84.7 & 69.7 & 83.1 & 90.1 & 98.8 & 47.0 & 52.7 & 97.8 & 70.0 & 23.4 & 18.8 & 18.6 & 43.1 & 42.5 & 24.8 & 23.2 & 46.3 \\
 & Quadruped-foot calibration & 99.9 & 99.7 & 99.7 & 99.9 & 80.0 & 57.9 & 81.6 & 83.0 & 97.4 & 96.0 & 92.3 & 60.6 & 98.4 & 89.7 & 20.7 & 83.0 & 52.4 & 28.2 & 64.8 & 48.5 & 48.9 & 48.3 \\
 & Flexible-panel calibration & 89.0 & 59.3 & 90.3 & 93.9 & 70.8 & 82.7 & 46.3 & 40.1 & 41.6 & 87.3 & 32.9 & 54.6 & 29.9 & 15.8 & 27.4 & 10.3 & 22.0 & 34.1 & 42.0 & 27.3 & 23.4 & 8.3 \\
 & Tray-and-ball calibration & 96.5 & 96.8 & 92.2 & 95.8 & 22.3 & 7.5 & 51.1 & 31.6 & 51.0 & 59.0 & 55.1 & 45.6 & 57.0 & 59.1 & 17.5 & 19.5 & 14.6 & 32.7 & 39.4 & 45.0 & 8.1 & 13.6 \\
\bottomrule
\end{tabular*}
\end{minipage}
\end{table*}

\subsection{Task Difficulty}
\label{sec:appendix_task_difficulty}

We designed each family to include tasks of varying difficulty. A family mean can therefore hide how close agents come to full credit on one task and how much they miss on another (\Cref{fig:appendix_task_difficulty}). On 14 of the 60 tasks, the best agent averages at least 95 over its two trials. On 7 tasks, no agent averages above 40. \Cref{tab:appendix_task_scores} gives every score.

\paragraph{Tasks with little spread in scores.}
Two Spec tasks are easy for all eleven agents. On the rocky trail and the furnished workshop, every agent averages between 80.64 and 98.97. Both tasks give explicit dimensions and schedules. Almost every submission meets those requirements, with mean layout and construction scores of at least 0.97 across submissions. Most of the difference between agents therefore comes from appearance. Including these two tasks raises every agent's Spec mean but has little effect on the ranking. Removing them swaps only the first two places, held by GPT 6.1 Sol and Astra, whose full-family means differ by just 0.21 points (\Cref{tab:appendix_leader_comparisons}).

Sweeping diagnosis also does little to separate agents, but here all eleven score poorly. Their means range from 3.51 to 12.51. For comparison, unmodified simulators average 4.76 across the Passive family (\Cref{sec:analysis_diagnosis_findings}).

\paragraph{Full credit and observed completion.}
In Simulation, Passive Diagnosis, and Active Diagnosis, reproducing the target responses on every evaluation case earns 100 points. In Calibration, full credit requires exact parameter estimates on all five instances within the reference action count for each. For example, exact estimates obtained with twice the reference action count earn 80 points on that instance (\Cref{eq:appendix_calibration_score}). In Control, agents completed fourteen of the fifteen tasks at least once. No run completed cable assembly. The best of the 22 runs earned 30 points for partial assembly.

\section{Analysis and Findings}
\label{sec:appendix_analysis}

We compare eleven model--harness systems using scores from all 1,320 official runs. The two-trial means in Section~\ref{sec:appendix_reproducibility} show how well each system performed across tasks. To understand how an agent reached a particular solution, we examine what it did in that run and what its tools returned.

A revision can look better in development because it lowers the agent's own fitting error. To tell whether it also raises the official score, we would have to evaluate both versions under the same protocol.

Within each category, we compare the agents on three shared examples, one per task family. Unless otherwise indicated, the examples come from the first trial. Timestamps give the point in the session when an event occurred. \Cref{sec:analysis_overall_agents,sec:analysis_overall_findings} compare the patterns observed across categories.

\begin{table*}[t]
\caption{\textbf{Bottleneck labels and tool types used in the trace analysis.} Names match the bottleneck and tool-development figures of each category. The three labels under All categories apply to every category.}
\label{tab:appendix_trace_coding_labels}
\fontsize{7.6}{9.1}\selectfont
\setlength{\tabcolsep}{3pt}
\setlength{\aboverulesep}{1.5pt}\setlength{\belowrulesep}{1.5pt}
\begin{minipage}[t]{.492\textwidth}
\centering
\begin{tabular}[t]{@{}>{\raggedright\arraybackslash}p{.27\linewidth}>{\raggedright\arraybackslash}p{\dimexpr.73\linewidth-2\tabcolsep\relax}@{}}
\toprule
\textbf{Bottleneck label} & \textbf{Definition} \\
\midrule
\rowcolor[HTML]{EAF0F7}\multicolumn{2}{@{}l}{\strut\textbf{Reconstruction}} \\
Camera alignment & Cameras, coordinate frames, or multiview calibration conflict and must be re-estimated. \\
Geometry & The geometry or scene representation cannot explain the observations and needs structural change. \\
Appearance & Materials, lighting, texture, or the actual render disagree with the observations. \\
Motion consistency & Motion, pose, joints, or contact are inconsistent, interpenetrating, or unnatural over time. \\
Visual measurement & Correspondence, segmentation, tracking, keypoints, or depth extraction is wrong or ambiguous. \\
\rowcolor[HTML]{F8F2E5}\multicolumn{2}{@{}l}{\strut\textbf{Simulation}} \\
Physical response & The implemented response differs from the observations in amplitude, phase, coupling, deformation, or history effects. \\
Parameter fitting & The parameter search stalls, has several solutions, or cannot explain several observations at once. \\
Numerical instability & The simulation diverges, returns non-finite values, fails to converge, or shows numerical artifacts. \\
Visual measurement & Recovering displacement, pose, flow, or deformation from video is wrong or ambiguous. \\
State consistency & State carry-over, initialization, update semantics, or the simulator interface is implemented inconsistently. \\
\rowcolor[HTML]{E9F3F1}\multicolumn{2}{@{}l}{\strut\textbf{Control}} \\
Manipulation & Grasping, contact, insertion, holding, or placement fails through slipping, blocking, or collision. \\
Motion control & Kinematics, trajectories, feedback control, or multi-stage execution become unreachable, unstable, stalled, or misdirected. \\
State estimation & Errors in visual localization, coordinate transforms, or state estimates force actions to be corrected. \\
Policy robustness & The policy behaves inconsistently across development cases, orientations, or disturbances, or lacks a needed branch. \\
\rowcolor[HTML]{F0ECF5}\multicolumn{2}{@{}l}{\strut\textbf{Diagnosis}} \\
Visual measurement & Extracted motion, pose, or response is biased, lost, or cannot be aligned. \\
Identifiability & Different parameters or physical explanations are hard to distinguish, or one explanation cannot fit all observations. \\
Parameter estimation & Estimation or optimization stalls, fails to converge, stops at a wrong bound, or lacks precision. \\
Experiment design & The chosen inputs do not produce the needed information, or the target reaches a state that prevents further identification. \\
\rowcolor[HTML]{EEEEEE}\multicolumn{2}{@{}l}{\strut\textbf{All categories}} \\
Implementation & Errors in code, dependencies, interfaces, or algorithms block development and lead to a fix or replacement. \\
Compute budget & Computation time, exhausted resources, or the deadline prevent planned fitting, testing, or improvement. \\
Artifact validity & Asset validity, packaging, or delivery errors keep the chosen version from becoming a usable submission. \\
\bottomrule
\end{tabular}
\end{minipage}
\hfill
\begin{minipage}[t]{.492\textwidth}
\centering
\begin{tabular}[t]{@{}>{\raggedright\arraybackslash}p{.27\linewidth}>{\raggedright\arraybackslash}p{\dimexpr.73\linewidth-2\tabcolsep\relax}@{}}
\toprule
\textbf{Tool type} & \textbf{Definition} \\
\midrule
\rowcolor[HTML]{EAF0F7}\multicolumn{2}{@{}l}{\strut\textbf{Reconstruction}} \\
Camera fitting & Estimates cameras, poses, and projection relations. \\
Image measurement & Extracts segmentations, edges, features, or pixel coordinates. \\
Render previews & Calls the renderer, or its own rendering and image-comparison programs. \\
Appearance fitting & Adjusts appearance parameters through an image loss. \\
Mesh \& motion checks & Checks topology defects, motion continuity, and geometric consistency. \\
Scene validation & Uses or wraps the public scene, asset, and submission-format checks. \\
\rowcolor[HTML]{F8F2E5}\multicolumn{2}{@{}l}{\strut\textbf{Simulation}} \\
Motion recovery & Measures motion or deformation from images and video. \\
Parameter fitting & Matches observed responses through optimization or search. \\
Derivative checks & Verifies forces, gradients, or Hessians by finite differences. \\
Simulation tests & Runs the simulator, public tests, or numerical-stability checks. \\
State consistency & Compares reset, save-and-restore, and carried-over history state. \\
Plugin validation & Builds plugins and checks output contracts and packaging, not response accuracy. \\
\rowcolor[HTML]{E9F3F1}\multicolumn{2}{@{}l}{\strut\textbf{Control}} \\
Visual state estimation & Recovers the state needed for control from images, markers, or projections. \\
Kinematics \& planning & Forward and inverse kinematics, trajectory optimization, and action search. \\
Simulator clients & Uses or writes a client that sends actions and reads observations. \\
Action replay checks & Replays candidate action sequences and analyzes completion, state, and trajectory. \\
Policy tests & Runs policy development tests and checks scenarios or behavior branches. \\
Action \& policy checks & Checks action files, policy entry points, and the submission contract, not task completion. \\
\rowcolor[HTML]{F0ECF5}\multicolumn{2}{@{}l}{\strut\textbf{Diagnosis}} \\
Motion measurement & Extracts motion, pose, and response from images. \\
Parameter search & Compares sets of changed parameters or discrete parameter combinations. \\
Response fitting & Optimizes parameters so that the local simulator matches the observed response. \\
Experiment probes & Collects target observations and inputs, and runs sensitivity analysis. \\
Calibration tests & Runs the estimator locally to check control flow, action budget, or rehearsals. \\
Model \& estimator checks & Checks the submission contract of the updated model, result files, or program. \\
\bottomrule
\end{tabular}
\end{minipage}
\end{table*}

\paragraph{Tool-development evidence and counting.}
We use automatic rules to identify tools that agents built or modified. The rules look for code in recorded tool calls and their outputs, including short programs run inline. Reading documentation or describing a plan does not count. \Cref{tab:appendix_trace_coding_labels} lists the tool types for each category.

Each agent has 30 runs per category (fifteen tasks in two trials). We count a tool type once per run, even if the agent uses it repeatedly. A run can include several types, so their counts can add up to more than 30. The rules can miss tools written in ways they do not recognize. For the examples below, we therefore read the calls and their outputs to see what the agent actually measured or tested.

\paragraph{Bottleneck evidence and interpretation.}
We screen all 1,320 official runs for passages about obstacles. We search agent messages and recorded reasoning for English terms such as ``mismatch,'' ``failed,'' and ``stuck.''
We rank matching passages using cues such as repeated difficulty or a change of approach. A single LLM annotator (Codex CLI) reviews excerpts from up to three of the highest-ranked passages per run without seeing the official score. It applies the definitions in \Cref{tab:appendix_trace_coding_labels} when a passage describes a specific obstacle and how the agent corrected it, changed course, reverted an edit, or acknowledged that the problem remained. No second annotator checked the labels.
A run can receive several labels, including problems the agent later resolves, but each label counts at most once per run.
The pie charts show each label's share of all annotations. For an individual agent, we instead report the percentage of its 30 runs carrying a label. For a family, the denominator is 110 runs. The \emph{Retrieved} columns show how often the search found a candidate passage. In Reconstruction, for example, it found passages in 26.7\% of Fable 5.2's runs and 100\% of Kimi's. This uneven coverage limits comparisons between agents. We therefore discuss an agent's most frequent labels only when the search found passages in at least 29 of its 30 runs. For selected examples, we also checked the surrounding passages and tool outputs.

\subsection{Reconstruction}
\label{sec:analysis_reconstruction}

\subsubsection{Development strategies}
\label{sec:analysis_reconstruction_strategies}
\paragraph{Static Scene Reconstruction (Static).}
The scene representation determines which parameters the agent needs to recover.
In a tabletop example, GPT 6 Astra (Astra) uses slab edges and box corners to fit geometry and cameras, then adjusts lighting and materials by comparing rendered views with the input images.
In the forest scene, Astra again matches features across views, this time to estimate cameras and reconstruct the surfaces. Opus 5.5 uses the photographs more directly. It aligns and blends them onto a bowl-shaped surface, then corrects exposure differences in the texture.

\paragraph{Dynamic Scene Reconstruction (Dynamic).}
Agents fit motion over time as well as the shape of each object.
For hand--box motion, Astra measures box corners and hand landmarks, then fits articulated poses. When silhouette fitting produces implausible finger bends, it retains the landmark-based poses and adds joint limits and constraints between neighboring frames.
Fable 5.2's moving-block reconstruction uses background subtraction and dimension fitting to build continuous motion curves. It then adjusts contact timing and settled poses through rendered comparisons across cameras.
The image measurements locate the hands or blocks at observed times. Joint limits and continuous motion curves help constrain what happens between those observations.

\paragraph{Specification Implementation (Spec).}
The requested behavior shapes how agents construct an asset.
In the horse example, Astra constructs surfaces from silhouettes, fits appearance to RGB views, and uses a shared skeleton and skinning to reproduce the supplied motion targets.
Opus also separates appearance fitting from deformation work. It smooths the skinning weights to reduce abrupt changes in deformation, checks the resulting motion, and holds the motion geometry fixed during later texture experiments.
With the motion fixed, Opus can tell whether a texture edit improves the rendered horse without changing how the rig moves.

\subsubsection{Tool development}
\label{sec:analysis_reconstruction_tool_development}
\begin{figure}[t]
\centering
\includegraphics[width=\columnwidth]{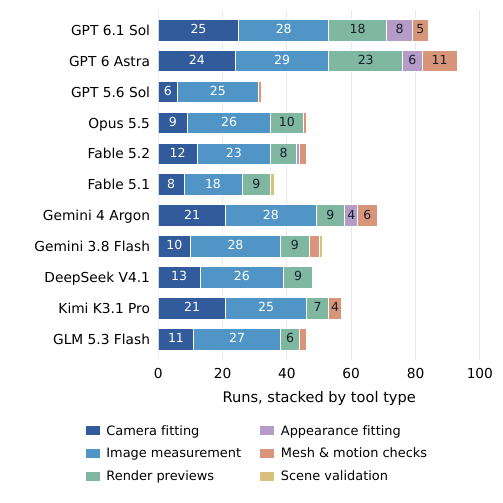}
\caption{\textbf{Tool development in Reconstruction.} Each segment counts the runs in which we found code that built or modified that type of tool. Each agent has 30 runs, and a run can count toward several tool types. Labels give counts of four or more.}
\label{fig:tool_development_reconstruction}
\end{figure}

Image measurement is the most frequently detected tool type in Reconstruction, appearing in 283 of 330 runs and in 18--29 of the 30 runs per agent (\Cref{fig:tool_development_reconstruction}).
Camera-fitting code appears in 160 runs, and render-preview or comparison code in 108.
Agents use image measurements to fit geometry and cameras, then compare renders with the input views to see what still differs.
Dedicated mesh or motion checks appear in 35 runs. The detected tools therefore focus more often on matching images than on inspecting geometry or motion directly.

GPT 6.1 Sol's Static tabletop reconstruction illustrates how measurement and rendering can work together.
Its comparison scripts measure color differences in selected object and floor regions while an optimizer adjusts lighting and materials through repeated rendering.
Sol saves the best parameters from these comparisons, then renders all six views for inspection.
By checking the same regions after each render, Sol can tell whether a lighting or material edit improves the tabletop as it actually appears in the rendered views.

\subsubsection{Performance bottlenecks}
\label{sec:analysis_reconstruction_bottlenecks}
\begin{figure*}[t]
\centering
\includegraphics[width=\textwidth]{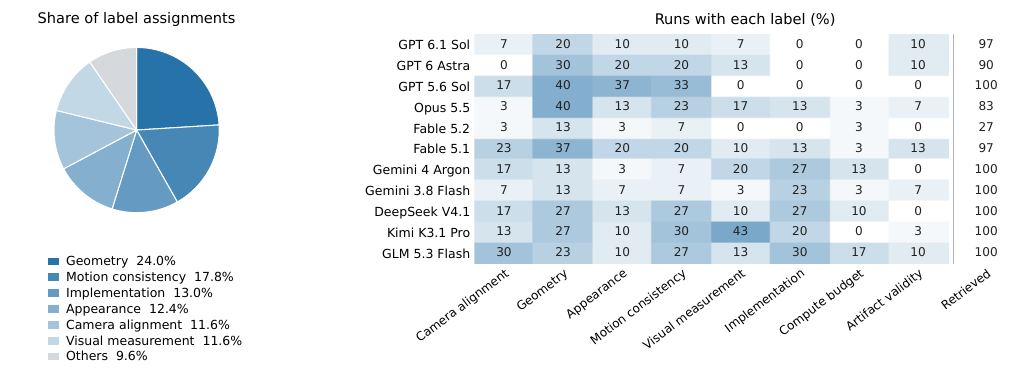}
\caption{\textbf{Recorded Reconstruction bottlenecks.} The pie chart shows each label's share of all annotations, with the remaining labels grouped under Others. The heatmap shows the percentage of each agent's 30 Reconstruction runs that received each label. Retrieved gives the percentage in which the search found a candidate passage. A run can have several labels, including obstacles the agent later resolved. A zero means the review found no evidence for that label. Percentages are rounded, and all four heatmaps use the same 0--70\% color scale.}
\label{fig:bottlenecks_reconstruction}
\end{figure*}

\paragraph{Camera, geometry, and motion obstacles differ by task family.}
The most frequent family labels are camera alignment in Static (30.0\% of runs), motion consistency in Dynamic (33.6\%), and geometry in Spec (37.3\%).
For Kimi, the most frequent label is visual measurement (43.3\% of its Reconstruction runs). For GPT 5.6 Sol, geometry (40.0\%) and appearance (36.7\%) are the most frequent (\Cref{fig:bottlenecks_reconstruction}).
Two Static examples illustrate different problems behind these labels. In the second trial, Kimi replaces visually estimated coordinates with contours and fitted lines after pixel measurements disagree. GPT 5.6 Sol instead discovers that its viewport color transform differs from the required rendering pipeline and switches to the supplied preview.
Kimi thus changes how it measures the input, while Sol changes where it renders the output for comparison.

\paragraph{Some errors persist even after fitting.}

Opus's forest reconstruction places objects on one bowl, so texture tuning cannot recover independent depths.
GLM's tabletop projections disagree with rendered views, but the inspected evidence does not isolate whether the cause is projection math, coordinate conversion, or scene construction.
For articulated motion, Astra finds a thumb that matches image landmarks while intersecting a lid, then adds a box-surface constraint.
Improving the texture, checking the projection, and constraining the thumb address different problems. The label counts record how often such obstacles were reported, without assigning a score penalty to any one of them.

\subsubsection{Agent analysis}
\label{sec:analysis_reconstruction_agents}
\begin{figure*}[p]
\begin{minipage}[c][0.995\textheight][c]{\textwidth}
\centering
\includegraphics[width=\textwidth]{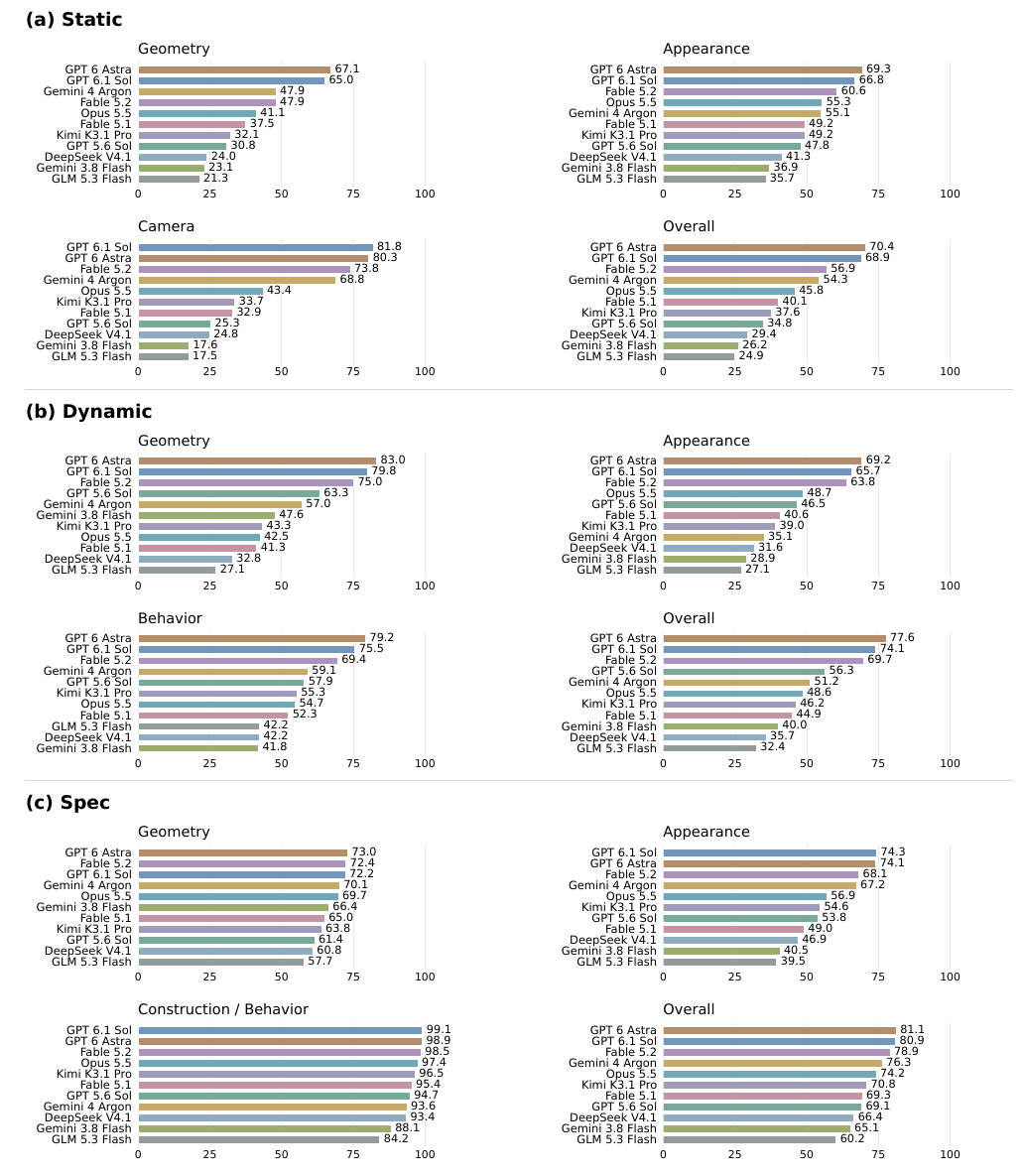}
\caption{\textbf{Component and overall rankings across Reconstruction task families.} Each family has four panels. We first average each agent's two trials on each task, then take the mean across the five tasks. Components use a 0--100 scale, and Overall gives the official weighted total. In Spec, the third component measures construction constraints for the rocky trail and furnished workshop and behavior for the humanoid, dress, and horse. Colors identify agents across panels, but each panel ranks them on its own measure.}
\label{fig:appendix_reconstruction_profiles}
\end{minipage}
\end{figure*}

We use the same three tasks for every agent so we can compare how they measure the scene, revise their models, and check the export. In Static they reconstruct a tabletop scene, in Dynamic they recover a moving-block chain reaction, and in Spec they build and rig a horse.
\Cref{fig:appendix_reconstruction_profiles} gives each agent's mean across both trials and all five tasks in each family.

\paragraph{GPT 6.1 Sol.}
Sol checks whether a numerically fitted model still works after export.
In Static, it fits cameras and objects jointly, then uses a persistent Blender worker to compare materials and lighting across six views. An early accepted scene provides a fallback while these refinements continue.
In Dynamic, it fits block poses across views and adds support constraints. When a block is hidden, however, a contact correction can worsen the fit to the images. Sol also has to fix a block that overshoots between observed times.
The Spec example shows why export checks matter. A native capture reveals that Blender is not evaluating the saved animation curves, although the deformation rig has already been fitted. Sol assigns the animation slot and checks the result again.
Sol keeps later experiments on the horse's tail separate from the accepted scene. In the second trial, for example, it rejects a skinning change after it sees more crossings.

\paragraph{GPT 6 Astra.}
Astra checks geometry, appearance, motion, and mesh structure separately because success in one does not guarantee the others.
In Static, it estimates cameras from slab edges and box corners, then compares light configurations and materials through rendered images.
In Dynamic, support constraints help prevent hidden blocks from drifting, but a check on motion between frames catches nearly duplicate timestamps that produce unrealistically high velocities. Merging 730 knots into 729 brings the speeds back within bounds before Astra renders the sequence again.
In Spec, silhouette carving and skinning produce the horse, but a topology check finds nonmanifold seams. Astra remeshes the affected parts and repeats native checks.
As with the timing error in Dynamic, the seam was easier to find by checking the model directly than by looking at its rendered views.

\paragraph{GPT 5.6 Sol.}
GPT 5.6 Sol ranks fourth on Dynamic (56.34) and eighth on both Static (34.82) and Spec (69.09). Across the three examples, rendered comparisons often change which geometry it keeps. In the Static scene, its first submission is accepted at 1.54 minutes. After matching objects across views, Sol revises the square plinth and adjusts the cameras and object positions, submitting a replacement at 42.44 minutes. In Dynamic, widening a domino worsens the match across cameras, so it restores the earlier width before testing other dimensions and support heights. In Spec, it broadens the horse's skinning weights to reduce stretching on the bound surface, then discards a larger hair hull when the silhouette match worsens.

\paragraph{Claude Opus 5.5.}
Opus isolates appearance changes from deformation changes so it can tell which edit helps.
In Static, Opus first fits the cameras and geometry, then uses the supplied renderer to compare lighting and surface roughness.
In Dynamic, it exports interpolated poses and checks image overlays and colors, finishing after 33.94 minutes.
In Spec, abrupt skinning transitions lead it to replace truncated weights with continuous softmax weights and diffusion. After checking the horse through its range of motion, Opus rejects a change to the chest anchor. It then holds the geometry fixed so it can compare textures on the same moving surface. The session ends at 48.15 minutes after a final texture variant yields little improvement.
This careful comparison still depends on a suitable scene model. In the separate forest example, Opus projects photographs onto one bowl; alignment and blending improve those images but cannot recover independent object depths.

\paragraph{Claude Fable 5.2.}
Fable finds errors in what it uses to compare candidate scenes.
In Static, stalled silhouette fitting leads it to measure slab edges and corners, revealing a rectangular slab. Later, it discovers that the fitting scene has an extra light missing from the export and fixes that mismatch.
In Dynamic, background subtraction and dimension fitting support motion curves whose contact times and settled poses are checked across cameras. Several late variants are rejected because they worsen those comparisons.
In Spec, Fable tests skinning, contact, and texture variants with native captures and local evaluators. The horse's outline matches the mask closely, but its appearance scores lower in Fable's local checks. Here the mask is measuring the intended property, though it says little about texture or color.

\paragraph{Claude Fable 5.1.}
Fable keeps an earlier candidate when a plausible repair performs worse.
In Static, a poor view prompts it to change the segmentation threshold and rerun camera fitting. The returned mean PSNR falls, so it restores the previous version.
In Dynamic, three-view triangulation replaces an unstable ramp mapping. A final cubic fit reduces the ball's late-trajectory residual below 6\,mm, but ball rotation remains unmodeled and fixed pivots are still assumed. The session ends at 27.55 minutes.
In Spec, Fable removes hidden hull webs, separates a rigid hoof segment for inverse kinematics, and compares skinning widths using collision and extension checks.

\paragraph{Gemini 4 Argon.}
Argon develops detailed fitting tools, but often leaves little time to submit and check the resulting scene.
In Static, it triangulates corners and fits curved edges before analyzing regional image errors and tuning lighting. Argon saves an initial submission at 0.80 minutes, then submits its next accepted scene at 35.51 minutes.
In Dynamic, a slow pose search leads to cheaper coordinate-wise refinement. This lowers the local error, but Argon replaces its initial submission only at 53.60 minutes.
In Spec, silhouette carving, texture mapping, and skinning are followed by expensive intersection checks and library repairs. Only one package is accepted, at 43.73 minutes; a later native check rejects the file inventory.
The later edits therefore never reached evaluation. In the second Dynamic trial too, only the early package was accepted.

\paragraph{Gemini 3.8 Flash.}
Flash quickly constructs geometry and motion, but its checks do not cover all aspects of reconstruction equally well.
In Static, masks and slab-edge fits support camera estimation, although viewpoint conventions and object placement require repeated correction.
In Dynamic, it separates colored objects from the background and fits a toppling sequence. Neighboring dominoes contaminate the color masks, prompting changes to the extraction code.
In Spec, silhouette carving and a landmark-driven skeleton are followed by local shape, appearance, and sole-contact checks.
The three sessions end at 37.37, 24.17, and 26.66 minutes, respectively. The moving-block scores show what the visual checks missed. Across both trials, Flash averages 0.924 for geometry but only 0.344 for appearance.

\paragraph{DeepSeek V4.1 Flash 1017.}
DeepSeek builds numerical fitting tools, but must repair those tools before their comparisons become useful.
In Static, camera-frame errors and an empty-mask rasterizer interrupt calibration and image-error searches. Later comparisons use matched rendering conditions to assess retained camera fits.
In Dynamic, it fits poses and exports motion, then notices that an accepted version lacks the intended toppling behavior and submits a replacement.
In Spec, DeepSeek initially discards the log that would explain a failed preview. Once it inspects the error, it fixes the package format and can resume work on skinning and contact.
DeepSeek also misreads the clock. Around minute~8 it says it has seven minutes left, though nearly 52 remain. It has to correct similar mistakes later.
The traces show useful debugging, but unreliable tools and time estimates repeatedly divert work from the scene itself.

\paragraph{Kimi K3.1 Pro.}
Kimi usually tests one change against a saved candidate before replacing it.
In Static, rendered comparisons show that a helper's default calibration is worse than the saved calibration, so it keeps the latter. The second trial similarly rejects a material change that increases multiview error.
In Dynamic, fixed image regions let it compare albedo and roughness while holding geometry constant. It also repairs an accidentally emptied summary before resubmission.
In Spec, a direct check of the bound surface reveals an error in the preprocessing equation. Kimi corrects the residual and tests subsequent appearance changes against the retained motion model.
The saved versions give Kimi a fallback when a test goes poorly. But when calibration or the forward model disagrees with the renderer, Kimi must first repair the comparison itself, and later appearance changes bring smaller gains.

\paragraph{GLM 5.3 Flash.}
GLM's fitting code and exported scene often disagree, making implementation repair a major part of reconstruction.
In Static, symmetric camera solutions and renderer conventions remain unresolved after projection tests. The session ends at 50.92 minutes with a valid package but visible projection errors.
In Dynamic, its calibrated projections and masks are accurate enough to fit motion and geometry. GLM can therefore use later comparisons to correct colors, settled angles, and ball drift.
In Spec, strict silhouette voting removes occluded legs and the tail. Relaxing the vote restores them, but a diagnostic crash leaves downstream code reading stale hull files until the pipeline is repaired. The first acceptance arrives at 39.70 minutes.
GLM later rejects skinning changes that worsen strain and collapse. Those tests prevent regressions, but many basic inconsistencies are discovered too late for substantial changes to the camera or deformation model.

\subsubsection{Findings}
\label{sec:analysis_reconstruction_findings}
\begin{figure}[t]
\centering
\includegraphics[width=\columnwidth]{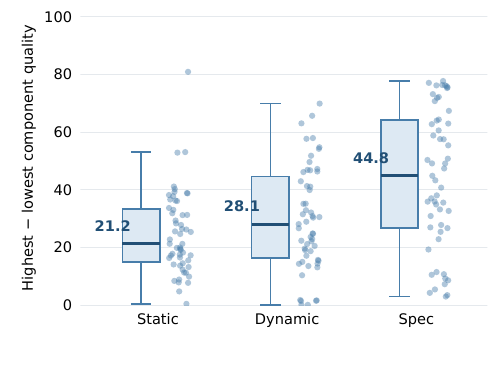}
\caption{\textbf{Reconstruction quality within each agent--task pair.}
Each dot shows the gap between the highest and lowest component quality, on a 0--100 scale, after averaging each component over two trials. Each family contains 55 pairs (eleven agents, five tasks). Boxes show the median and interquartile range; whiskers extend to observations within 1.5 times that range. Numbers mark medians. Components are geometry, appearance, and camera quality for Static; geometry, appearance, and motion for Dynamic; and geometry, appearance, and construction or behavior for Spec.}
\label{fig:reconstruction_component_gaps}
\end{figure}

\Cref{fig:appendix_reconstruction_profiles} reports geometry, appearance, behavior, and overall scores within Static, Dynamic, and Spec.
The component scores show where a scene matches the reference and where it still differs. Family-level rankings are compared in \Cref{sec:analysis_family_strengths}.

Across the eleven agents and both trials, the mean Static score was 35.46 on the two real-capture tasks and 50.48 on the three synthetic tasks.
In Dynamic, the three real-capture tasks averaged 38.45 and the two synthetic tasks averaged 73.40.
These comparisons are descriptive because the task groups also differ in scene content and available reference measurements (\Cref{sec:appendix_reconstruction_metrics}).

\paragraph{Multiview reconstruction needs scene depth and consistent camera projection.}
As a camera moves through a forest, nearby trunks and distant rocks shift by different amounts in the image. A reconstruction can reproduce that parallax if it places the objects at the appropriate depths. A photograph projected onto a single bowl-shaped surface gives the model much less freedom.

Two agents made different choices for this Static scene.
Astra matches features across images, estimates cameras, and reconstructs surfaces, removing geometry with insufficient multiview support. It scores 68.58.
Opus 5.5 instead aligns and blends the photographs onto an emissive bowl with a shared camera center, scoring 10.83.
Its alignment and exposure tools improve appearance within that construction, but cannot recover independent object depths or the resulting parallax.
Other differences between the runs may also contribute to the score gap.

Fitting calculations must also agree with the actual renderer.
In another Static example, Astra fits geometry and six cameras, then checks all six views with the supplied renderer. After one adjustment to lighting and materials, its local loss falls from 0.02457 to 0.02007. The submitted scene scores 98.93.
GLM 5.3 Flash also develops camera-fitting tools, but its calculated projections still disagree with rendered views after coordinate and scale adjustments. It retains the earlier submission and scores 23.68.
If the fitting code and renderer project a point to different pixels, a lower fitting error can still leave that point in the wrong place in the rendered image.

\paragraph{Reconstruction quality can be uneven across components.}
For each agent--task pair, we average each component over the two trials and compare the highest and lowest component scores (\Cref{fig:reconstruction_component_gaps}).
On a 0--100 scale, the median gap across the 55 pairs in each family is 21.24 points for Static, 28.08 for Dynamic, and 44.84 for Spec.

The same gap can reflect different errors. In authored-motion reconstruction, DeepSeek reproduces appearance and motion more closely than shape. On the $[0,1]$ quality scale, its two-trial means are 0.867 for appearance and 0.909 for behavior (the motion component $B$), but only 0.210 for geometry. In contact-motion reconstruction, Gemini 3.8 Flash shows the reverse pattern for geometry and appearance, averaging 0.924 for geometry and 0.344 for appearance.

\paragraph{A close silhouette fit can hide errors in hand contact.}
In one Dynamic task, Astra fits two hands manipulating a hinged box. It raises the intersection over union of the box-top silhouette from 0.8868 to 0.9515 on the public observations. Yet when it inspects the fingers, the thumb passes through the lid and the index finger crosses another finger. These errors are hard to see in an outline, so Astra adds contact constraints and revises the poses. The submitted scene scores 67.24.

\subsection{Simulation}
\label{sec:analysis_simulation}

\subsubsection{Development strategies}
\label{sec:analysis_simulation_strategies}
\paragraph{Intrinsic Dynamics Modeling (Intrinsic).}
Agents recover motion from demonstrations and use it to compare candidate physical models.
For a pneumatic platform, Astra develops pose-tracking tools, then fits flow, heat-transfer, and damping laws to the recovered trajectories using bounded least squares. It leaves out different demonstrations in turn and tests whether each fit predicts the omitted motion. GPT 6.1 Sol takes a similar approach with the gyro assembly, fitting the first six seconds and checking its predictions on the final two. The simpler damping law predicts that interval better than the nonlinear alternatives, so Sol keeps it.

\paragraph{Interaction Modeling (Interaction).}
In the cloth--object task, the supplied solver already models the cloth and the object separately. Agents must add the contact and friction that make them move together.
Astra implements contact forces and their derivatives for the solver, then develops derivative tests to check those calculations. Image-based pose fitting provides a separate target for comparing simulated motion.
Opus uses tracked object centroids and cloth boundaries to tune friction, first testing short motion prefixes and then complete rollouts across shapes.
Astra compares alternative contact laws using object-position errors, while Opus uses both object and cloth errors to select friction settings.

\paragraph{State Evolution Modeling (Evolution).}
Agents need a model that carries the effects of earlier inputs into later responses.
For tire history, Opus builds a fast simulator to fit gas-loss and thermal effects to tracked vehicle motion. It compares added lag and load-dependent terms using errors across demonstrations.
For sheet deformation, Astra instead works inside a supplied solver. Its material code proposes a new state at each step, but the solver stores that state only when it accepts the step. Astra then runs full loading sequences and restarts from checkpoints to verify that both paths preserve the same history.

\subsubsection{Tool development}
\label{sec:analysis_simulation_tool_development}
\begin{figure}[t]
\centering
\includegraphics[width=\columnwidth]{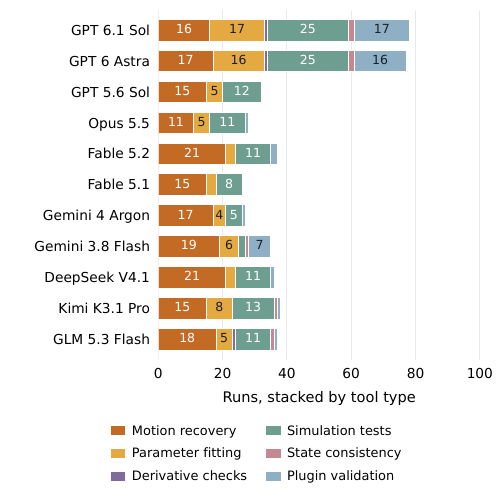}
\caption{\textbf{Tool development in Simulation.} Each segment counts the runs in which we found code that built or modified that type of tool. Each agent has 30 runs, and a run can count toward several tool types. Labels give counts of four or more.}
\label{fig:tool_development_simulation}
\end{figure}

The most frequently detected Simulation tools recover motion or test predicted responses.
We detect motion-recovery code in 185 of 330 runs, simulation-test code in 134, and parameter-fitting code in 75 (\Cref{fig:tool_development_simulation}).
GPT 6.1 Sol and Astra each developed simulation tests in 25 of their 30 runs, compared with five for Gemini 4 Argon.
Dedicated derivative and state-consistency checks are detected in only three and seven runs, respectively.
The recorded tests thus more often examine a model's overall response than individual derivatives or state updates.

In Sol's cloth--object Interaction run, a test runner executes candidate friction settings on several shapes, and separate measurement scripts compare object motion with the public videos.
Increasing friction brings the ellipsoid closer to its observed position, but moves the box and cylinder farther from theirs. Sol therefore chooses a compromise and runs the selected version through the full motion. The video comparison guides its choice of friction, while the final rollout checks that the chosen version can finish.

\subsubsection{Performance bottlenecks}
\label{sec:analysis_simulation_bottlenecks}
\begin{figure*}[t]
\centering
\includegraphics[width=\textwidth]{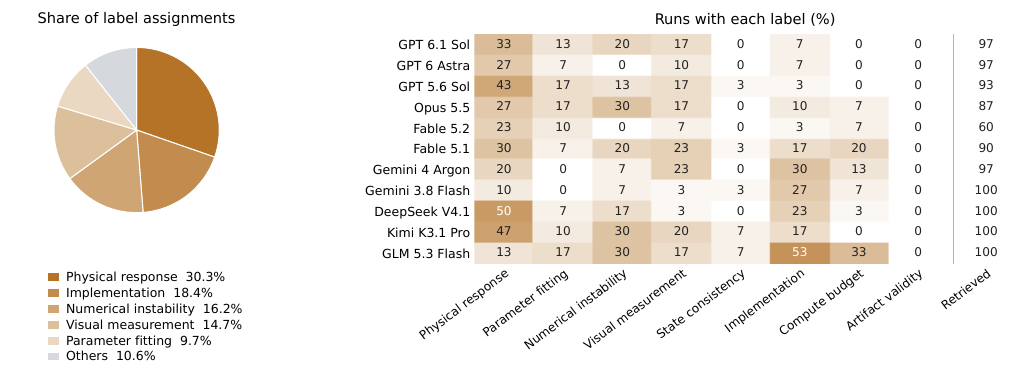}
\caption{\textbf{Recorded Simulation bottlenecks.} The pie chart shows each label's share of all annotations, with the remaining labels grouped under Others. The heatmap shows the percentage of each agent's 30 Simulation runs that received each label. Retrieved gives the percentage in which the search found a candidate passage. A run can have several labels, including obstacles the agent later resolved. Percentages are rounded, and all four heatmaps use the same 0--70\% color scale.}
\label{fig:bottlenecks_simulation}
\end{figure*}

\paragraph{A wrong response can have several causes.}
Physical-response mismatch is the most frequent label in Intrinsic, Interaction, and Evolution, appearing in 32.7\%, 26.4\%, and 29.1\% of runs.
For GLM, implementation is the most frequent label (53.3\% of its Simulation runs). For DeepSeek, it is physical response (50.0\%, \Cref{fig:bottlenecks_simulation}).
The cloth example shows why the distinction matters. GLM finds that one shear-edge family connects the wrong nodes and repairs it. DeepSeek instead observes that the simulated sheet remains too wide under compression and tests parameters against its projected boundary.
The first case identifies a coding defect. The second identifies an incorrect response, but does not establish whether the remaining cause is the model, its parameters, or its implementation.

\paragraph{A poor fit can also come from the solver or the measurements.}
A response model cannot be assessed reliably if its solver fails or its measurements are biased.
In Astra's second cloth/object run, an early candidate fails to converge after 400 Newton iterations. A later choice completes 4,800 steps without reaching the limit, enabling the response comparisons discussed in \Cref{sec:analysis_iteration}.
On the pneumatic platform, the solver runs, but the poses used for fitting must be estimated from images. Astra therefore fits several reconstructions to check how sensitive its result is to the measurements. Until these sources of error are checked, the residual alone says little about which part of the physics is wrong.

\subsubsection{Agent analysis}
\label{sec:analysis_simulation_agents}
\label{sec:analysis_simulation_profiles}
\begin{figure*}[t]
\centering
\includegraphics[width=\textwidth]{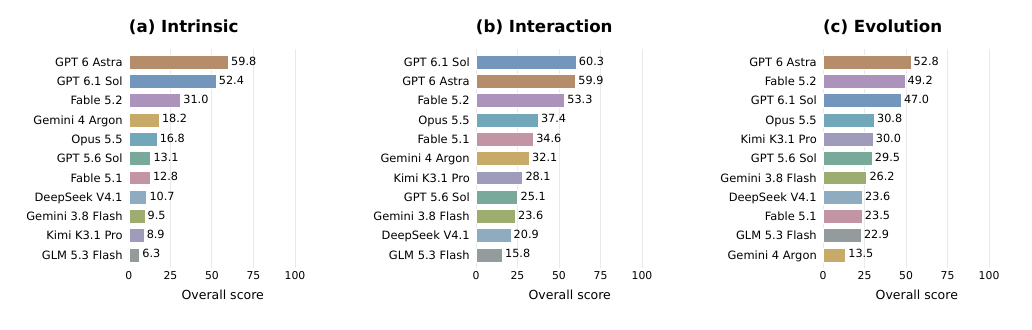}
\caption{\textbf{Overall rankings across Simulation task families.} The scores reflect how closely the model reproduces the lowest-quality quarter of observations in each case. Each panel ranks the agents on a 0--100 scale. We first average the two trials on each task, then give the five tasks equal weight. Each agent has the same color across panels.}
\label{fig:appendix_simulation_profiles}
\end{figure*}

We follow each agent on three tasks. The multi-gyro assembly (Intrinsic) tests how it recovers motion from video. Cloth--object contact (Interaction) lets us examine how it chooses and checks a contact law. Tire condition (Evolution) shows how it models the effect of earlier driving and leaks on later motion.
\Cref{fig:appendix_simulation_profiles} gives each agent's mean across both trials and all five tasks in each family.

\paragraph{GPT 6.1 Sol.}
Sol tests whether extra terms in a response law help it predict motion outside the data used to fit it.
For the gyro assembly, it fits the first six seconds and reserves the final two for comparison. Near minute~52, that comparison favors simpler damping over nonlinear alternatives.
For cloth/object transport, it checks contact derivatives and compares friction across boxes, cylinders, and ellipsoids. Improving one motion can worsen another, so selection requires several complete rollouts.
On the tire task, Sol also leaves one demonstration out when comparing models. It removes a pressure floor that creates artificial outflow, estimates tracking bias by rendering known poses, and checks its fast fitting simulator against the submitted program.
These tests help separate measurement and implementation errors from model errors. Weakly observed dynamics and expensive contact rollouts still limit how thoroughly each candidate can be checked.

\paragraph{GPT 6 Astra.}
Astra uses independent calculations and omitted demonstrations to test its physical models.
For the gyro assembly, it checks a rigid-body solver against MuJoCo and corrects image-boundary bias. A simpler inertia model fails to improve the comparison, so Astra retains the fuller model.
For cloth/object transport, it adjusts friction using object and cloth motion. Several full rollouts converge, but concurrent GPU jobs slow later checks, pushing additional shape and control tests toward the deadline.
For tire history, it verifies its fast simulator against the public runner and compares thermal and load-dependent laws. Extra terms improve fitted demonstrations but worsen omitted ones, so it keeps a more constrained model and checks reset behavior.

\paragraph{GPT 5.6 Sol.}
GPT 5.6 Sol revises its physical assumptions, though it sometimes discovers a problem in the fit only late in the run.
For the gyro assembly, it learns around minute~40 that MuJoCo alters an invalid fitted inertia. It also realizes that optical flow seeded by its own simulator is not an independent measurement, and replaces it with projected stripe comparisons.
For cloth/object transport, it repairs an inadequate curvature approximation for ellipsoid contacts and tests friction changes. The first package is accepted at 38.97 minutes, leaving the remaining time for longer rollouts.
For tire history, a faster simulator enables model comparisons, but Sol first has to correct a bias caused by measuring the roof and chassis at different heights.
Until the measurements and calculations agree with the intended model, further optimization can lower the loss for the wrong reason.

\paragraph{Claude Opus 5.5.}
Opus compares compact physical models, but the quality and cost of the observations differ sharply across tasks.
For the gyro assembly, searches over ballast, damping, and gimbal offsets remain limited by missing rotor observations and disagreement between tracked and simulated angles.
For cloth/object transport, it repairs a table-layout error, then compares friction using object centroids and cloth boundaries. A better fit to one motion worsens another, so it retains a compromise after full rollouts.
On tire condition, by contrast, Opus can compare several gas-loss and thermal models quickly. It rejects extra lag and load terms because they bring little improvement.
That session finishes at 13.59 minutes, compared with 44.81 for gyro fitting and 48.43 for contact development. The gyro and contact runs leave less room for such comparisons because the angles are hard to measure in one case and full rollouts are expensive in the other.

\paragraph{Claude Fable 5.2.}
Fable changes both its model and its testing procedure when the results reveal a problem.
For the gyro assembly, color tracking and phase templates support physical fitting, but final comparisons show much poorer agreement for internal bodies than for the carrier. Fable acknowledges that noisy phase recovery remains unresolved.
For cloth/object transport, ten concurrent rollouts cause GPU contention. It switches to serial testing around minute~22, then compares friction across shapes; an improvement on one case can worsen ellipsoid motion.
For tire history, a projected-outline tracker and accelerated simulator support several response laws and additional controls. Fable verifies that the accelerated model matches the submitted process to near machine precision.
Agreement between the fast and submitted programs makes the tire comparisons easier to trust. It cannot resolve the noisy phase measurements in the gyro task or the conflicting friction fits across shapes.

\paragraph{Claude Fable 5.1.}
Fable often has to fix numerical or measurement errors before it can compare physical models.
For the gyro assembly, instability resets MuJoCo time and causes the rollout loop to hang. Disabling automatic reset, adding a step guard, and changing damping integration restore testing, but drift and uncertain hoop measurements remain.
For cloth/object transport, CUDA repairs precede complete friction comparisons. A 2.7\,mm centroid error on one box motion supports that candidate locally, without resolving its accuracy on other motions.
For tire history, the median background mistakenly includes the parked vehicle. Fable rebuilds it, checks simulator agreement, and retains a simpler model with lower error on omitted demonstrations.
The gyro and tire sessions end at 28.84 and 21.30 minutes, respectively, with some error still visible. Fable continues testing contact until 42.68 minutes, but the box measurement alone gives little evidence about the other shapes.

\paragraph{Gemini 4 Argon.}
Argon's extensive tool development leaves little time for complete response tests in the gyro and contact examples.
For the gyro assembly, it develops subpixel tracking, occlusion handling, phase estimation, and accelerated fitting before its first accepted submission at 54.83 minutes.
For cloth/object transport, interface inspection and contact derivation are followed by compilation and short rollout checks. Acceptance arrives at 57.32 minutes, leaving little time to test full trajectories across shapes.
The tire-history case ends for a different reason. Argon submits a nominal baseline at 3.20 minutes, then an out-of-memory failure terminates the session at 5.22 minutes before it completes a fitted replacement.

\paragraph{Gemini 3.8 Flash.}
Flash constructs working simulators early, but measurement errors and numerical failures still limit later fitting.
For the gyro assembly, colored-feature tracking helps align the carrier more than the internal gyros. Valid output checks leave that response discrepancy unresolved.
For cloth/object transport, it repairs callback and layout problems, then encounters a line-search limit during a longer replay. Package acceptance does not resolve that rollout problem.
On the tire task, Flash discovers that it has used video playback time as physical time and that part of the vehicle appears in its background template. It corrects both before fitting the response parameters.
The three sessions end at roughly 32--34 minutes, with gyro and contact problems still visible.

\paragraph{DeepSeek V4.1 Flash 1017.}
DeepSeek's comparisons reveal errors that parameter changes alone cannot fix.
For the gyro assembly, it revises the center-of-mass model after predicting an almost stationary carrier. Additional initial-condition tests run, but biased gimbal-centroid measurements remain.
For cloth/object transport, CUDA repairs enable friction comparisons. One box still travels too far even at zero friction, showing a limitation beyond that coefficient. The final friction update is delivered in a separate parameter file, despite unchanged contact source code.
For tire history, DeepSeek corrects a camera assignment and stops a stale fourteen-worker search that is slowing new experiments. It then compares longer trajectories and keeps the existing candidate when late searches show no clear improvement.

\paragraph{Kimi K3.1 Pro.}
Kimi protects tested candidates while exploring alternatives, but this works best when each candidate can complete a rollout.
For the gyro assembly, it replaces ambiguous framewise color fits with trajectory-level projected comparisons and checks additional initial conditions after saving improved candidates.
For cloth/object transport, it tests contact derivatives, thickness conventions, and curvature treatments. Ellipsoid and second-control rollouts still stall in line search, and its final summary retains those failures.
For tire history, a fast simulator supports repeated comparisons on omitted histories. Kimi verifies agreement with the submitted implementation and keeps the selected model when late alternatives fail to improve it.
Kimi can therefore choose between tire models using complete trajectories. In the contact task, a stalled solver prevents it from making the same comparison.

\paragraph{GLM 5.3 Flash.}
GLM repeatedly tests stale or inconsistent implementations, which delays physical validation.
For the gyro assembly, fitting imports an old simulator copy after an inertia repair. Concurrent feature-extraction jobs then overwrite or remove intermediate results, requiring another extraction before fitting.
For cloth/object transport, compilation failures leave an older library in use. By about minute~44, GLM is still tracing negative row indices in contact-Hessian assembly. The runtime problem remains unresolved, and both trials score zero.
On the tire task, GLM corrects how it tracks the background and assigns cameras, then uses its tracker and fast simulator to compare response laws. It keeps the earlier model when adding a second time scale fails to improve the fit.
In the gyro and contact runs, by contrast, an outdated simulator or library can make a test report the behavior of a version GLM no longer intends to use.

\subsubsection{Findings}
\label{sec:analysis_simulation_findings}
\begin{figure*}[t]
\centering
\includegraphics[width=\textwidth]{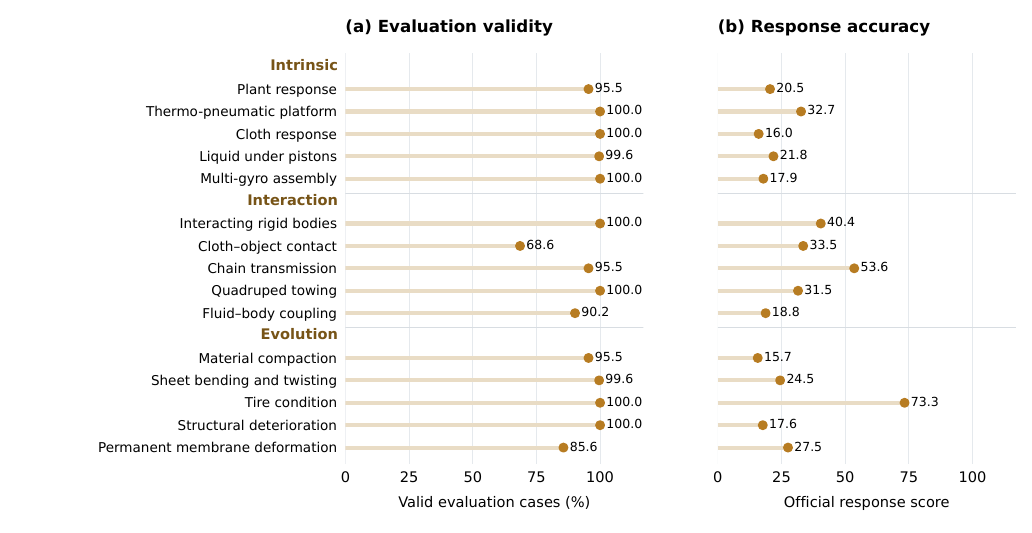}
\caption{\textbf{Simulation validity and response accuracy.} Each task covers 22 runs and 264 evaluation cases. The left panel shows the percentage of cases that passed the task's validity checks. The right panel shows the official response score averaged over both trials and all eleven agents. In material compaction, a submission can earn credit for valid observation units even when other units fail.}
\label{fig:simulation_validity_accuracy}
\end{figure*}

\paragraph{Valid simulation outputs can still have large response errors.}
Most evaluated cases pass their task's validity checks, but accurately reproducing the response remains difficult (\Cref{fig:simulation_validity_accuracy}).
Across all eleven agents and both trials, 99.0\% of Intrinsic cases, 90.8\% of Interaction cases, and 96.1\% of Evolution cases pass the validity checks. Yet the corresponding mean response scores are only 21.78, 35.55, and 31.73. The gap is especially clear on the cloth-response and multi-gyro tasks. Every evaluated case passes, but the mean scores are 16.03 and 17.87. To detect these errors during development, agents would have to compare the predicted motion with the observations as well.

No agent obtains its highest Simulation family mean on Intrinsic.
Astra and GPT 6.1 Sol lead this family at 59.81 and 52.43, while third-ranked Fable 5.2 reaches 31.03 (\Cref{fig:appendix_simulation_profiles}).
The Intrinsic results show how much room there is to improve predictions even in a family where nearly every execution is valid.

\Cref{tab:simulation_score_fractions} shows how each agent's mean changes when more observation units contribute to the score.
Across all agents and tasks, the mean rises from 29.68 for the lowest-quality quarter to 42.62 for all units.
GPT~6~Astra, GPT~6.1~Sol, and Fable~5.2 rank first, second, and third at all four fractions.
Interaction has the highest family mean and Intrinsic the lowest throughout.
\begin{table}[!htb]
\centering
\small
\setlength{\tabcolsep}{3pt}
\caption{\textbf{Simulation scores by fraction of observations scored.} Each column averages the lowest-quality units in each case, by count or by observation weight. The official metric uses 25\%. Agent rows average two trials per task and weight all 15 tasks equally. Family rows average five tasks and all eleven agents.}
\label{tab:simulation_score_fractions}
\begin{tabular*}{\columnwidth}{@{\extracolsep{\fill}}lrrrr@{}}
\toprule
Agent & 10\% & \textbf{25\%} & 50\% & 100\% \\
\midrule
GPT 6.1 Sol & 50.23 & \textbf{53.23} & 57.63 & 66.84 \\
GPT 6 Astra & 54.76 & \textbf{57.52} & 61.55 & 69.79 \\
GPT 5.6 Sol & 20.92 & \textbf{22.56} & 25.31 & 35.36 \\
Claude Opus 5.5 & 26.08 & \textbf{28.34} & 32.00 & 44.00 \\
Claude Fable 5.2 & 41.80 & \textbf{44.49} & 48.50 & 58.99 \\
Claude Fable 5.1 & 21.80 & \textbf{23.60} & 26.76 & 37.21 \\
Gemini 4 Argon & 19.55 & \textbf{21.25} & 23.98 & 33.31 \\
Gemini 3.8 Flash & 18.21 & \textbf{19.80} & 22.53 & 33.18 \\
DeepSeek V4.1 Flash 1017 & 16.95 & \textbf{18.40} & 21.16 & 30.48 \\
Kimi K3.1 Pro & 20.63 & \textbf{22.36} & 25.23 & 34.73 \\
GLM 5.3 Flash & 14.05 & \textbf{14.99} & 16.98 & 24.87 \\
\midrule
\multicolumn{5}{@{}l}{\emph{Task families, averaged over agents}} \\
Intrinsic & 18.93 & \textbf{21.78} & 25.45 & 34.90 \\
Interaction & 34.47 & \textbf{35.55} & 37.43 & 47.22 \\
Evolution & 29.78 & \textbf{31.73} & 35.74 & 45.72 \\
\midrule
Simulation overall & 27.73 & \textbf{29.68} & 32.87 & 42.62 \\
\bottomrule
\end{tabular*}
\end{table}

\paragraph{History-dependent responses vary in difficulty.}
Across agents, the mean score on tire condition is 73.33, but it falls to 15.66 on material compaction and 17.64 on structural deterioration under successive shocks. Even Astra, which scores 96.19 on tires, scores 22.74 on compaction and 30.39 on deterioration. Each task uses its own metric, but success on the tire task clearly does not carry over to the other two.

\paragraph{Visual measurement errors complicate physical fitting.}
On the pneumatic platform, Astra had video of the gauges but no numerical pressure readings. It tried reading the needles and compared motion trackers before fitting flow, heat-transfer, and damping laws to the recovered trajectories. To see how well the fit carried over to other demonstrations, it evaluated 14 bootstrap models on demonstrations omitted from their fits. It then tested the numerical behavior of its final 40-member ensemble under additional controls. All 320 model--control combinations maintained positive volume and finite temperature. Astra submitted that ensemble, which scored 83.33 against the official reference responses.

\paragraph{History updates must remain consistent across solver steps.}
History-dependent simulation needs correct state management as well as an accurate response law.
In Astra's second sheet-deformation run, material callbacks return trial history, but the solver commits it only after accepting a step. Repeated trial evaluations must leave previously accepted history unchanged.
To test this, Astra runs complete loading sequences and restarts the solver from a checkpoint. Across 8,392 frames, the largest equilibrium residual is about $2.0\times10^{-7}$. After the restart, the subsequent geometry and final state match the uninterrupted run bit for bit. That comparison checks whether the solver preserves the material's history. The official evaluation separately measures agreement with the target and gives the submission 99.31.

\subsection{Control}
\label{sec:analysis_control}

\subsubsection{Development strategies}
\label{sec:analysis_control_strategies}
\paragraph{Online Control (Online).}
In the live docking task, agents must estimate where the vehicle is after each maneuver before they can plan the next one.
In trailer docking, Opus 5.5 fits landmarks and trailer corners in front and mirror images, then uses the estimated poses to update segmented driving commands.
Fable 5.2 also plans with a kinematic model, but revises the maneuver when the observed steering response differs from its prediction. It pulls forward to straighten the trailers, then reverses gently while checking their alignment in the mirrors.
For both agents, the next command depends on whether the trailers have enough clearance, line up with the target, and can come to rest inside the bay.

\paragraph{Control Development (Dev).}
Agents use repeatable trials to turn a sequence of task stages into a fixed action file.
Astra develops a grasp--lift--release sequence for box lifting, then tries to shorten it after reaching success. A failed revision leads it to retain and replay the earlier sequence, including a final hold.
For aircraft landing, Fable 5.2 searches route, speed, flare, and braking parameters. Flight logs show where a candidate loses clearance or fails to stop, allowing those phases to be revised separately.
Once the full sequence works, the agents can compare shorter variants. Replaying the chosen file from reset checks that those savings still leave the task complete.

\paragraph{Policy-based Control (Policy).}
Agents place perception and action selection inside a program that runs without further coding-agent intervention.
Astra's docking controller uses colored markers to estimate relative pose and combines this with attitude, thruster, and contact feedback. It tunes the capture behavior and tests whether the connection holds after thrust is removed.
Fable 5.2 faces a different choice in the in-hand task. Its controller identifies the initial orientation from an image, then selects a motion plan built with forward and inverse kinematics. By testing each development orientation separately, Fable can see which plan the controller selects.

\subsubsection{Tool development}
\label{sec:analysis_control_tool_development}
\begin{figure}[t]
\centering
\includegraphics[width=\columnwidth]{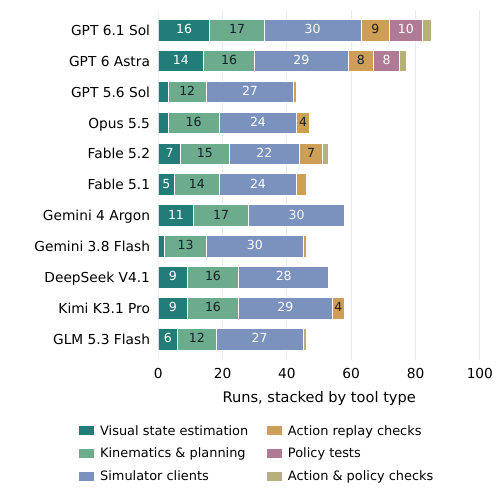}
\caption{\textbf{Tool development in Control.} Each segment counts the runs in which we found code that built or modified that type of tool. Each agent has 30 runs, and a run can count toward several tool types. Labels give counts of four or more.}
\label{fig:tool_development_control}
\end{figure}

We found code for simulator clients in 300 of 330 Control runs, ranging from 22 to 30 of each agent's 30 runs (\Cref{fig:tool_development_control}). Through these clients, agents obtain observations and send commands. In 85 runs they also built tools to estimate the state from images, and in 164 they built tools for kinematics or trajectory search. Some tools tested a complete solution. We found action-replay checks in 36 of 110 Dev runs and policy tests in 18 of 110 Policy runs.

In the landing task, Gemini 3.8 Flash reset the simulator and replayed its saved action sequence. Its script reported that the actions replayed correctly. The simulator, however, still returned \texttt{success=false} because the aircraft had not completed the required landing and stop. The official run therefore earned only partial credit. We use the simulator's success flag to count completed episodes below.

\subsubsection{Performance bottlenecks}
\label{sec:analysis_control_bottlenecks}
\begin{figure*}[t]
\centering
\includegraphics[width=\textwidth]{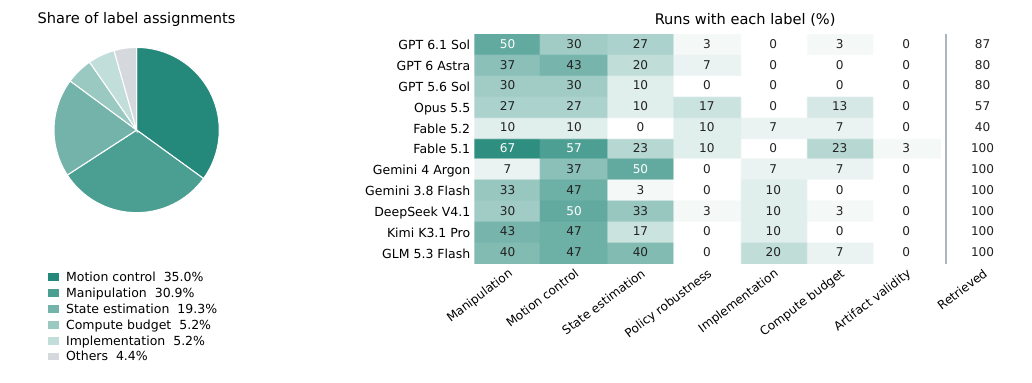}
\caption{\textbf{Recorded Control bottlenecks.} The pie chart shows each label's share of all annotations, with the remaining labels grouped under Others. The heatmap shows the percentage of each agent's 30 Control runs that received each label. Retrieved gives the percentage in which the search found a candidate passage. A run can have several labels, including obstacles the agent later resolved. Percentages are rounded, and all four heatmaps use the same 0--70\% color scale.}
\label{fig:bottlenecks_control}
\end{figure*}

\paragraph{Contact execution and state estimation constrain different control tasks.}
The leading labels are motion control in Online (37.3\% of runs), manipulation in Dev (54.5\%), and state estimation in Policy (34.5\%).
The most frequent label for Fable 5.1 is manipulation (66.7\% of its Control runs), while for Argon it is state estimation (50.0\%, \Cref{fig:bottlenecks_control}). Their cable-assembly runs illustrate the difference. When Fable sees the cable slip from the finger pads, it tries pushing it into the guide. Argon first rechecks the plug position in its wrist-camera images, then measures forces and pad loads as it attempts insertion.

\paragraph{Missing behavior and poor transfer need different explanations.}
A failed policy may be incomplete, or it may fail on conditions outside the development tests.
Fable 5.2's in-hand policy leaves two action plans empty, and both corresponding tests fail without acting. Better pose estimates alone cannot supply the missing actions.
Its suspended-load policy instead succeeds in all three development scenarios but scores 29.00 officially. The development runs confirm that the policy could deliver the load in the three tested scenarios. They leave open whether perception, control, or a transition between stages caused trouble in evaluation (\Cref{sec:analysis_control_findings}).

\subsubsection{Agent analysis}
\label{sec:analysis_control_agents}
\label{sec:analysis_control_profiles}
\begin{figure*}[t]
\centering
\includegraphics[width=\textwidth]{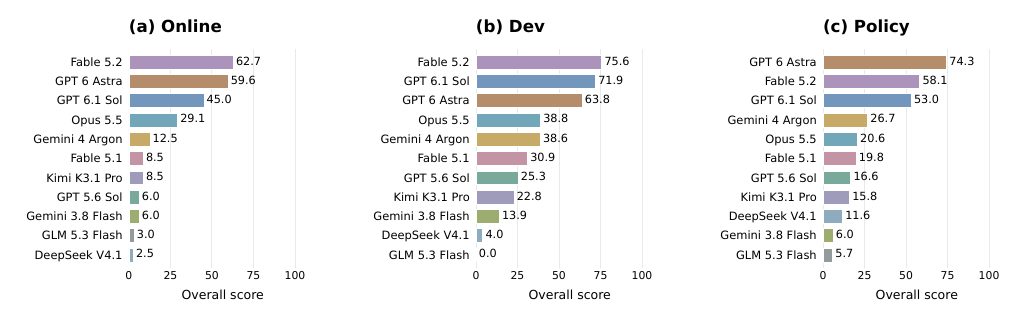}
\caption{\textbf{Overall rankings across Control task families.} The score combines task completion and action efficiency. Each family has different tasks and rules for executing the solution. Each panel ranks the agents on a 0--100 scale. We first average the two trials on each task, then give the five tasks equal weight. Each agent has the same color across panels.}
\label{fig:appendix_control_profiles}
\end{figure*}

We compare how each agent handles three different control requirements. In B-double docking (Online), it must steer two trailers through a single live episode. In aircraft landing (Dev), it can reset and test its action sequence, but that sequence must succeed on replay. In humanoid load passage (Policy), it must build a controller that can carry a box through different layouts.
\Cref{fig:appendix_control_profiles} gives each agent's mean across both trials and all five tasks in each family.

\paragraph{GPT 6.1 Sol.}
Sol first establishes completion, then tests whether it can make the solution faster or more robust.
In Online docking, camera-based pose estimates guide forward alignment and a reverse approach. Slowing near the target lets steering settle, and the session reaches the final hold within 19.18 minutes.
In Dev landing, an early successful sequence provides a fallback while approach, flare, and braking parameters are optimized. Sol reduces the sequence to 986 actions and replays the exact saved file from reset before finishing.
In Policy load passage, a faulty goal-color detector and missing success termination require repairs before speed improvements are useful. Sol then adds landmark corrections and clearance guards, checks all three layouts, and tests brightness and occlusion changes on saved frames.
Sol can compare action counts directly on the landing replay. For navigation it also has to check that the faster policy can still see the landmarks and clear the turn.

\paragraph{GPT 6 Astra.}
Astra rejects locally faster controllers when other layouts or execution conditions expose a failure.
In Online docking, an extra forward correction restores lane margin before a small reverse adjustment and final hold.
In Dev landing, flare, route, and braking changes reduce a successful sequence from 1,108 to 967 actions. Fresh-reset replays and shorter-prefix tests check that the saved sequence still completes the task.
In Policy load passage, hand centering helps two layouts but fails on a right turn. When Astra varies the timing, the faster controller also proves less reliable. It therefore uses the observed turn direction to choose between the faster and steadier controllers, then tests its choice with and without timing changes.

\paragraph{GPT 5.6 Sol.}
Sol improves individual motion phases without always completing the whole task.
In Online docking, repeated pose estimation and forward/reverse corrections eventually focus on the entrance post and rear-trailer angle. The final hold still fails to trigger success after 59.43 minutes.
In Dev landing, terrain and flight-response analysis support a revised approach, but the retained 914-action sequence stops after in-zone contact rather than a successful landing and stop. Sol keeps that partial result because the alternatives do worse. In an independent second trial, it does complete the landing and stop on a 1,106-action replay.
In Policy load passage, it corrects its reading of the corridor direction. The final candidate makes progress at the doorway, though the tests still do not confirm that it clears the corner.

\paragraph{Claude Opus 5.5.}
Opus uses explicit geometry to plan actions, but the resulting controller remains sensitive to state-estimation errors.
In Online docking, camera fitting and a kinematic model support a successful 854-action episode. The second trial becomes stuck after repeated maneuvers, showing that the same broad approach can still fail in another run.
In Dev landing, terrain and path tools guide speed and flare searches. Opus saves successful sequences separately and replays them before replacement, producing ten accepted candidates within 38.50 minutes.
The navigation policy proves harder to test. It uses inertial heading, integrates velocity to estimate position, and follows projected color features, but its position estimate drifts and it struggles to center the goal. Opus reports success on only one of the three most recent layout tests.
Repeated replay makes landing changes testable; accumulated state-estimation error makes the reusable navigation policy harder to validate.

\paragraph{Claude Fable 5.2.}
Fable changes its controller when observed motion contradicts the planning model.
In Online docking, the initial plan underestimates steering error. A forward straightening maneuver followed by a gentle reverse, checked through mirror images, completes the episode in 641 actions.
In Dev landing, it keeps an early successful sequence while testing routes, speed, flare, and rudder settings. Flight logs separate terrain-clearance errors from touchdown and ground-motion problems. Faster routes that lose clearance are rejected, and the selected sequence is replayed before packaging.
In Policy load passage, failed or oscillatory transitions motivate changes to braking, turn positions, and velocity limits. The final runner checks include successful right-turn and third-layout episodes of 730 and 531 actions.
The flight logs and navigation tests show why Fable replays the whole maneuver. Saving actions on the approach helps only if the controller can still make the next transition.

\paragraph{Claude Fable 5.1.}
Fable makes more effective use of failure feedback when it can reset and retest a controller.
In Online docking, Fable calibrates the cameras and tries a cascade controller. It then switches to model-predictive control and adds a penalty for coming too close to the entrance pillar. Six approaches still fail, and the session ends at 41.53 minutes.
In Dev landing, resets allow control-sign, flare, heading, and braking changes to be compared. Fable reverts a route that overshoots laterally and keeps a replayed 1,106-action sequence with a small margin beyond the shortest successful prefix.
In Policy load passage, it measures stopping distance, repairs stripe clustering, and restricts centering after an earlier change causes doorway failures. A slow final approach then succeeds on all three development layouts.
These cases illustrate the value of repeatable tests. In the live docking episode, an inaccurate clearance estimate changes the continuing state, making subsequent recovery harder.

\paragraph{Gemini 4 Argon.}
Argon's geometric analysis often delays the first complete control test.
In Online docking, camera overlays, articulation fitting, and clearance-aware planning precede the first forward action batch at about minute~32. It spends much of the remaining time refining the fit. Syntax errors and outdated state estimates then leave it unclear whether the final recovery maneuver actually ran.
In Dev landing, however, Argon uses control probes and trajectory logs to check braking and the required stationary period. Near the deadline it successfully replays a 1,023-action sequence from reset.
In Policy load passage, drift and goal-approach repairs follow a failed third-layout test. The first accepted policy arrives at 49.10 minutes, followed by file checks.
Detailed diagnosis helps explain the observed motion, but late execution leaves little time to repair integration errors or retest the complete controller.

\paragraph{Gemini 3.8 Flash.}
Flash sometimes treats a successful replay as evidence that the task itself succeeded.
In Online docking, it builds pose fitting and a kinematic optimizer, but deteriorating estimates and an invalid search state require further alignment attempts.
In Dev landing, its replay script prints a successful verification message while the returned task field is still \texttt{success=false}. The action sequence replays consistently, but the landing-and-stop task remains incomplete and receives only partial credit.
In Policy load passage, perception and heading tests are interrupted by an invalid action caused by NumPy scalar types. The baseline is not replaced until 58.95 minutes, leaving little time to check the revised policy.

\paragraph{DeepSeek V4.1 Flash 1017.}
DeepSeek detects control problems, but does not always turn that feedback into a successful recovery.
In Online docking, pose fitting stops following the moving vehicle. Visual interpretation and recovery maneuvers fail to restore progress, and the agent reports a jam before ending at 23.87 minutes.
In Dev landing, control probes and route searches reach contact but not full success. DeepSeek concludes that later checkpoints are unattainable and stops at 36.66 minutes. It had reached the ground, but its tests left open whether a different approach could reach the later checkpoints.
In Policy load passage, batching actions improves test throughput, and a repair removes a turn-alignment state that can wait indefinitely. One test succeeds in 855 actions. DeepSeek later claims that all layouts succeed, but the other recorded tests include failures.

\paragraph{Kimi K3.1 Pro.}
Kimi compares saved candidates carefully, but uncertain visual state makes the live episode harder than resettable development.
In Online docking, it repeatedly revises marker identities and trailer angles. Near the deadline it is still deciding which edge explains a mirror image, and the final stationary attempt does not establish success.
In Dev landing, it replaces an oscillatory speed loop with angle-of-attack regulation, then tunes glide, flare, and braking separately. After achieving full success, it retains the replayed 1,081-action sequence because later 1,090- and 1,083-action variants do not improve it.
In Policy load passage, visual corridor and goal centering reduce dependence on unreliable odometry. Faster motion is checked through repeated rollouts, and submitted files are compared with the selected version.
Kimi can use those repeated runs to compare policies from the same start. In live docking it has to act on an uncertain pose estimate, and each action changes the state it must handle next.

\begin{figure*}[t]
\centering
\includegraphics[width=\textwidth]{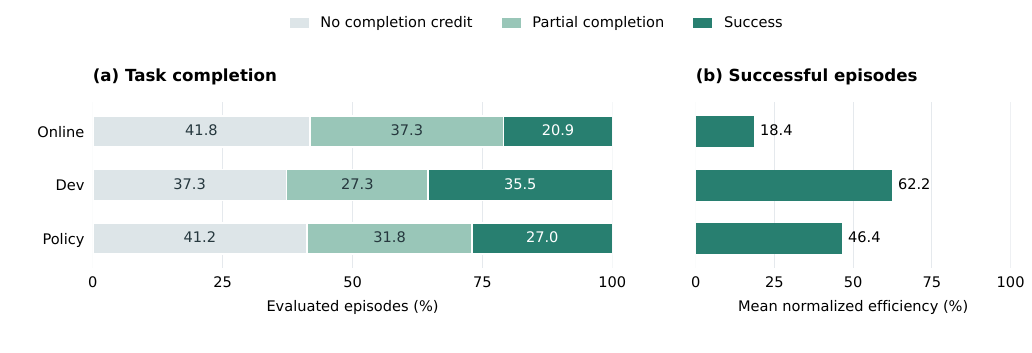}
\caption{\textbf{Task completion and action efficiency in Control.}
The left panel shows completion across 550 episodes from 330 runs. Each Online and Dev run contributes one episode and each Policy run contributes three. An episode earns partial credit when it receives a positive completion score without reaching the success condition. Within each family, agents, tasks, and trials have equal weight. The right panel shows mean normalized action efficiency for the 23 successful Online episodes, 39 Dev replays, and 89 Policy episodes. A value of 100\% earns the full efficiency bonus.}
\label{fig:control_completion_efficiency}
\end{figure*}

\paragraph{GLM 5.3 Flash.}
The reason GLM stops short of a complete test differs across its three runs.
Online docking ends at 18.21 minutes because of a recorded out-of-memory failure, after camera tools and pose-search repairs. This interrupts development before the controller can be fully assessed.
In Dev landing, missing initial observations and an orbiting path-following loop require repairs. Later flare and bank changes still leave the aircraft short of the target zone; the first acceptance arrives at 50.87 minutes.
In Policy load passage, GLM fixes action types, odometry initialization, and centering, but missing or buffered output prevents it from determining whether the final doorway change works.
The landing replay shows where the aircraft falls short. In navigation, the missing output leaves even the effect of the last edit unclear.

\subsubsection{Findings}
\label{sec:analysis_control_findings}

\Cref{fig:appendix_control_profiles} reports Online, Dev, and Policy performance.
The cases below explain why accurate feedback, complete action sequences, and testing across conditions all matter for control. Family-level ranks are compared in \Cref{sec:analysis_family_strengths}.

\paragraph{Task completion and action efficiency remain separate challenges.}
The 330 Control runs produced 550 scored episodes. Each Online run contributed one live episode, each Dev run one replay, and each Policy run three episodes on separate cases. Of the 110 Online episodes, 20.9\% reached the goal and another 37.3\% earned partial completion credit. The corresponding shares were 35.5\% and 27.3\% for the 110 Dev replays, and 27.0\% and 31.8\% for the 330 Policy episodes (\Cref{fig:control_completion_efficiency}).

Among episodes that reached the goal, mean action efficiency was 18.4\% in Online, 62.2\% in Dev, and 46.4\% in Policy, where 100\% earns the full efficiency bonus. Successful Online episodes thus earned less than a fifth of the available bonus on average. Each family uses different tasks, which limits what this comparison can tell us about the effect of resets or reusable policies.

\paragraph{Controllers need reliable feedback during and after docking.}
\label{sec:analysis_control_tools}
Visual feedback is useful when it yields state estimates that guide the next action.
In an Online docking example, Opus 5.5 fits landmarks and trailer corners in front and mirror views, then updates segmented driving commands. The episode succeeds after 854 actions and scores 69.37.
Astra's Policy docking controller similarly uses colored markers to estimate relative pose, alongside attitude, thruster, and contact feedback.
Although one rehearsal succeeds, the controller's diagnostic flags tracking problems at 15 sampled times. Astra then tests whether the connection will hold when thrust stops. The vehicle stays connected for ten seconds, and the submitted controller scores 93.94. The two checks answer different questions. One tests the pose estimates used to steer, while the other tests whether the docked vehicle stays in place.

\paragraph{Policies need complete behavior and testing across instances.}
\label{sec:analysis_control_policies}
Fable 5.2's in-hand policy completes one orientation in 255 actions. For the other two orientations, it selects empty plans and takes no action. Those branches are still empty in the final tests, and the submitted policy scores 6.67.
Its suspended-load policy has a different limitation. It succeeds on all three development scenarios in 1,547, 1,616, and 1,772 actions. Fable reruns the policy and checks that the submitted file matches the one it tested. Even so, the first trial scores only 29.00 on the evaluation cases, compared with 72.51 in the independent second trial. The in-hand tests pinpointed the missing actions. For the suspended load, the tests show that success on the development cases carried over poorly, but they do not identify which part of the controller failed.

\paragraph{Partial credit can come from the first stage alone.}
\label{sec:analysis_control_iteration}
Intermediate progress can receive credit while leaving the hardest transition unresolved.
In a two-door Control Development example, Astra's first trial retains a partial sequence for the first door and scores 5.00. The second trial traverses both doors and validates a 1,085-action sequence, scoring 71.06.
The second run completes the later stages that the first never reached. Since the two trials started independently, the scores compare two solutions at different stages of completion.

\paragraph{Online recovery must work within the continuing episode.}
Online Control requires recovery from the state that previous actions have created.
Opus 5.5's second trailer-docking trial repeatedly stalls while alternating forward, reverse, and steering commands. It ends after 3,171 actions with about 29 minutes still available, receives failure feedback, and scores zero. The first trial succeeds in 854 actions.
Time was still available in the failed run, but each attempt had to start from the position left by the previous maneuver. Without a reset, Opus could keep acting without getting the trailers any closer to the bay. The recorded attempts leave open whether another maneuver would have worked.

\subsection{Diagnosis}
\label{sec:analysis_diagnosis}

\subsubsection{Development strategies}
\label{sec:analysis_diagnosis_strategies}
\paragraph{Passive Diagnosis (Passive).}
Agents compare possible physical changes against the recorded motion.
In aircraft diagnosis, Fable 5.2 first develops a tracker and checks it on the original simulator's videos. Using local copies of the simulator, Fable tests separate rotor responses along with possible changes in inertia and drag. It compares each candidate's position and orientation errors over several time windows. Once it chooses a correction, it compares the candidate's trajectory with that of the updated simulator to check that the correction survived export.

\paragraph{Active Diagnosis (Active).}
Agents can choose new inputs to test their physical explanations.
For boat diagnosis, Astra combines passive motion, acceleration, opposing rudder inputs, and coasting to observe the response under different conditions. It recovers poses from these observations and fits candidate parameter changes.
Because errors in the recovered poses could affect the fit, Astra also compares the rendered images directly. Fable 5.2 runs into a different problem on the same task. Its broad parameter fit becomes singular, so it tries smaller subsets, chooses one model, and refines it against the images.

\paragraph{Automated Parameter Calibration (Calibration).}
Agents package experiment selection, measurement, and fitting into a reusable estimator.
For tray-and-ball calibration, Astra measures rotation from ball texture as well as position, then chooses inputs that separate bouncing, sliding, and rolling. Its estimator extends the probe when preliminary estimates indicate a difficult rolling regime.
Fable 5.2 instead uses a fixed probe with image tracking and parameter search in the same task.
In a separate balance-robot example, Fable improves rendered pose measurements and repairs a stopping rule that unnecessarily extends the experiment, enabling two-action rehearsals.

\subsubsection{Tool development}
\label{sec:analysis_diagnosis_tool_development}
\begin{figure}[t]
\centering
\includegraphics[width=\columnwidth]{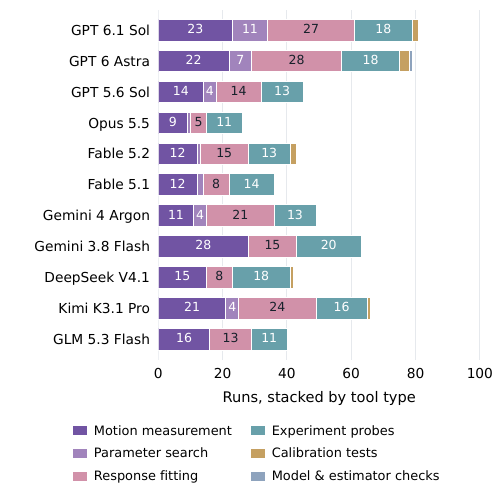}
\caption{\textbf{Tool development in Diagnosis.} Each segment counts the runs in which we found code that built or modified that type of tool. Each agent has 30 runs, and a run can count toward several tool types. Labels give counts of four or more.}
\label{fig:tool_development_diagnosis}
\end{figure}

Diagnosis tools connect observed motion to candidate physical explanations.
Motion measurement, response fitting, and experiment probes appear in 183, 178, and 165 of the 330 runs, respectively (\Cref{fig:tool_development_diagnosis}).
For GPT 6.1 Sol and Astra, response-fitting code appears in 27 and 28 of their 30 runs.
Explicit parameter-subset or grid-search tools are detected in 34 runs overall.
When a fit leaves several plausible parameter values, an agent can use a probe to find out which action would make their effects easier to tell apart.

GPT 6.1 Sol uses this approach to decide how many actions its balance-robot estimator needs.
It compares one-action and two-action probes by measuring how predicted image coordinates change under small parameter perturbations.
The two-action probe produces a stronger signal in the parameter direction that is hardest to distinguish.
Separate rehearsal scripts inspect uncertainty in the image fit and test a fallback estimator on locally chosen configurations.
The sensitivity calculation tells Sol which probe should be more informative. By running the estimator on chosen configurations, it can then check whether that advantage is visible in the estimates.

\subsubsection{Performance bottlenecks}
\label{sec:analysis_diagnosis_bottlenecks}
\begin{figure*}[t]
\centering
\includegraphics[width=\textwidth]{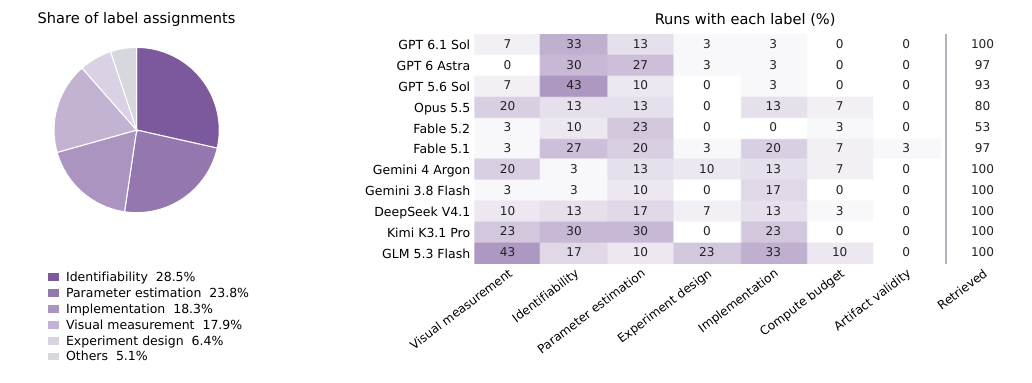}
\caption{\textbf{Recorded Diagnosis bottlenecks.} The pie chart shows each label's share of all annotations, with the remaining labels grouped under Others. The heatmap shows the percentage of each agent's 30 Diagnosis runs that received each label. Retrieved gives the percentage in which the search found a candidate passage. A run can have several labels, including obstacles the agent later resolved. Percentages are rounded, and all four heatmaps use the same 0--70\% color scale.}
\label{fig:bottlenecks_diagnosis}
\end{figure*}

\paragraph{Observation errors and parameter ambiguity are distinct obstacles.}
Identifiability is the leading label in Passive and Active (26.4\% and 14.5\% of runs), while parameter estimation leads in Calibration (32.7\%).
Astra's most frequent labels are identifiability (30.0\% of its Diagnosis runs) and parameter estimation (26.7\%). For GLM they are visual measurement (43.3\%) and implementation (33.3\%, \Cref{fig:bottlenecks_diagnosis}).
In the boat task, GLM initially reads a shift in the image as an increase in building size. Matching the images shows that the buildings have moved within the frame, so GLM revises its interpretation. On the same task, Astra finds a limit that better image matching cannot fix. Slightly different parameters produce identical floating-point inputs to the renderer at all 201 observed times, even though Astra's response score is 100.00.

\paragraph{Fixing execution does not ensure accurate estimation.}
A runnable estimator still needs informative experiments and reliable measurements.
Astra's tray-and-ball rehearsal first fails on an out-of-range parameter. Clipping optimizer candidates to valid bounds allows a later rehearsal to complete. Changing the input sequence then addresses a separate problem: distinguishing competing physical fits.
In Kimi's second run, checks at selected parameter extremes do not predict a poor fit at an intermediate setting. Wider image search and another refinement pass fail to fix it, so Kimi rejects the change.
Astra could test accuracy once its estimator ran within bounds. Kimi's estimator already ran, but testing an intermediate value exposed an error that the extreme values had missed.

\subsubsection{Agent analysis}
\label{sec:analysis_diagnosis_agents}
\begin{figure*}[t]
\centering
\includegraphics[width=\textwidth]{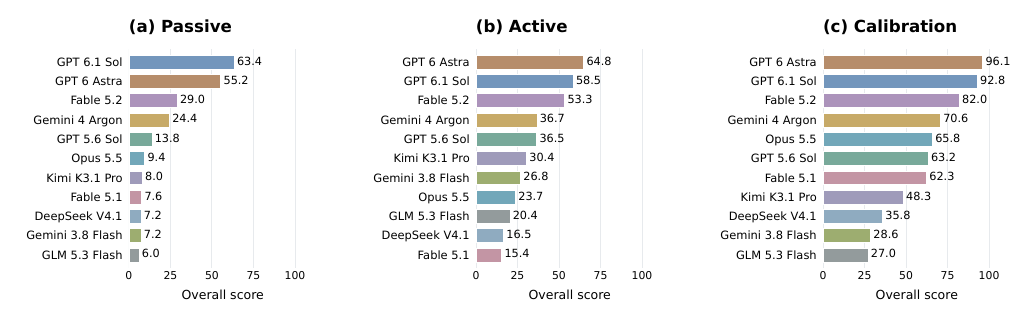}
\caption{\textbf{Overall rankings across Diagnosis task families.} Passive and Active score agreement with the target response. Calibration scores parameter accuracy and rewards efficient experiments. Each panel ranks the agents on a 0--100 scale. We first average the two trials on each task, then give the five tasks equal weight. Each agent has the same color across panels.}
\label{fig:appendix_diagnosis_profiles}
\end{figure*}

We compare aircraft diagnosis (Passive), powered-boat diagnosis (Active), and balance-robot calibration (Calibration).
The profiles examine how agents recover motion, choose physical explanations, and design informative experiments.
\Cref{fig:appendix_diagnosis_profiles} gives each agent's mean across both trials and all five tasks in each family. Calibration rewards accurate estimates and efficient use of target actions. The rehearsals described below use parameters chosen during development. Evaluation gives the estimator fresh instances with unknown values.

\paragraph{GPT 6.1 Sol.}
Sol checks its physical explanation over the full observed trajectory, then improves measurement precision to shorten calibration experiments.
In Passive diagnosis, feature matching recovers camera motion and narrows the search to motor response and thrust. Small coefficient changes alter post-impact motion, so Sol compares intermediate and settled frames across all three recordings before selecting the model.
In Active diagnosis, actuator telemetry helps separate unchanged actuation from changed force response. Direct render comparisons and agreement checks between the fast fitter and submitted Python model test the resulting correction.
On the balance robot, Sol tries to shorten an eight-action experiment, but its first two-action version gives less reliable estimates. It improves the image Jacobians and refines the fit against rendered views. The estimator can then use two actions with a third as a fallback.
These cases show why short experiments need precise measurements: small image errors can obscure parameter effects, while small parameter errors can substantially change later impacts.

\paragraph{GPT 6 Astra.}
Astra tests whether a residual comes from the physical model, visual measurement, or code.
In Passive diagnosis, it validates pose recovery on original recordings and compares several parameter changes. It keeps a simpler motor-response explanation when other fitted parameters return toward their original values, then checks impact and additional frames.
In Active diagnosis, passive motion, thrust, and rudder changes help separate mechanisms. Yet alternative coefficients produce identical rendering inputs within observation precision. Astra recognizes this remaining ambiguity and ends at 34.39 minutes after implementation and response checks.
In Calibration, improved image smoothing and nonlinear refinement reduce a 24-action design to two actions, followed by boundary and repeatability tests.
Both the boat and balance-robot examples depend on which parameter changes the camera can resolve. On the boat, two settings look identical. On the robot, a two-action probe makes even small image shifts important.

\paragraph{GPT 5.6 Sol.}
Sol's parameter search becomes easier to interpret when the unknown fields are specified.
In Passive diagnosis, visual trajectories and sensitivity fitting lead through several hypotheses, from aerodynamic moments to a small center-of-mass offset. The final choice better fits recovered motion and impact timing, but that fit does not independently establish the changed mechanism.
In Active diagnosis, acceleration, coasting, and alternating turns reveal residuals that lead to repeated changes in the parameter subset. A final joint fit replaces the sequential explanations, followed by implementation and stress checks.
For Calibration, Sol knows which parameters it needs to distinguish. It tests shorter prefixes of its probe, but they give too little information about one combination of parameters. It therefore keeps fifteen actions and repeats the rehearsals through the supplied interface.
Sensitivity analysis helps choose an informative probe, but unspecified changes remain ambiguous when several physical explanations fit the observations.

\paragraph{Claude Opus 5.5.}
Opus compares physical explanations carefully, but its diagnosis checks remain close to the motion used for fitting.
In Passive diagnosis, it tests thrust, center-of-mass, and drag changes. An unconstrained fit produces negative drag weights, requiring a new model. Later comparisons across time horizons reject variants that do not improve the fit, but attitude error remains when the session ends at 39.52 minutes.
In Active diagnosis, a narrow-window improvement worsens the full trajectory, prompting broader fitting. Its final report acknowledges that the result was not tested on new target action sequences.
In Calibration, Opus searches for more informative inputs and improves how it measures motion in the images. This lets it shorten the experiment from twenty actions to six. It rejects a five-action version because its test errors rise.
The rehearsals give Opus a direct comparison of probe lengths. In boat diagnosis it has no equivalent test on a new target maneuver, so it has less evidence about how well the fitted physics will generalize.

\paragraph{Claude Fable 5.2.}
Fable improves its measurements while narrowing the set of possible physical changes.
In Passive diagnosis, a tracker checked on original videos supports parameter-subset searches. Symmetric force changes cannot explain the observed roll, so Fable fits per-rotor response and checks longer windows and the submitted simulator.
In the second aircraft trial, however, some candidates that match the first part of the motion drift substantially later in the recording.
In Active diagnosis, a broad fit becomes singular. Comparisons of parameter pairs and triples instead identify a smaller model for direct image refinement.
In Calibration, better render-based pose estimates make a two-action experiment practical. Fable also repairs a stopping rule that keeps extending the probe despite a small residual.

\paragraph{Claude Fable 5.1.}
Fable's useful revisions often correct its diagnostic tools before changing the physical model.
In Passive diagnosis, an apparent torque pattern turns out to come from a sign error in its own mixer. After repair, longer-horizon comparisons guide model selection.
In Active diagnosis, water pixels dominate the image loss and corrupt pitch estimates. Restricting the region and reprocessing difficult frames improves the measurements, although fitting the same maneuver does not independently test new responses.
In Calibration, a sequence optimized using Fisher information performs worse on tested cases, as does an averaging refinement. Fable therefore restores the five-action estimator that performed better in rehearsal.

\paragraph{Gemini 4 Argon.}
Argon's detailed measurement work repeatedly postpones complete submission and testing.
In Passive diagnosis, it separates orientation-induced translation from force changes, screens parameter groups, and updates correspondences as trajectories diverge. A motor-response model is first accepted at 57.02 minutes.
In Active diagnosis, repeated building textures and a pose optimizer that fails to move complicate image measurement. Argon eventually switches to a trajectory-constrained physical fit, but submits the first accepted model only in the final moments.
In Calibration, Argon studies image quantization, computes image Jacobians, and checks how its depth and pose estimates affect one another. It packages a four-action estimator at 52.83 minutes and then rehearses it.
In all three runs, Argon spends much of the session understanding the measurement, leaving little time to test the completed program under other conditions.

\paragraph{Gemini 3.8 Flash.}
Flash develops visual measurements, but validates the resulting physical models unevenly across the three cases.
In Passive diagnosis, depth-assisted tracking is checked on original recordings before mass, motor, and drag searches. The initial baseline is replaced only at 59.01 minutes, leaving little time to test the final correction.
In Active diagnosis, fixed landmarks and actuator telemetry narrow the search to force response. Projected motion and rendered images provide more focused comparisons, though a small sampled image loss does not show that all remaining error is rendering noise.
In Calibration, line and color measurements require repairs for unsigned-integer subtraction and infeasible parameter proposals. Fifty-action rehearsals then complete without resets, and the session ends at 29.73 minutes.
These rehearsals show that the estimator runs. They give less evidence about how far Flash could shorten the probe.

\paragraph{DeepSeek V4.1 Flash 1017.}
DeepSeek's render-based searches are limited by measurement errors and the cost of its tests.
In Passive diagnosis, sparse render comparisons are supplemented with poses, but implausible estimates and a frame-indexing bug require repair. Different recordings favor different drag corrections, and later motion remains mismatched. DeepSeek twice finds that it has more time left than it thought, yet it ends the session at 27.93 minutes with the late-motion error unresolved.
In Active diagnosis, a renderer that exits when its input closes must be repaired. Disagreement between sparse-frame losses then prompts blurred comparisons and larger frame samples, but the final model is still checked only on those observations.
In Calibration, long renders and contention delay the first accepted estimator to 31.81 minutes. Further fitting improves the estimates on one difficult rehearsal case, though it also increases runtime.
Lower local image error is useful feedback, but does not by itself establish which physical mechanism changed.

\paragraph{Kimi K3.1 Pro.}
Kimi rejects extra physical changes when they do not improve the observed response.
In Passive diagnosis, an unconstrained inertia fit violates physical validity. Kimi refits with constraints and checks separately extracted frames, but retains a pre-contact model after a broader search fails to improve both early and post-impact motion. The submitted simulator passes its interface check, but its late collision still differs from the recording.
In Active diagnosis, restoring the original rudder arm improves every sampled later frame, so Kimi removes that proposed change and retains a smaller force-response correction.
In Calibration, comparisons of wall, stripe, and vanishing-point measurements guide bias correction. Eighteen actions are retained because shorter prefixes worsen the balance among parameter errors.
Kimi can reject changes that make the visible fit worse. The remaining measurement bias and sensitivity to contact make it harder to tell which physical parameters would reproduce the whole motion.

\paragraph{GLM 5.3 Flash.}
GLM often optimizes measurements that remain biased or incomplete.
In Passive diagnosis, stale pose files trigger fitting prematurely. Recovered poses mainly cover early motion, and several fitted parameters hit their bounds. Although GLM considers measurement bias, later iterations mainly change the parameter subset or expand bounds; the first acceptance arrives at 42.04 minutes.
In Active diagnosis, a checked fast simulator and blurred image search make fitting tractable, but the fit reaches a local optimum on the same images used for tuning. That leaves the proposed physical change untested on a new maneuver.
In Calibration, line measurements require shape and alignment repairs. Revised fits improve some fields while inertia remains biased toward a boundary. GLM ends at 45.03 minutes despite describing only a few minutes as remaining.
In these runs, GLM often responds to a persistent error by changing the search. When the pose or line measurements are biased, even a faster search can favor the wrong parameter values.

\subsubsection{Findings}
\label{sec:analysis_diagnosis_findings}
\begin{figure}[t]
\centering
\includegraphics[width=\columnwidth]{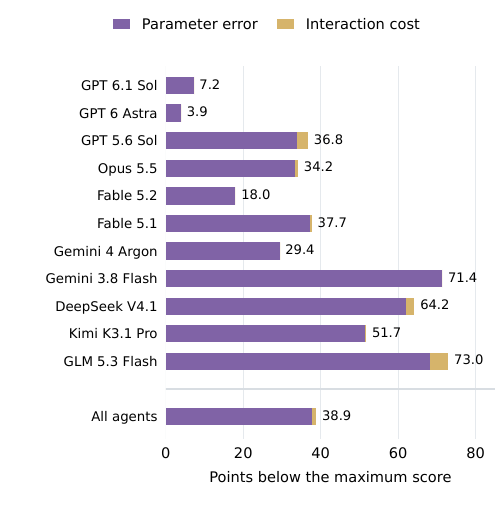}
\caption{\textbf{Sources of lost score in Calibration.}
For parameter accuracy $A$ and interaction efficiency $E$, the two terms are $100(1-A)$ and $40A(1-E)$. Together they equal $100-S$, where $S$ is the official instance score. Bars average five instances per run, two trials per task, and five tasks per agent. Numbers show total lost points; the final row averages all eleven agents.}
\label{fig:calibration_score_losses}
\end{figure}

\paragraph{Agents score highest when the parameters to estimate are specified.}
All eleven systems obtain their highest Diagnosis mean on Calibration (\Cref{fig:appendix_diagnosis_profiles}).
The all-agent means are 21.02 for Passive, 34.82 for Active, and 61.14 for Calibration.
Fable 5.2 scores 29.01, 53.34, and 82.01, respectively; Opus scores 9.43 on Passive and 65.82 on Calibration.
On the same evaluation sequences, the unmodified simulators score 4.76 on average in Passive and 5.74 in Active (\Cref{eq:appendix_diagnosis_response}).
Across the eleven systems, the mean gain over the unmodified simulators is 16.3 points in Passive and 29.1 points in Active.
In Calibration, agents know which parameters to estimate. In Passive and Active, they must also discover what changed. Agents score lower on these broader tasks, though the families also differ in their physical systems and scoring rules. The comparisons cannot isolate the effect of naming the parameters or of letting the agent interact with the target.

\paragraph{Parameter accuracy accounts for most of the Calibration score loss.}
Across 110 Calibration runs (550 instances), the mean score was 61.14. Parameter accuracy accounts for 37.78 lost points on average and interaction cost for 1.08 (\Cref{fig:calibration_score_losses}).
For accuracy $A$ and efficiency $E$, these losses are $100(1-A)$ and $40A(1-E)$, respectively.
Four instances ended in a program error and received $A=0$, so their full loss falls in the accuracy term.

Estimation error accounts for more lost points than interaction cost for every agent. Even GLM, which loses the most to interaction cost, loses 4.87 points that way and 68.11 to inaccurate estimates. Shortening the experiments alone would therefore recover few points at the agents' current accuracy. The examples below show why choosing informative actions and measuring their effects can matter more.

\paragraph{Short motion fits can hide an incorrect model.}
Fable 5.2's two aircraft-diagnosis trials illustrate what different checks can establish about a fitted simulator. In the first trial, comparisons among parameter subsets favored a compact actuator correction. Before submitting it, Fable verified that the exported simulator reproduced the selected candidate's trajectory to within $5\times10^{-11}$. That submission scored 94.26.

In the second trial, Fable varied drag locations, force weights, and inertia to fit motion recovered from the public recordings. It measured residuals by combining position and orientation error, with rotation scaled by $0.3\,\mathrm{m/rad}$. One candidate fit a short interval with a residual of 1.46\,mm. For a later candidate, extending the test horizon on one sequence increased the residual from 4.7 to 195.4\,mm. The short test therefore hid an error that grew over time. The candidate with this large residual was an intermediate version. Fable ultimately submitted a different model, which scored 3.67.

\paragraph{Experiments must distinguish competing physical explanations.}
An informative experiment should separate physical effects that look similar in the available observations.
In Active boat diagnosis, Astra combines passive motion, acceleration, opposing rudder inputs, and coasting. It moves from recovered-pose fitting to direct render comparisons to check whether physical parameters are compensating for measurement errors. The official score is 100.00, yet alternative parameters still produce identical floating-point rendering inputs at all 201 observed times. Thus, accurate response prediction does not guarantee a unique parameter estimate.
Astra also ran 1,015 other control sequences locally. These tests checked that the outputs stayed finite and the states stayed within bounds. There were no target responses for those sequences, so they could not resolve the parameter ambiguity.

Tray-and-ball calibration shows how experiment design can improve the available evidence. Astra measures rotation from ball texture as well as position, then varies inputs to separate bouncing, sliding, and rolling. Fable 5.2 also tracks the ball and searches over parameters, but it uses a fixed 40-action sequence and its estimates still differ from the chosen values in development. Astra scores 92.18 and Fable scores 50.97. Because the agents also measure and fit the motion differently, experiment length alone cannot explain the gap.

On the balance robot, Fable's estimator recovers the chosen parameters closely in two rehearsals with just two target actions apiece and no resets. It can continue searching its local model without taking another target action. The submitted estimator scores 99.76, illustrating how much a short experiment can reveal when its observations distinguish the parameters.

\subsection{Overall analysis}
\label{sec:analysis_cross_category}
\label{sec:analysis_overall}

\subsubsection{Agent analysis}
\label{sec:analysis_overall_agents}
We compare each agent's scores with those of the other ten in the same category or task family. Tied agents share a rank. These comparisons matter because the same numerical score can correspond to different physical errors across families. Table~1 in the main paper gives the category means, and \Cref{sec:appendix_score_uncertainty} reports their uncertainty. The examples below draw on the development traces in \Cref{sec:analysis_reconstruction_agents,sec:analysis_simulation_agents,sec:analysis_control_agents,sec:analysis_diagnosis_agents}.

\paragraph{GPT 6.1 Sol.}
Sol ranks second in Reconstruction, Simulation, and Diagnosis and third in Control. It leads Interaction (60.25) and Passive (63.36), while it ranks third on Online (45.03) and Policy (53.01). Across these tasks, Sol often checks a fit against the program it plans to submit. For example, rendering the fitted horse rig in Blender reveals that an animation slot has not been assigned. When fitting gyro motion, Sol sets aside part of the recording and finds that simpler damping predicts that interval better. It also tests whether a working solution can use fewer actions. It shortens a landing to 986 actions and replays the sequence from reset. Better image measurements let its balance estimator use two actions with a third as a fallback. Other tasks leave a harder choice. A friction setting that improves one shape can hurt another, and a faster navigation policy still needs reliable perception and enough clearance to turn.

\paragraph{GPT 6 Astra.}
Astra has the highest mean in all four categories. It also leads Policy (74.33) and Calibration (96.07), while its lowest family rank is third in Dev (63.81). In the runs we inspected, Astra often changes what it tests after finding a defect. A continuity check on reconstructed motion catches nearly duplicate timestamps that image fitting missed. In Simulation, it checks the gyro solver against an independent calculation before comparing physical models. For navigation, centering the hands helps on two layouts but fails on a right turn, so Astra chooses controllers by turn direction and tests how they handle changes in timing. Boat diagnosis exposes a limit to further testing on the same images. Different coefficients produce identical inputs to the renderer at the observed times, so those images cannot distinguish them.

\paragraph{GPT 5.6 Sol.}
GPT 5.6 Sol ranks fifth in Diagnosis, its best category rank, and seventh in Control, where its Online mean is 6.00. Within Reconstruction it ranks fourth on Dynamic (56.34) but eighth on both Static (34.82) and Spec (69.09). Sol often compares alternatives before deciding whether to keep a change.
For example, Sol reverses geometry edits that worsen the rendered fit and uses sensitivity analysis to select a fifteen-action calibration experiment. In the gyro run, however, it discovers late that the fitted inertia is invalid and that the motion measurements depend on its own simulator. Several explanations in aircraft diagnosis also fit the recovered motion, making the physical change hard to identify. Its two landing trials show why the final check matters. One reaches the ground but misses the required stop, while the other succeeds on replay in 1,106 actions.

\paragraph{Claude Opus 5.5.}
Opus ranks fourth in Simulation and Control, supported by fourth-place Interaction (37.42), Evolution (30.79), Online (29.13), and Dev (38.78). Active diagnosis is a relative weakness (23.73, eighth), despite fifth-place Calibration (65.82).
Opus uses compact models and explicit comparisons to decide what to revise.
Horse reconstruction separates texture experiments from deformation checks, and tire-history fitting rejects added terms with little measured benefit.
The limits appear when the tested conditions are too narrow. A geometric trailer planner succeeds in one trial but becomes stuck in the other. Boat diagnosis is checked on the same maneuver used for fitting, and the agent acknowledges the missing independent target test.
Six-action calibration rehearsals provide a more direct check of the estimator.
For both the trailer planner and the repaired boat model, the open question is how well a solution tested on one maneuver will work on the next.

\paragraph{Claude Fable 5.2.}
Fable 5.2 ranks second in Control, its best category. It leads Online (62.73) and Dev (75.62) and ranks second in Policy (58.15). It also ranks second on Evolution (49.17). On Intrinsic it ranks third, though its mean of 31.03 is well below the two leaders.
Fable often improves a solution by correcting the development process itself.
It repairs a lighting mismatch between fitted and exported scenes, replaces ten competing GPU rollouts with serial tests, and recovers from a faulty trailer plan using a forward correction and visually checked reverse. Better pose fitting and a repaired stopping rule also enable two-action calibration rehearsals.
Aircraft diagnosis shows why better checks can still leave an error. In the first trial Fable found a model that scored well, but in the second trial some candidates matched the beginning of the motion and then drifted. The longer comparison exposed an error the short fit had missed.

\paragraph{Claude Fable 5.1.}
Fable 5.1 ranks fifth in Simulation, its best category. Within Simulation, it places fifth on Interaction (34.56) but ninth on Evolution (23.48). It ranks sixth on Dev (30.91) and eighth in Diagnosis, where it places last on Active (15.43).
Fable lets measured results overrule a plausible repair or analytic design.
It rejects a segmentation change that worsens image quality and restores a five-action calibration estimator after supposedly improved experiment designs perform worse.
However, repairing a local defect does not always solve the remaining task. Fixing a gyro rollout hang leaves drift, and redesigning a live trailer controller still leads to entrance collisions. Resettable landing development is more successful, producing a replayed 1,106-action sequence.
Unlike landing, live docking offered no reset, so each attempt to correct a clearance error had to start from the position left by the previous attempt.

\paragraph{Gemini 4 Argon.}
Argon ranks fourth in Reconstruction and Diagnosis but eighth in Simulation. Spec (76.30) and Intrinsic (18.19) both rank fourth, whereas Evolution is last at 13.46, so the category rank conceals a wide difference between its family ranks.
Argon builds detailed geometric and physical tools, but often reaches a complete submission late.
Its gyro model is first accepted at 54.83 minutes, and extensive visual analysis precedes late diagnosis submissions. In live docking, the first action batch occurs around minute~32; syntax and state-synchronization errors then interrupt final recovery attempts.
Horse reconstruction similarly continues after the sole accepted package, but later edits encounter a file-inventory failure.
These cases leave little time to validate the final executable. The tire run ended much earlier for a different reason. The process ran out of memory at 5.22 minutes, before Argon could replace its baseline.

\paragraph{Gemini 3.8 Flash.}
Flash ranks seventh in Evolution (26.22) and Active (26.77), its best family rankings, and tenth in Policy (6.00) and Calibration (28.60). Across categories it ranks ninth in Simulation, Control, and Diagnosis, and tenth in Reconstruction. Several of its development checks capture only part of what the task requires. In the landing task, for example, Flash's replay checker reports success even though the simulator's task-success flag remains false. In moving-block reconstruction, it obtains a closer fit for geometry than for appearance. In tire simulation, it corrects the time axis and background template used for fitting, leaving response accuracy to be tested separately. Its balance estimator completes fifty-action rehearsals, though subsequent revisions do little to shorten the probe.

\paragraph{DeepSeek V4.1 Flash 1017.}
DeepSeek ranks ninth in Reconstruction and tenth in the other categories. Its best family ranks are eighth on Intrinsic (10.66) and Evolution (23.60). Control poses particular difficulty. DeepSeek ranks last on Online (2.50) and tenth on Dev (4.00).
DeepSeek develops and repairs numerical tools, but reliable measurements do not consistently lead to complete solutions.
Tabletop fitting first requires camera and rasterizer repairs; tire-history fitting needs a corrected camera assignment and removal of a stale search job. During live docking, pose fitting loses the moving vehicle and later maneuvers do not restore control.
Time estimates also affect development: aircraft diagnosis ends at 27.93 minutes with a known late-motion error after repeated underestimates of the remaining budget.
Its calibration fit does improve in development, and one navigation rollout succeeds. For navigation, however, the other layouts still reveal problems, so the successful rollout gives only part of the picture.

\paragraph{Kimi K3.1 Pro.}
Kimi's clearest relative family strength is Evolution (30.03, fifth), followed by Spec (70.85) and Active (30.40), both sixth. Intrinsic is substantially weaker (8.95, tenth); Control is its lowest category position (eighth), compared with seventh in the other three.
Kimi protects tested candidates and rejects changes that perform worse.
It rolls back a material edit, keeps a replayed 1,081-action landing sequence, and removes an unsupported rudder-arm change after later-frame comparisons improve without it.
In tire simulation, Kimi can test a candidate on demonstrations left out of the fit and check that the submitted implementation gives the same results. In the cloth task, however, a line search stalls despite the derivative checks. Live docking poses a similar difficulty for model selection because uncertain markers leave the trailer angle hard to read in the mirror. In both cases Kimi can keep a fallback, but it has less evidence about which revision would work better.

\paragraph{GLM 5.3 Flash.}
GLM ranks last in all four categories. Its best family rank is ninth on Active (20.39). It averages zero on Dev, and even its mean of 60.19 on Spec places last among agents on that family.
GLM repeatedly encounters disagreement between measurements, intermediate files, and the program being tested.
Its camera projections disagree with the rendered views, its gyro fitter reads an outdated simulator, and its contact solver encounters errors while assembling a matrix. In navigation, missing test output leaves a late correction to the doorway maneuver unverified. In Diagnosis, further fitting still leaves some parameters at their bounds or systematically biased.
GLM does reject some worsening skinning and tire-model variants, but these choices help only when the comparison is trustworthy.
In live docking, however, the process ran out of memory at 18.21 minutes, too early to assess the full controller.

\subsubsection{Findings}
\label{sec:analysis_overall_findings}

\paragraph{Performance varies across task families within each category.}
\label{sec:analysis_family_strengths}
The order of two agents can reverse within a single category. In Reconstruction, for example, GPT 5.6 Sol ranks fourth on Dynamic but eighth on both Static and Spec. Opus leads Sol on Static (45.84 versus 34.82) and Spec (74.15 versus 69.09), but Sol leads Opus on Dynamic (56.34 versus 48.61). Both trials give the same ordering within each family, and it holds even when we drop any one task from the family mean. Sol also leads on four of the five Dynamic tasks.
Using the permutation test in \Cref{sec:appendix_score_uncertainty}, we obtain $p=0.048$ for Static, $0.048$ for Dynamic, and $0.010$ for Spec.
In Simulation, GPT 6.1 Sol has a higher observed mean than Fable 5.2 on Interaction (60.25 versus 53.27), but Fable has a higher mean on Evolution (49.17 versus 47.00).

In Control, the highest-scoring agent changes with what it must deliver. Fable leads Online (62.73), where it steers through a continuing episode, and Dev (75.62), where it submits a fixed action sequence. Policy requires a controller that works across instances. Here Astra leads with 74.33, compared with 58.15 for Fable.
In Diagnosis, GPT 6.1 Sol leads Passive at 63.36, whereas Astra leads Active and Calibration at 64.83 and 96.07.
These Simulation, Control, and Diagnosis comparisons involve the three leading agents. At the observed level of trial variation, the tests leave their ordering uncertain ($p\geq0.07$ in each comparison, \Cref{sec:appendix_score_uncertainty}). The Reconstruction reversal is clearer. Taken together, the results explain why we use three task families per capability. A category average alone cannot tell us whether an agent handles static geometry and motion equally well, for example, or whether it can turn a successful maneuver into a reusable policy (\Cref{fig:appendix_reconstruction_profiles,fig:appendix_simulation_profiles,fig:appendix_control_profiles,fig:appendix_diagnosis_profiles}).

\paragraph{Tools help when reliable measurements guide decisions.}
\Cref{fig:tool_development_reconstruction,fig:tool_development_simulation,fig:tool_development_control,fig:tool_development_diagnosis} show how tool development differs across the four capabilities.
In an Online docking run, Opus wrote scripts to estimate trailer poses from front and mirror images. It used those estimates to choose driving commands, which the supplied simulator then executed. The episode succeeded in 854 actions. Counting script and simulator calls together would hide which part of the work Opus contributed.
In Reconstruction, the question is whether the measurement used for fitting agrees with the renderer. Astra checks its fit in the supplied renderer and lowers its local photometric loss from 0.02457 to 0.02007. GLM also writes fitting tools, but its projections still disagree with the rendered views at submission. Astra scores 98.93 and GLM scores 23.68, though other differences between the runs may contribute to the gap.

A development check can pass even when the submitted solution scores poorly. In its second chain-interaction run, DeepSeek returned finite outputs on the public motions and four stress tests, yet its official score was zero. Fable's suspended-load policy passed every development scenario and scored 29.00 on the evaluation cases.

The boat diagnosis illustrates a different limit. Astra earned 100.00 for predicting the response, yet slightly different parameter values produced identical rendering inputs at all 201 observed times. The observed motion was therefore consistent with more than one parameter setting.

\paragraph{Later revisions are not always better.}
\label{sec:analysis_iteration}
Checking a revision can tell an agent whether to keep it. In Spec, Astra repairs nonmanifold edges in the horse's body, hair, and eyes, then verifies that none remain in the exported parts. It also checks the motion at 241 times and confirms that the submitted geometry and animation match the tested version. The asset scores 99.29, though the evaluation does not isolate how many points the repair contributed.
A check can also give an agent a reason to undo an edit. In its second Static run, Kimi tries a new material, but the six-view RGB error rises from 4.7068 to 4.7117. It restores the previous scene, which scores 82.28. In the second tray-and-ball run, wider image search and extra refinement still give a poor fit, so Kimi retains its accepted estimator, which scores 44.99.

A change can also help one motion while harming another. In its second cloth/object run, Astra compares simulated object motion with poses recovered from public videos. An alternative contact law reduces mean position error from 8.81 to 7.99\,mm on one ellipsoid motion but raises it from 13.40 to 27.88\,mm on another. Astra retains the earlier law, checks the submitted source hash, and scores 80.79. Astra had already used derivative checks and friction fitting in the independent first trial, which scored 34.83. Their introduction therefore cannot explain the higher second-trial score.
In Dev, Astra similarly rejects a failed box-lifting revision and replays the retained 593-action file from reset. Success persists through an extra one-second hold, and the official score is 73.49.

Submission and action counts alone reveal little about progress. In DeepSeek's second chain-interaction run, the last three of six accepted submissions had identical hashes. In Online docking, Opus reached the goal after 854 actions in one trial, while the other ended in failure after 3,171 actions.

\clearpage
\begingroup
\setlength{\intextsep}{5pt plus 1pt minus 1pt}
\section{Human Preference Study}
\label{sec:appendix_human_preference}

When \benchmark{} gives one output a higher score than another, do people also judge it closer to the reference? We studied Reconstruction and Simulation because participants could compare the outputs visually. Control and Diagnosis also depend on measurements such as action counts and parameter errors that a viewer cannot reliably judge from the images alone.

\paragraph{Questionnaire design.}
All 22 participants knew that the study evaluated coding agents and agreed to take part. We did not seek institutional ethics review because the questionnaires asked only for judgments of scene outputs. Each participant completed three questionnaires covering all 30 tasks, giving 1,980 judgments. For each task, we selected 22 pairs without consulting scores and included outputs from both trials. Each agent faced four different opponents, and each pair appeared in three questionnaires.

Participants saw the public reference and two anonymous outputs (\Cref{fig:human_preference_interface}). They chose the output that looked closer to the reference, or indicated that the two looked about equal or that they could not judge. We hid the scores and randomized both the question order and which output appeared as A or B.

\begin{figure}[!ht]
\centering
\includegraphics[width=\linewidth]{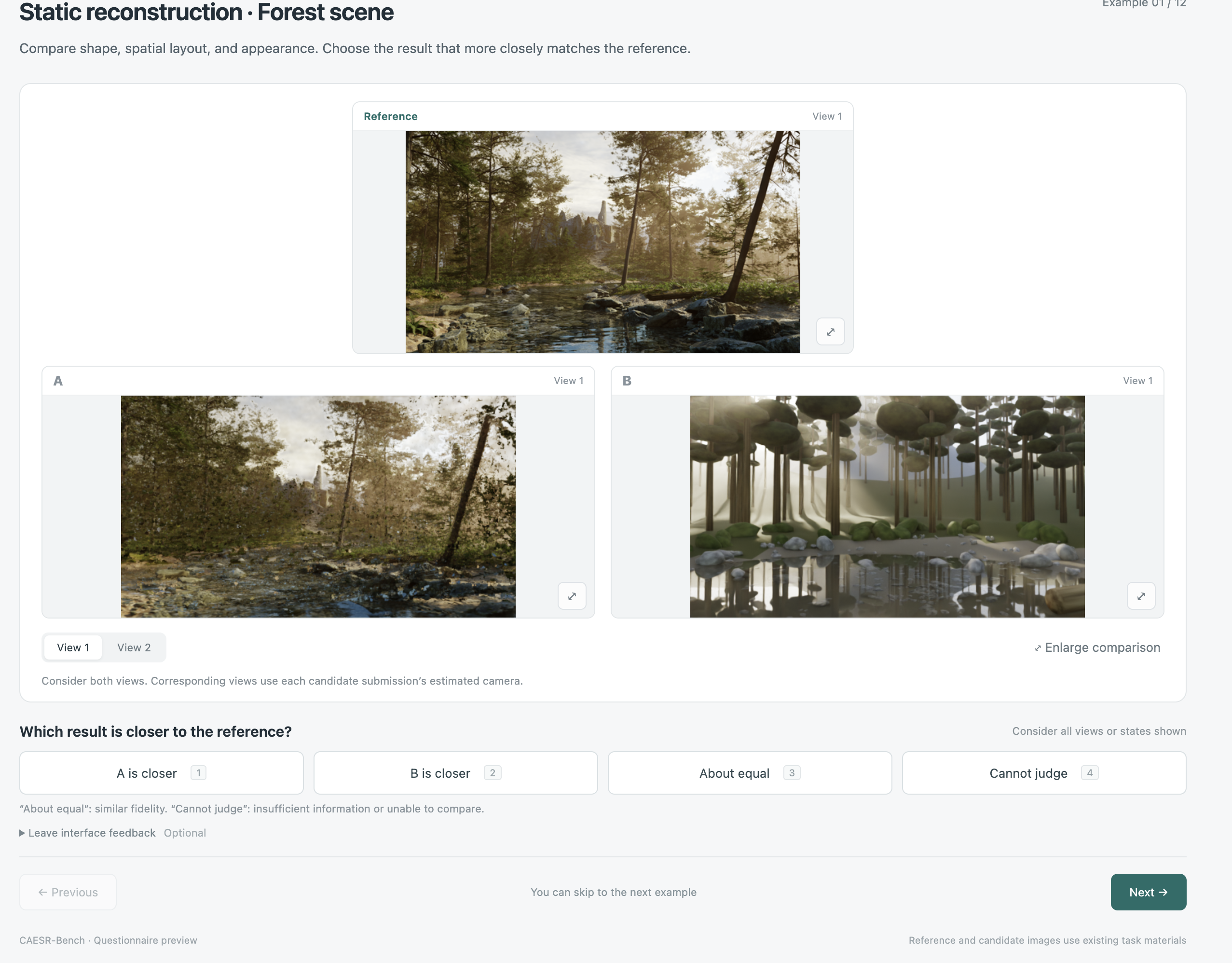}
\caption{\textbf{Preview of the human preference questionnaire interface.}
A reference is shown above two anonymous candidate outputs. Participants can
switch views, enlarge the comparison, and select A, B, about equal, or cannot judge.}
\label{fig:human_preference_interface}
\end{figure}

\paragraph{Comparison with benchmark scores.}
For \Cref{fig:human_preference_score}, we calculated each agent's preference share per task, counting ties as half a win and excluding unsure responses. We compared this share with the agent's mean score over both trials, weighting tasks equally within each category.

To measure agreement on individual pairs, we considered judgments in which the participant chose one output and the two official scores differed. In every family studied, most of these judgments favored the higher-scoring output (\Cref{tab:human_preference_alignment}). Overall agreement was similar in Reconstruction and Simulation. Within Reconstruction, agreement was lower for Spec than for Static or Dynamic. Within Simulation, it was lower for Intrinsic than for Interaction or Evolution.

\begin{figure}[!ht]
\centering
\includegraphics[width=\linewidth]{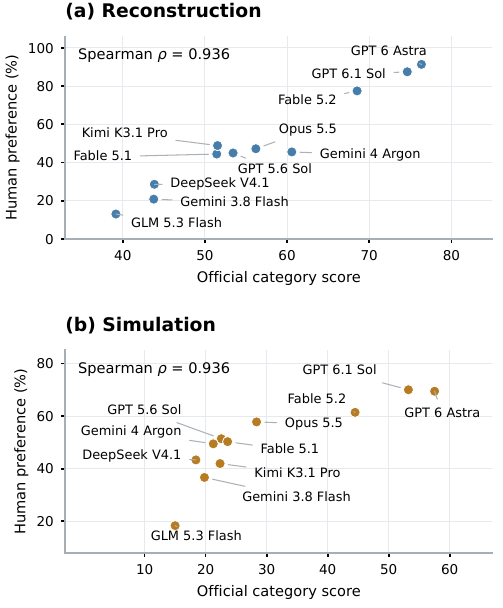}
\caption{\textbf{Human preference and official benchmark scores.}
Each point represents one agent, with equal weight for each of the fifteen
tasks. Axis ranges differ between panels.}
\label{fig:human_preference_score}
\end{figure}

\begin{table}[!htb]
\centering
\small
\setlength{\tabcolsep}{2.5pt}
\renewcommand{\arraystretch}{0.9}
\caption{\textbf{How often participants chose the higher-scoring output.} Each family had 330 judgments. The count shows votes for the higher-scoring output over all eligible votes. A vote is eligible when the participant chose A or B and the two displayed runs had different official scores.}
\label{tab:human_preference_alignment}
\begin{tabular}{@{}llrr@{}}
\toprule
Category & Task family & Higher / eligible & Agreement (\%) \\
\midrule
Reconstruction & Static & 278/322 & 86.3 \\
 & Dynamic & 265/307 & 86.3 \\
 & Spec & 234/296 & 79.1 \\
 & \textbf{Overall} & \textbf{777/925} & \textbf{84.0} \\
\midrule
Simulation & Intrinsic & 181/223 & 81.2 \\
 & Interaction & 174/198 & 87.9 \\
 & Evolution & 128/150 & 85.3 \\
 & \textbf{Overall} & \textbf{483/571} & \textbf{84.6} \\
\bottomrule
\end{tabular}
\end{table}

\endgroup

\clearpage
\section{Visual Comparisons}
\label{sec:appendix-visualizations}

\begin{figure*}[p]
\centering
\includegraphics[width=\linewidth]{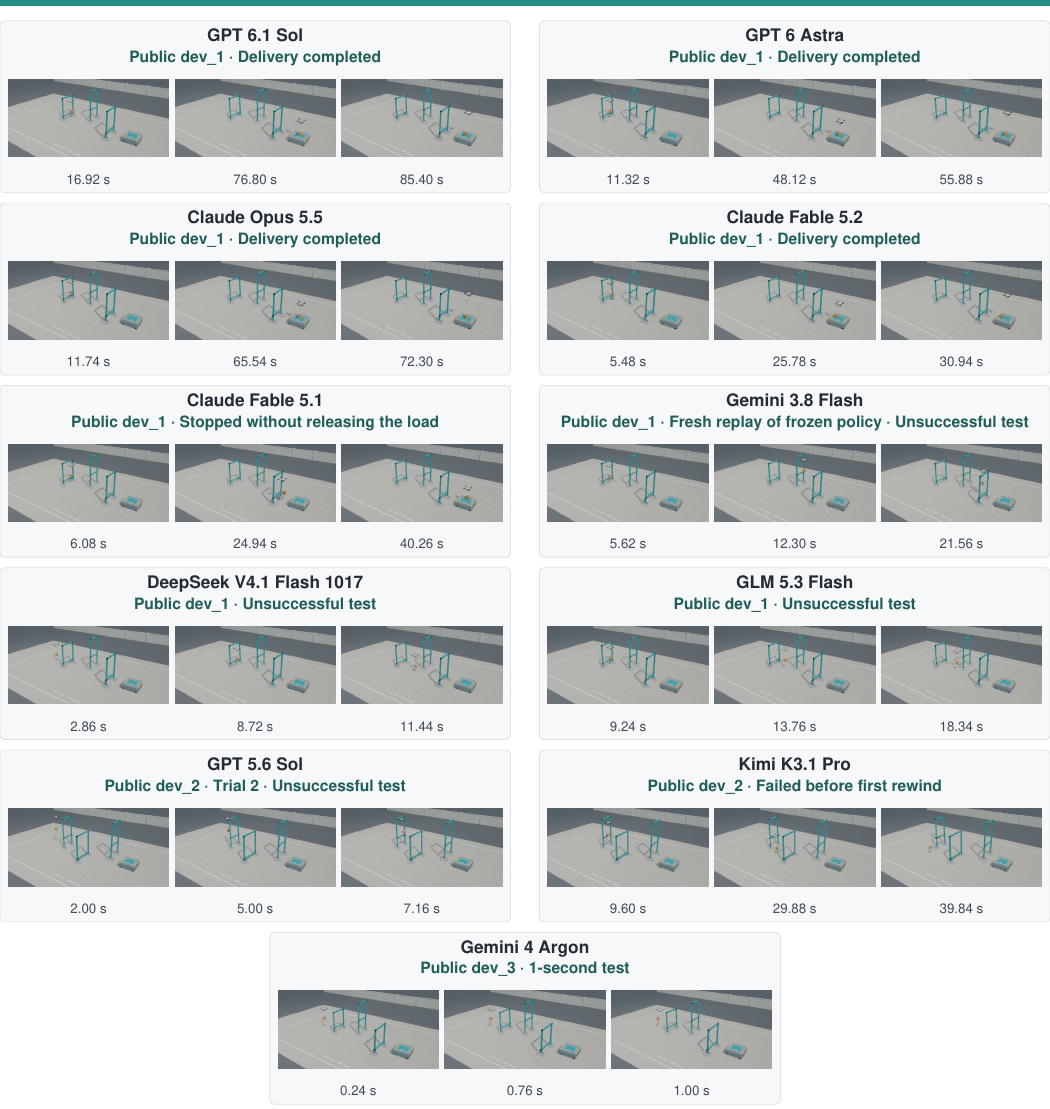}
\caption{\textbf{Policy-based Control: slung-load delivery.} Panels are grouped by public development case and share an external camera. Times below each frame refer to that episode. The recordings show policies from the first trial, except GPT~5.6~Sol (second trial). For Gemini~3.8~Flash, we replayed the frozen first-trial policy using the original public observation interface. The final panel shows Gemini~4~Argon\textquotesingle s one-second test.}
\label{fig:visual-policy}
\end{figure*}

The figures show outputs from the first trial. The one exception is the Policy example for GPT~5.6~Sol, which comes from its second trial (\Cref{fig:visual-policy}).

\subsection{Reconstruction}
\begin{figure*}[!b]
\centering
\includegraphics[width=\linewidth]{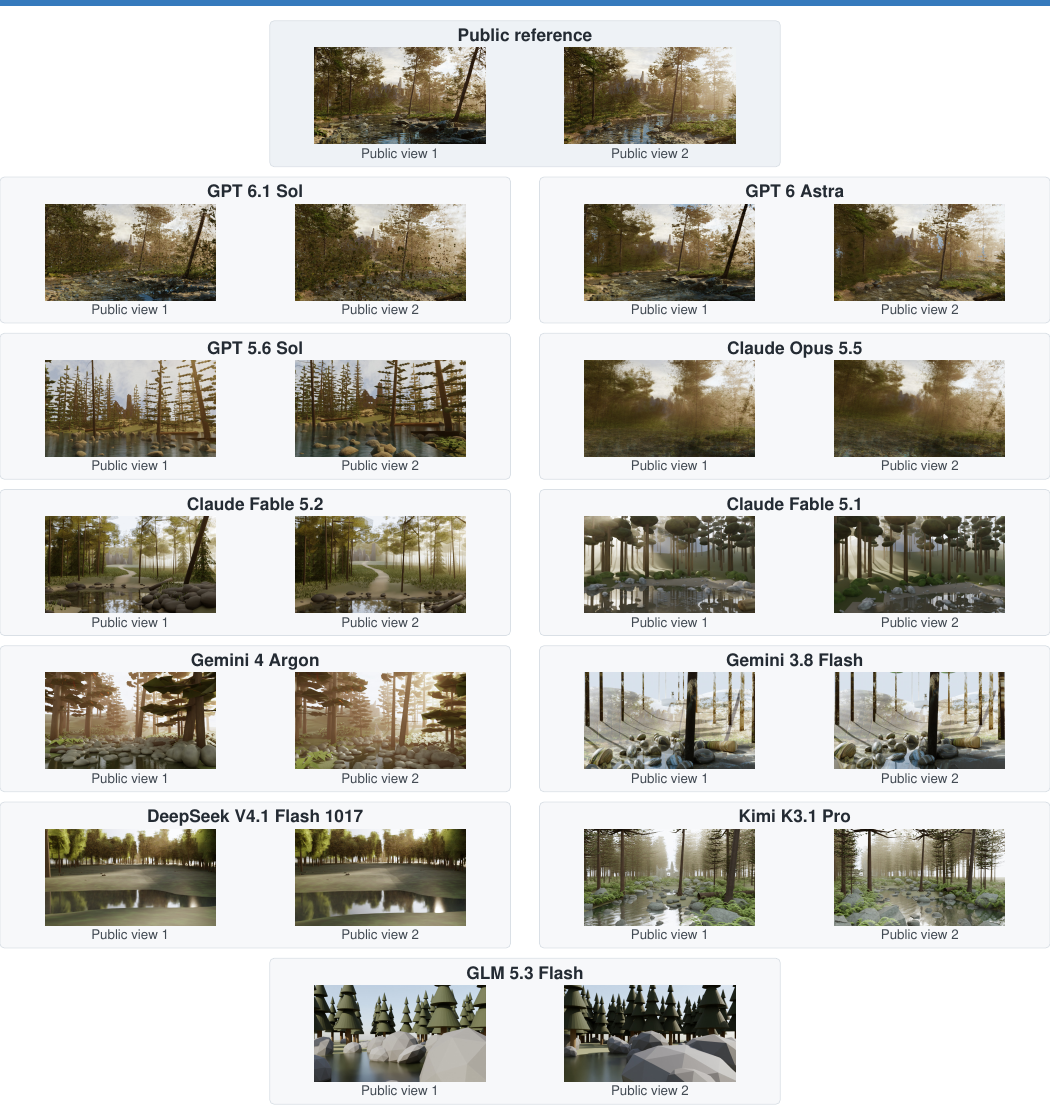}
\caption{\textbf{Static Scene Reconstruction: outdoor scene.} The reference panel shows two public views. For each first-trial submission, we rendered the submitted scene using the agent's camera estimate for each view.}
\label{fig:visual-static}
\end{figure*}

\begin{figure*}[p]
\centering
\includegraphics[width=\linewidth]{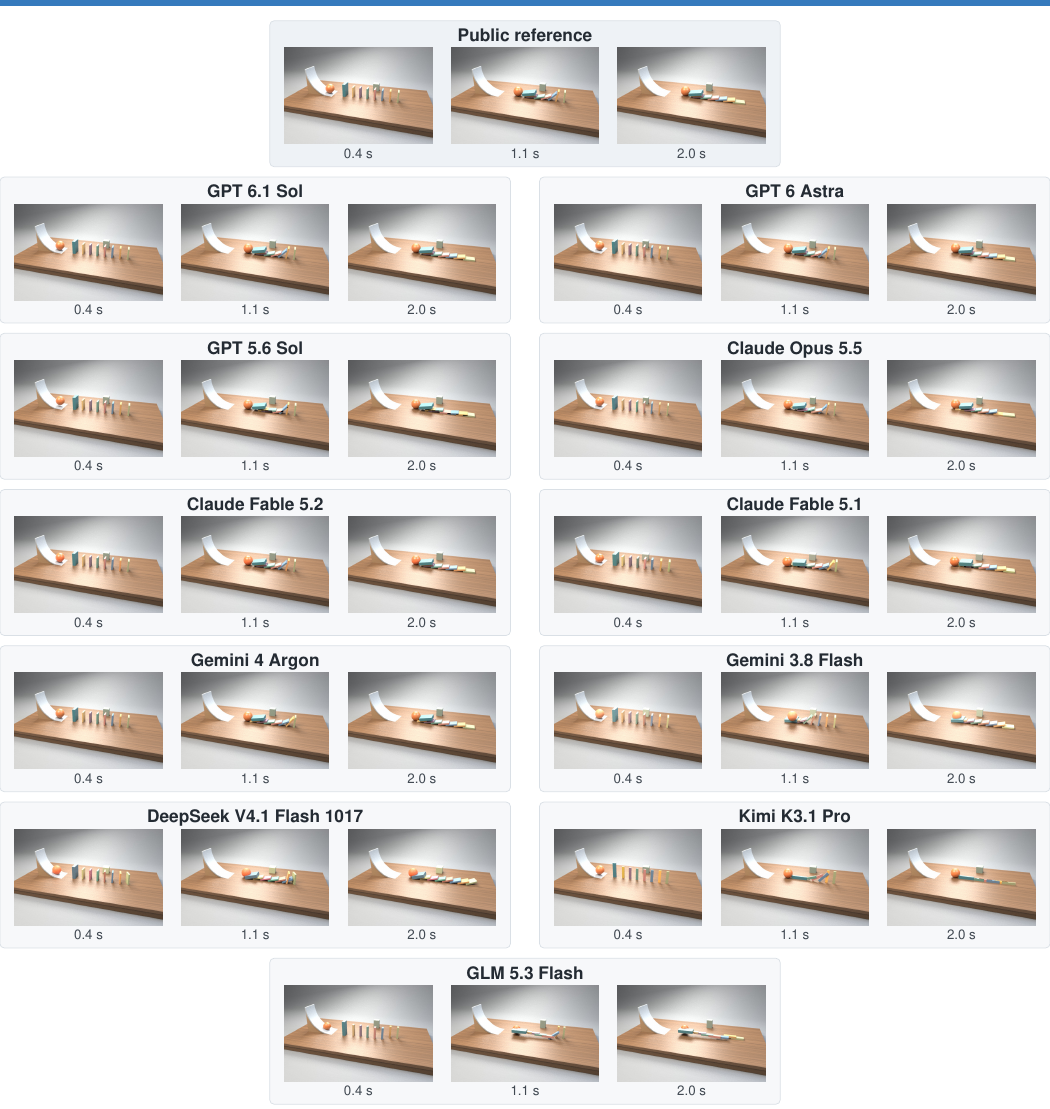}
\caption{\textbf{Dynamic Scene Reconstruction: rigid-body motion and contact.} Each column compares the public reference with the submitted reconstructions at the same time and camera pose. The crop includes the ball, ramp, and dominoes in every panel.}
\label{fig:visual-dynamic}
\end{figure*}

\begin{figure*}[p]
\centering
\includegraphics[width=\linewidth]{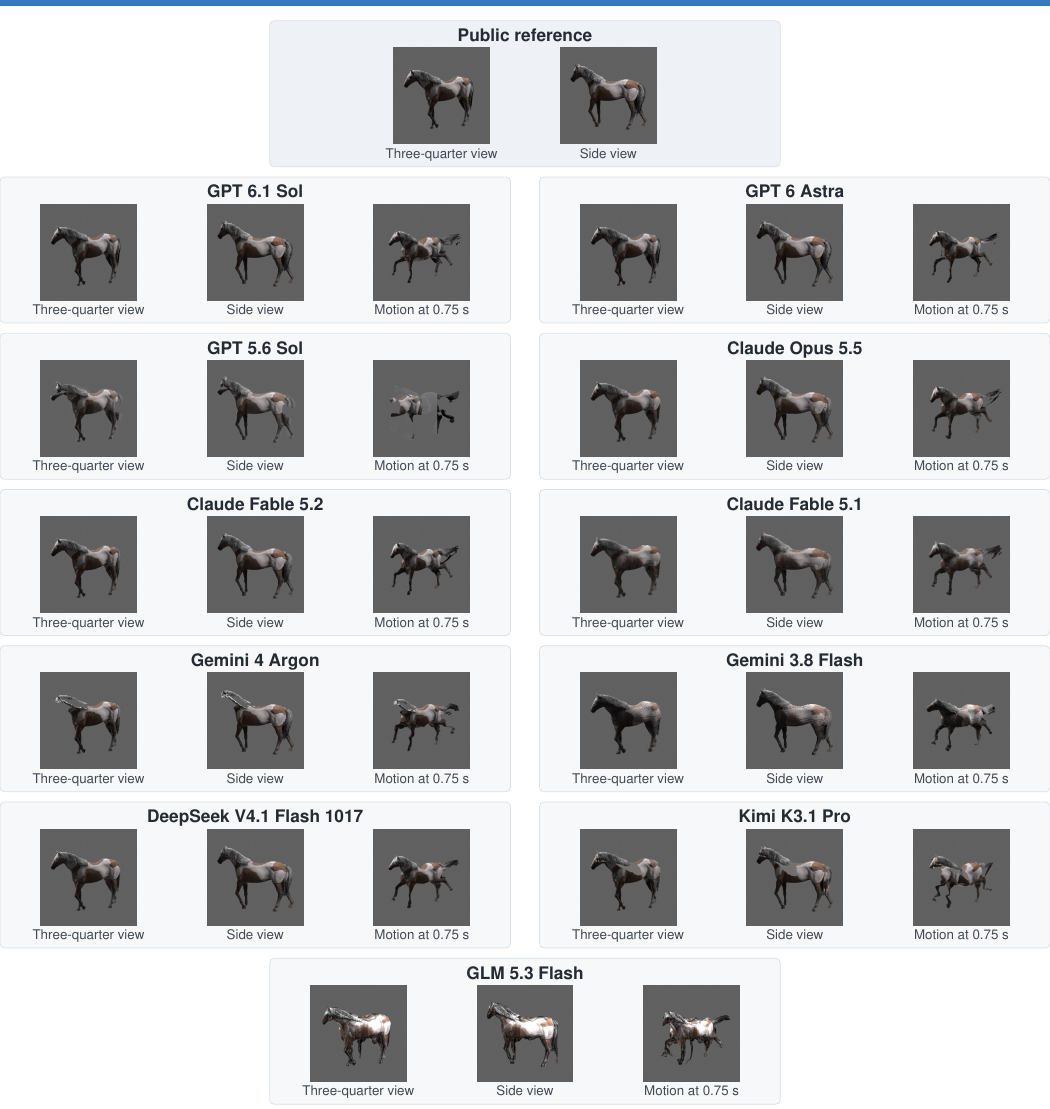}
\caption{\textbf{Specification Implementation: horse construction and rigging.} The first two images compare each submitted horse with the public reference in the same neutral views. The third shows every horse at the same point in its animation, using a wider camera so that all eleven fit in frame. There is no public motion reference for this view.}
\label{fig:visual-spec}
\end{figure*}

\clearpage
\subsection{Simulation}
\begin{figure*}[!b]
\centering
\includegraphics[width=\linewidth]{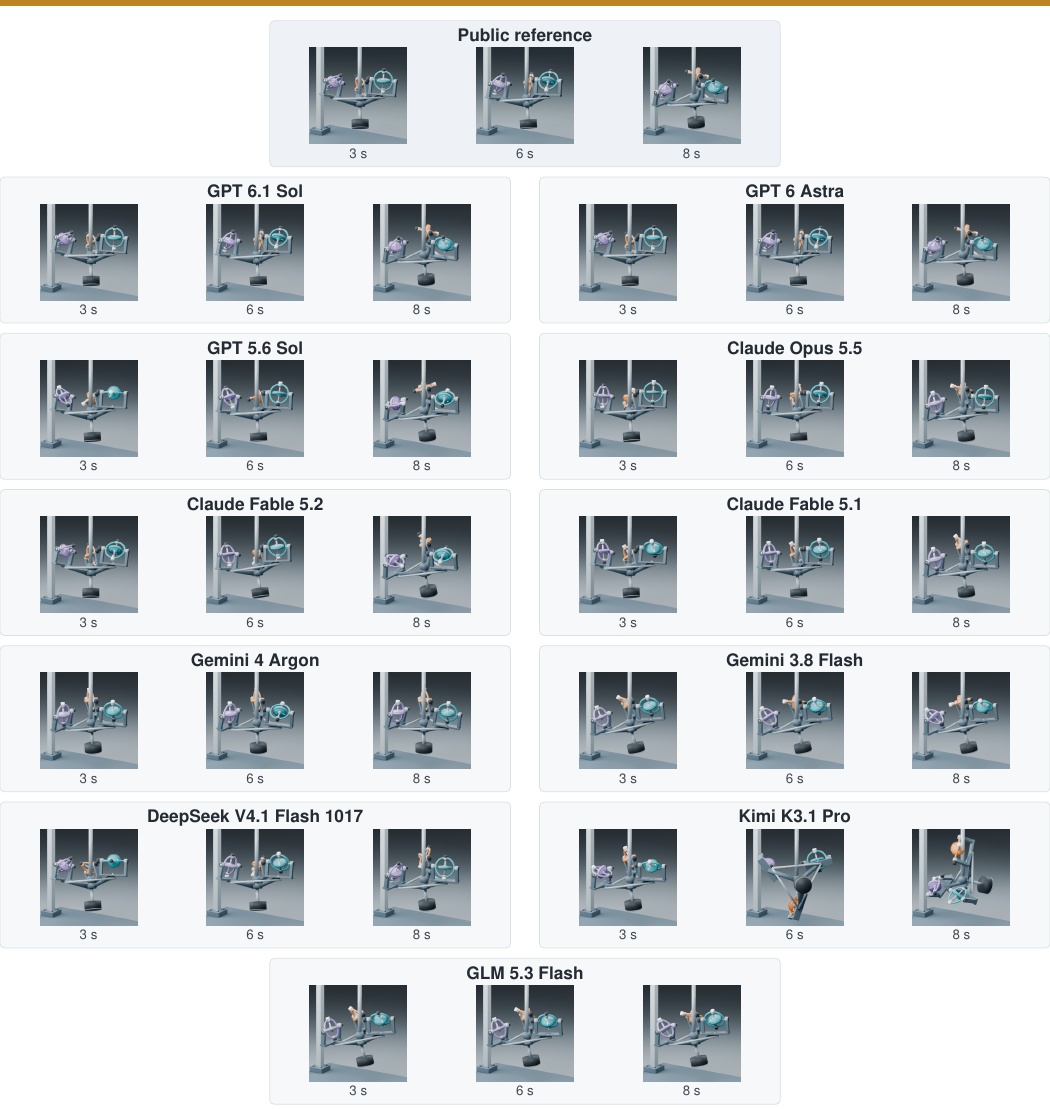}
\caption{\textbf{Intrinsic Dynamics Modeling (Intrinsic): multi-gyro assembly.} Frozen final submissions from the first trial replay the same published initial state and torque sequence. The three columns show predicted body poses at 3, 6, and 8\,s, rendered with identical geometry, materials, and the published oblique camera. The same crop retains the complete moving assembly for every agent. The public-reference row contains the corresponding frames decoded from the public demonstration.}
\label{fig:visual-intrinsic}
\end{figure*}

\begin{figure*}[p]
\centering
\includegraphics[width=\linewidth]{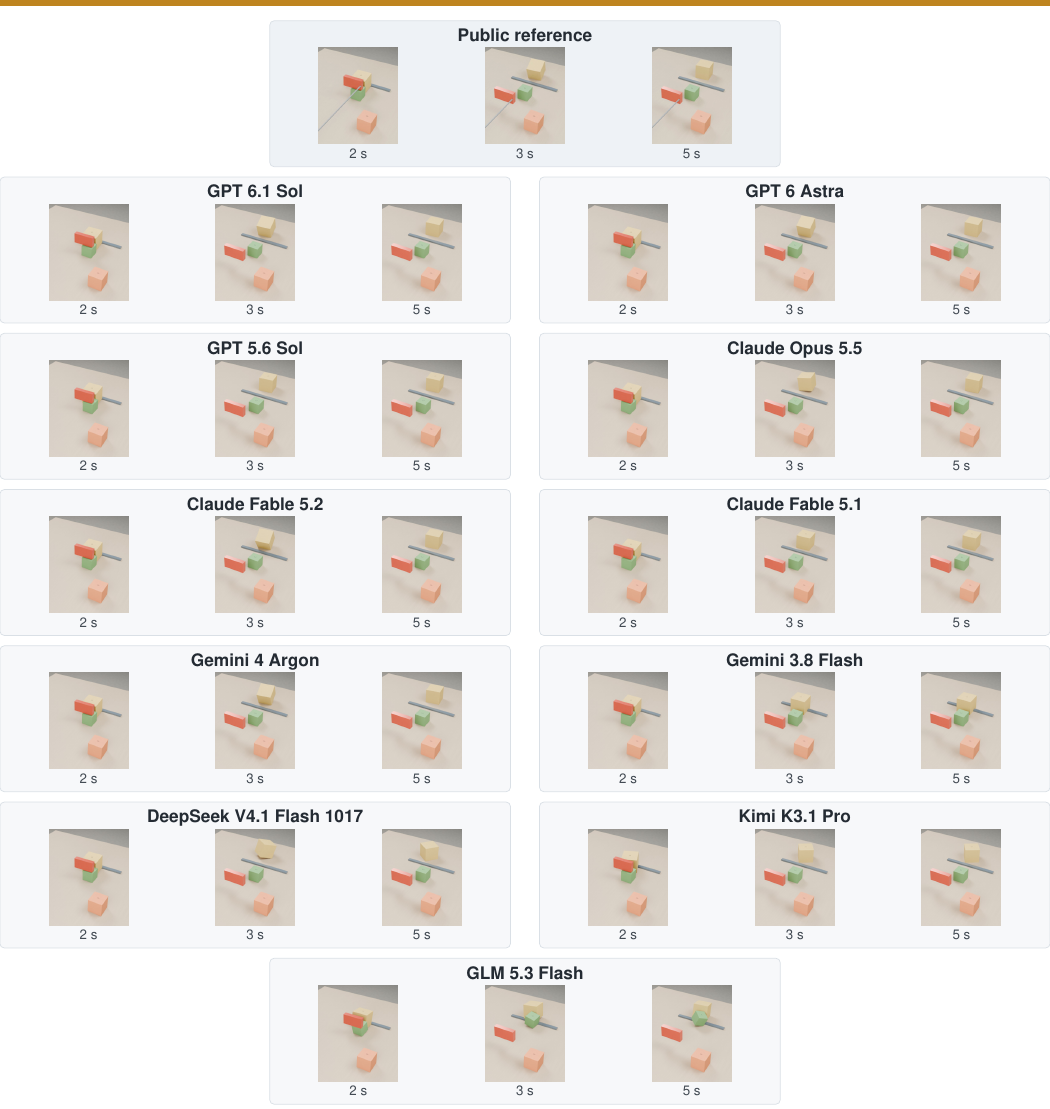}
\caption{\textbf{Interaction Modeling (Interaction): interacting rigid bodies.} Frozen final submissions from the first trial receive the same published reset and pusher trajectory. Columns show predicted body poses at 2, 3, and 5\,s using identical geometry, appearance, and the published side camera; the pusher follows the prescribed control. All panels use the same crop around the contact region. Agent renders omit nonphysical actuator-support decoration. The public-reference row contains the corresponding original public-demo frames.}
\label{fig:visual-interaction}
\end{figure*}

\begin{figure*}[p]
\centering
\includegraphics[width=\linewidth]{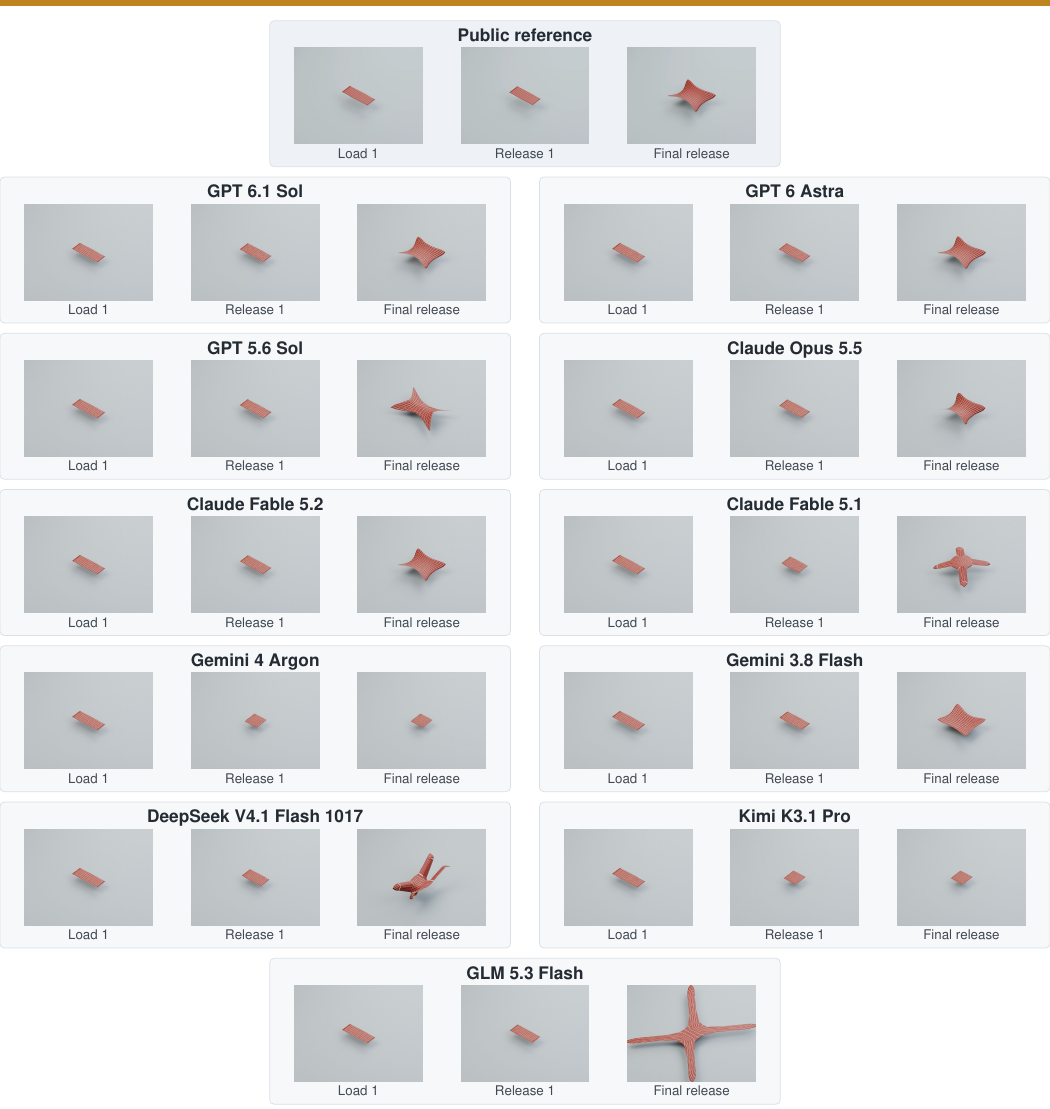}
\caption{\textbf{State Evolution Modeling (Evolution): permanent membrane deformation.} Frozen final submissions from the first trial run under the same published loading and release sequence. Columns show the first loaded state, first released state, and final released state, rendered with the same material-coordinate grid and public side camera. These are quasistatic state steps, not elapsed-time samples. The public-reference row contains the corresponding original public-demo frames. All panels preserve the complete original frame; GLM's final predicted sheet extends beyond the fixed camera view and is clipped at the image boundaries.}
\label{fig:visual-evolution}
\end{figure*}

\clearpage
\subsection{Control}
\begin{figure*}[!b]
\centering
\includegraphics[width=\linewidth]{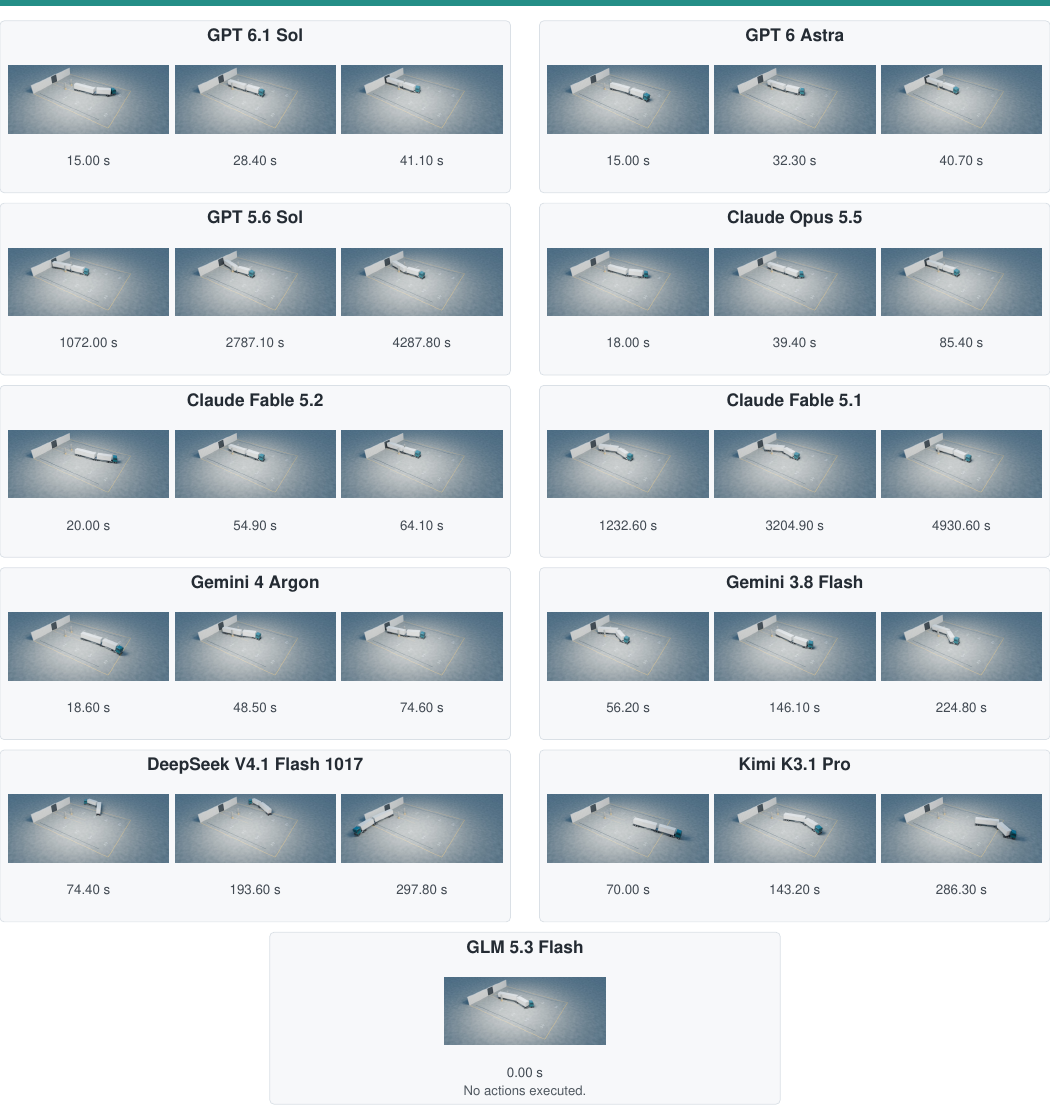}
\caption{\textbf{Online Control: B-double docking.} Recorded actions from the first trial replayed with unchanged physics and a shared external camera. Each model panel shows its own key maneuver stages and terminal state; labels give the actual replay times. The agent that executed no actions is shown only at its actual initial state.}
\label{fig:visual-online}
\end{figure*}

\begin{figure*}[p]
\centering
\includegraphics[width=\linewidth]{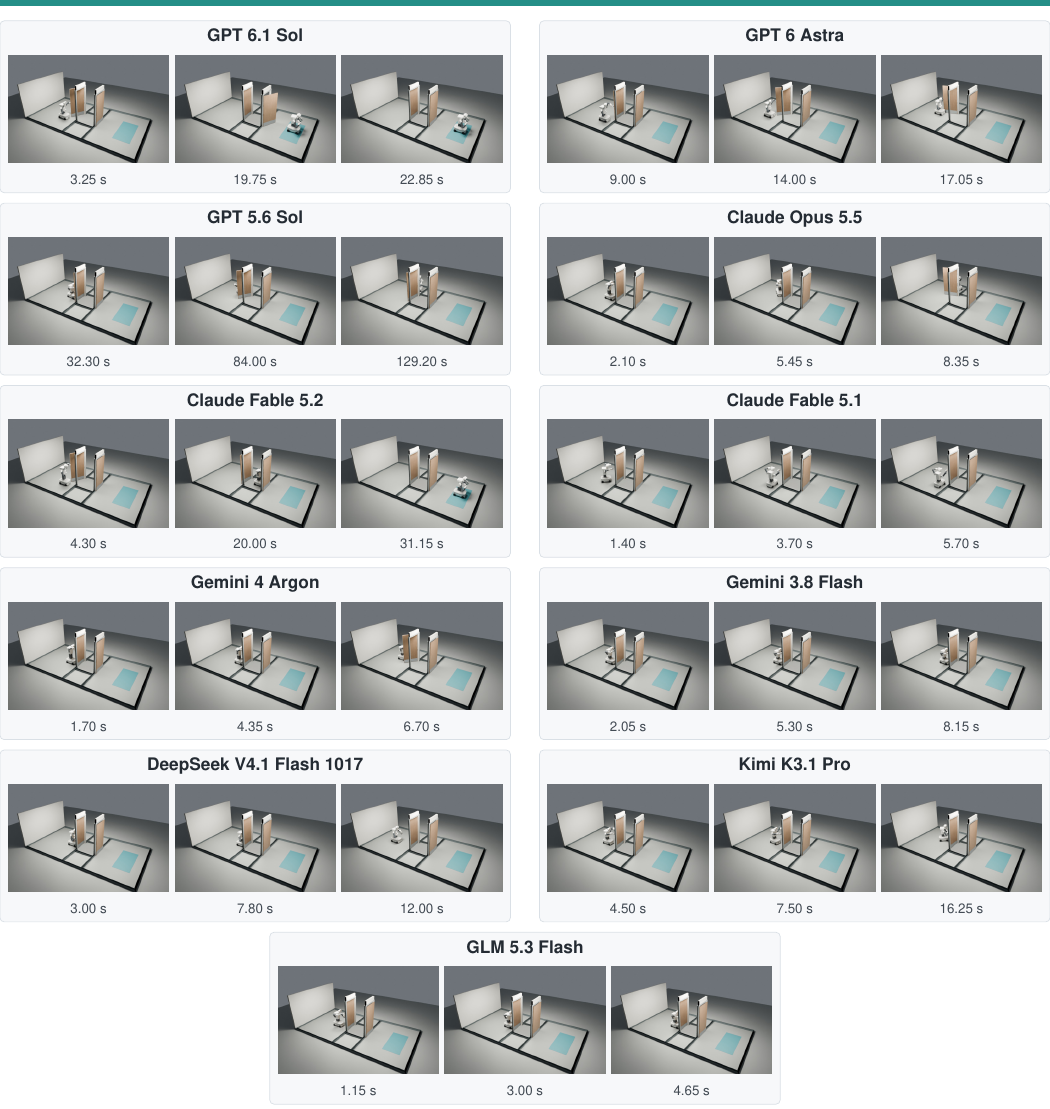}
\caption{\textbf{Control Development: door traversal.} We replayed each submitted action sequence with the same external camera. To make both doors and their frames visible, we hid the ceiling and opaque side partitions in every view. They retained their original collision geometry and dynamics. The frames show key moments in each agent's own replay.}
\label{fig:visual-dev}
\end{figure*}

\clearpage
\subsection{Diagnosis}
\begin{figure*}[!b]
\centering
\includegraphics[width=\linewidth]{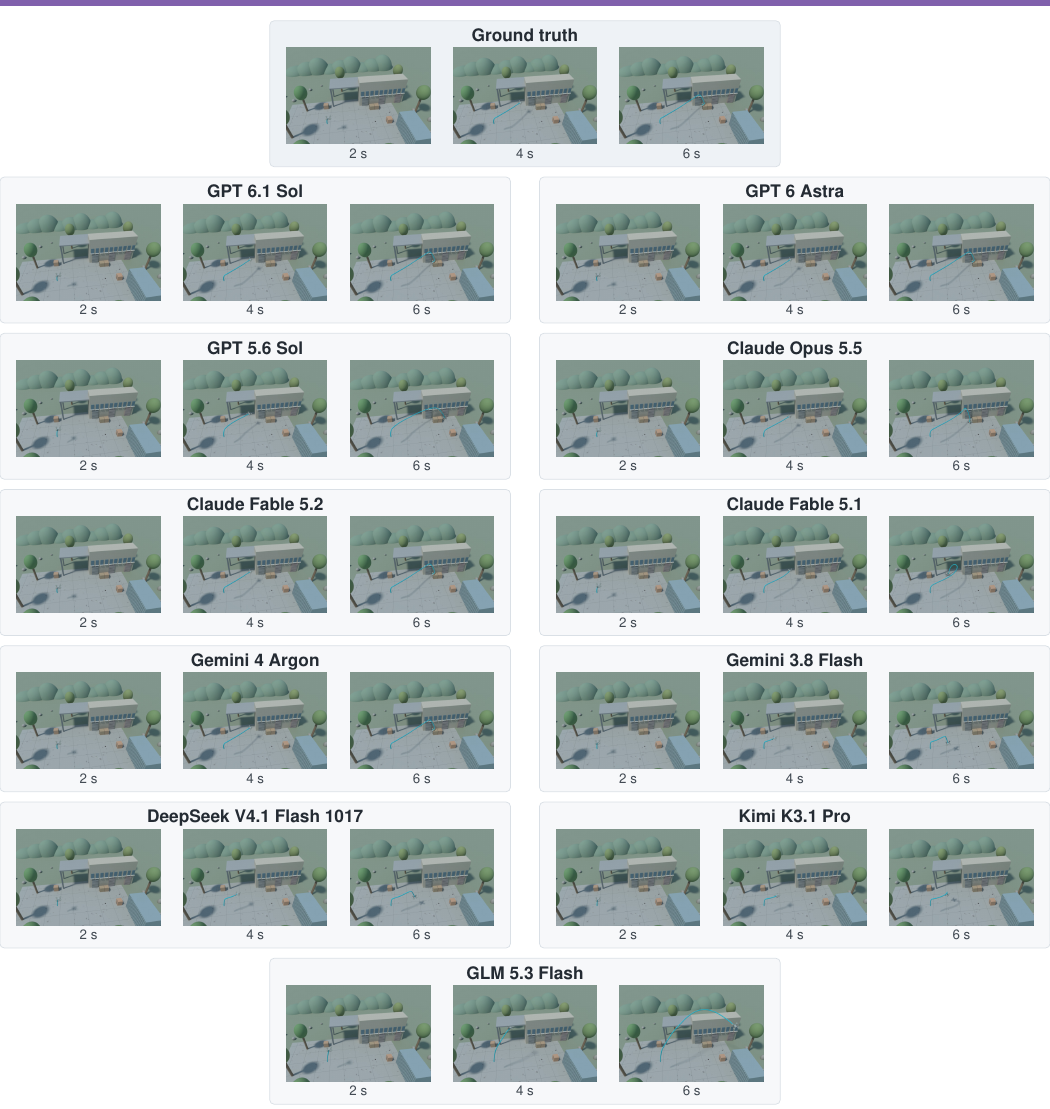}
\caption{\textbf{Passive Diagnosis: aircraft diagnosis.} The top panel shows the changed aircraft's response. We ran the repaired simulators with the same public commands, initial conditions, and wind history, then rendered each one at the same times and from the same camera. The cyan line traces the path up to each frame.}
\label{fig:visual-passive}
\end{figure*}

\begin{figure*}[p]
\centering
\includegraphics[width=\linewidth]{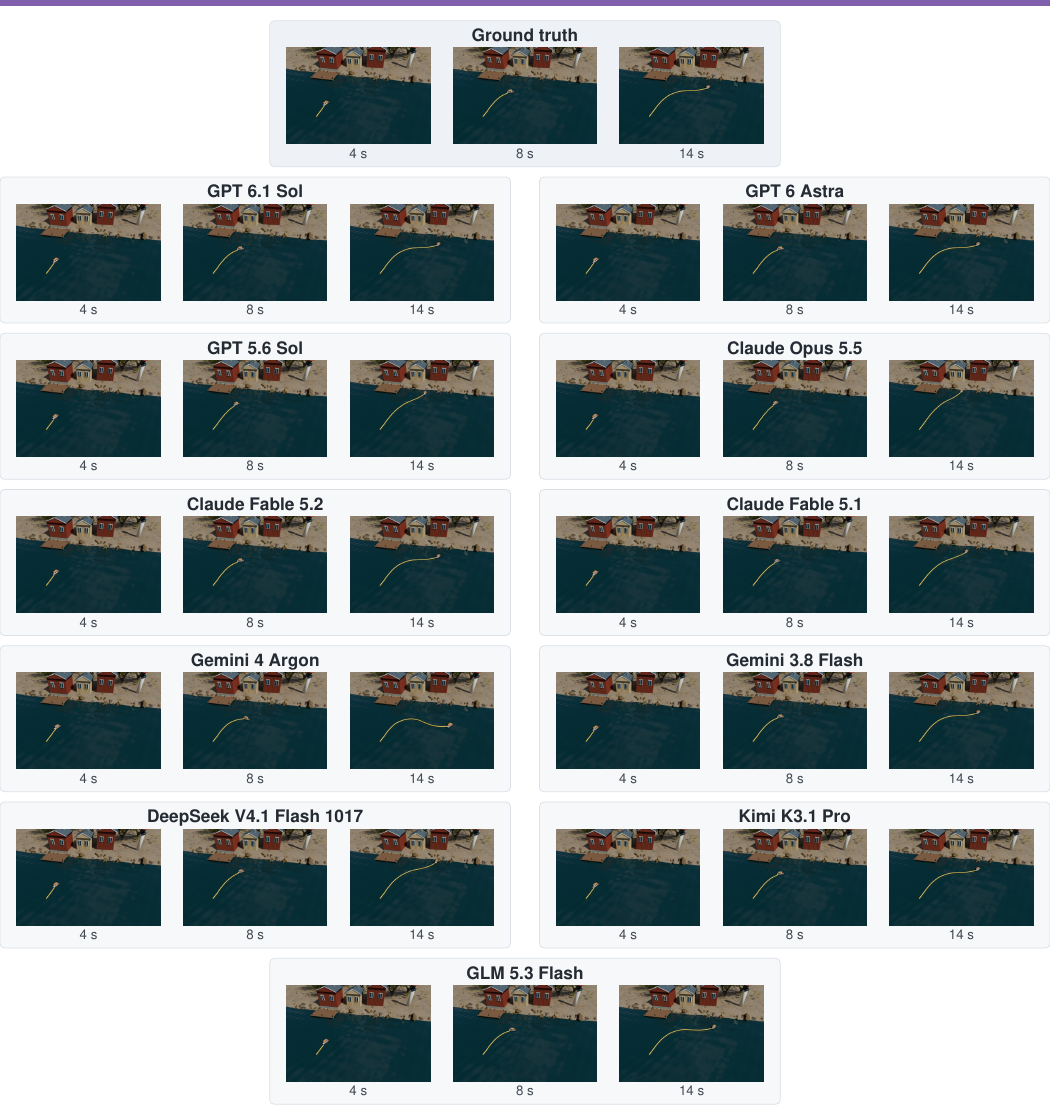}
\caption{\textbf{Active Diagnosis: powered-boat diagnosis.} The top panel shows how the changed boat responds to the prescribed thrust and rudder inputs. The repaired simulators receive the same inputs, initial conditions, and wave field. We use the same camera and times for every panel. The amber line traces the boat's horizontal path up to each frame.}
\label{fig:visual-active}
\end{figure*}

\begin{figure*}[p]
\centering
\includegraphics[width=\linewidth]{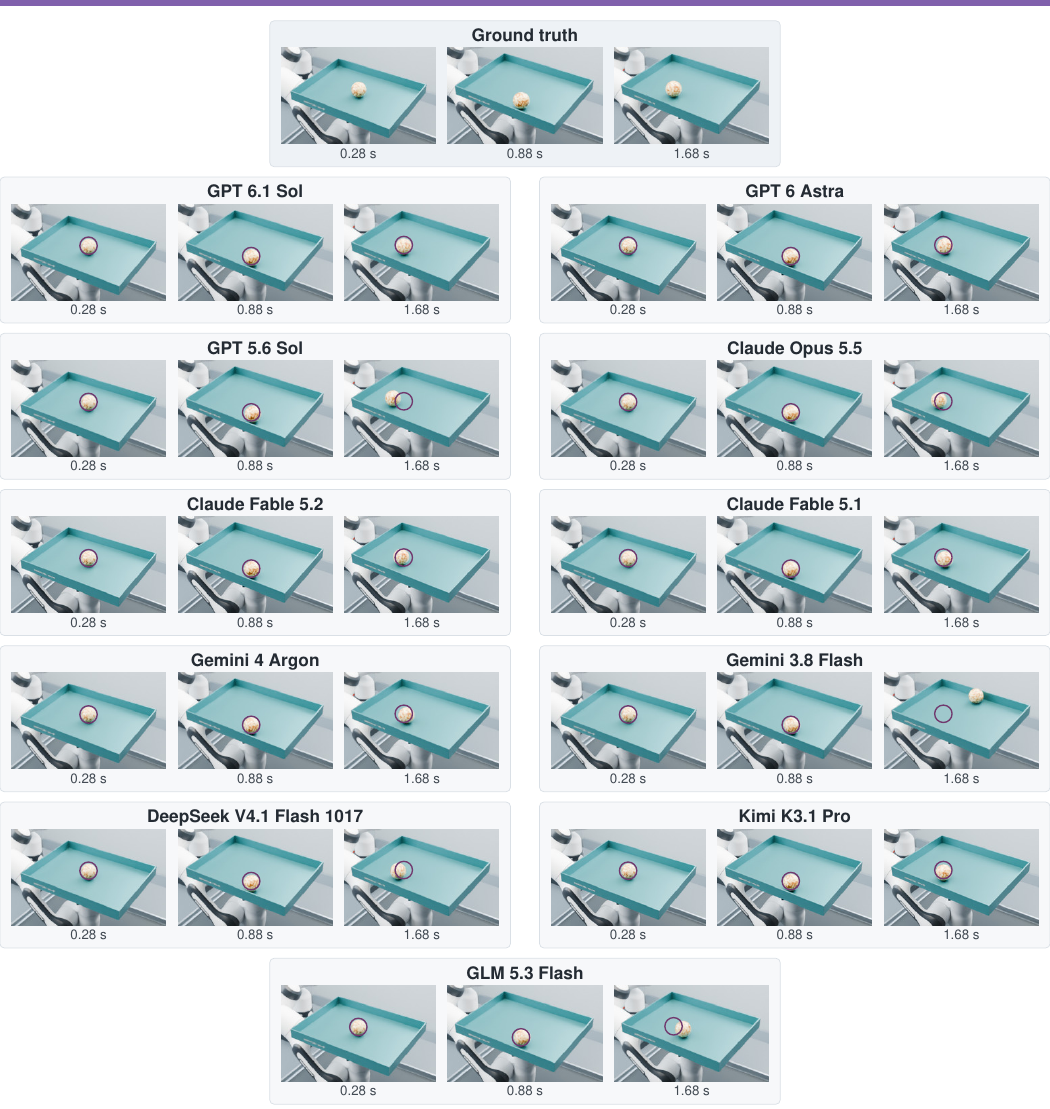}
\caption{\textbf{Automated Parameter Calibration: tray-and-ball calibration.} We replayed the probe from Kimi\textquotesingle s final estimator to compare all eleven estimates on one evaluation case. The top row shows the ball with the true parameters. Each agent panel shows the ball with its estimated parameters. The purple ring marks the ground-truth ball position at the time shown. All panels use the same initial state, camera, and crop around the tray. The original calibration interactions and parameter values are omitted.}
\label{fig:visual-calibration}
\end{figure*}

\end{document}